%% file: main.tex
\documentclass[twoside,11pt]{article}
\usepackage{amsmath,amsthm}
\let\amsproof\proof\let\endamsproof\endproof
\usepackage[preprint,nohyperref]{jmlr2e}
\let\proof\amsproof\let\endproof\endamsproof

\usepackage{enumitem}
\usepackage{xcolor}
\usepackage[T1]{fontenc}
\usepackage{lmodern}
\usepackage{amssymb,mathtools,booktabs,graphicx,microtype,array}
\usepackage{tikz}
\usetikzlibrary{positioning,arrows.meta,calc}
\usepackage{algorithm}
\usepackage[noend]{algpseudocode}
\algrenewcommand\algorithmicrequire{\textbf{Input:}}
\algrenewcommand\algorithmicensure{\textbf{Output:}}
\algrenewcommand{\algorithmiccomment}[1]{\hfill{\footnotesize$\triangleright$ #1}}
\algnewcommand{\LineComment}[1]{\State{\footnotesize$\triangleright$ #1}}
\algrenewcommand\alglinenumber[1]{{\footnotesize #1}}
\usepackage{url,placeins,needspace,flafter}
\usepackage[colorlinks=true,linkcolor=blue!60!black,citecolor=blue!60!black,urlcolor=blue!60!black]{hyperref}
\usepackage{float}
\usepackage{lastpage}
\input{math_commands}
\hypersetup{pdftitle={Finite Structural Queries for Asymptotically Optimal Matroid Semi-Bandits},pdfauthor={Nam Nguyen and Tuan Dam}}
\allowdisplaybreaks
\numberwithin{equation}{section}
\jmlrheading{}{2026}{1-\pageref{LastPage}}{}{}{}{Nam Nguyen and Tuan Dam}
\ShortHeadings{Finite Structural Queries for Matroid Semi-Bandits}{Nguyen and Dam}
\firstpageno{1}
\begin{document}
\title{Finite Structural Queries for Asymptotically Optimal\\ Matroid Semi-Bandits}
\author{\name Nam Nguyen \email 26nam.n@vinuni.edu.vn \\
       \addr Center for AI Research\\
       VinUniversity\\
       Hanoi, Vietnam
       \AND
       \name Tuan Dam \email tuandq@soict.hust.edu.vn \\
       \addr Hanoi University of Science and Technology\\
       Hanoi, Vietnam}
\maketitle
\begin{abstract}
We study stochastic matroid semi-bandits with Bernoulli rewards on $d$ arms, where the learner can access the rank-$r$ matroid only through an independence oracle that tells whether a given set of arms is independent. We show that a learner can attain the optimal logarithmic regret coefficient of the known-matroid problem with only finitely many queries in expectation over an infinite horizon. Our algorithm, ECR-KL, stores a basis and assigns each outside arm an exchange partner, a basis arm that it can replace. Each basis arm and the outside arms assigned to it form a group, and choosing one arm per group always gives a basis. ECR-KL tests the $d-1$ comparisons between unknown arm means on which this structure relies. After a rejection, it re-estimates the mean order from fresh samples and rebuilds. When all comparisons hold, the stored basis is optimal and each partner's mean equals the threshold that determines how often an optimal learner samples its arm. ECR-KL allows arbitrary ties, uses $O(d)$ words of memory, and makes $O(d^2\log(r+1))$ expected queries, a bound that does not depend on the horizon. We also prove that any learner attaining this coefficient on every instance needs $(d-r)\log_2r$ expected queries on some instance, even among matroids that share the arm means and the unique optimal basis. Such a learner must therefore learn more than an optimal basis. For distinct means and rank a constant fraction of $d$, a full-order variant attains the optimal worst-case expected query complexity, $\Theta(d\log d)$.
\end{abstract}

\begin{keywords}
  combinatorial semi-bandits, matroids, independence oracle, query complexity, KL-UCB, asymptotic optimality
\end{keywords}

\clearpage
\setcounter{tocdepth}{1}
{\hypersetup{linkcolor=black}\tableofcontents}
\clearpage

\section{Introduction}\label{sec:intro}
In a stochastic \emph{combinatorial semi-bandit}, the learner repeatedly selects a feasible set of arms, receives their total reward, and observes the reward of each selected arm \citep{kveton2015tight}. Its goal is small regret, the reward lost against always playing the best feasible set. Matroids describe the feasible sets of many such problems, including cardinality, partition, and spanning-tree constraints \citep{kveton2014}. We study matroid semi-bandits in which the learner does not know the matroid and can learn about it only by asking an oracle.

\subsection{Matroid semi-bandits}\label{sec:intro-model}
A \emph{matroid} on a finite ground set $E$ is a family $\mathcal I$ of subsets of $E$, called \emph{independent sets}, with three properties \citep{oxley2011}:
\begin{enumerate}[label=(\roman*),leftmargin=2.2em,itemsep=1pt,topsep=3pt]
\item the empty set is independent,
\item every subset of an independent set is independent,
\item if $A$ and $A'$ are independent and $|A|<|A'|$, then $A\cup\{e\}$ is independent for some $e\in A'\setminus A$.
\end{enumerate}
In our problem, $E$ is the set of $d$ arms. The maximal independent sets are the \emph{bases}. Property~(iii) implies that they all have the same size $r$, which is called the \emph{rank}.

Four standard examples appear throughout the paper.
In a \emph{uniform} matroid, every set of at most $r$ arms is independent, so the learner picks any $r$ arms.
In a \emph{partition} matroid, the arms are split into groups and a set is independent if it takes at most a given number of arms from each group, for example one item per display slot.
In a \emph{graphic} matroid, the arms are the edges of a graph and a set is independent if it contains no cycle. In a connected network, the bases are the spanning trees, and the learner looks for the spanning tree with the largest expected total reward.
In a \emph{linear} matroid, the arms are vectors and a set is independent if its vectors are linearly independent.

Two classical facts make matroids convenient. First, the greedy algorithm finds a basis of maximum weight \citep{edmonds1971}. It scans the arms from the largest weight to the smallest and keeps an arm whenever the kept set stays independent. A learner that knew the order of the arm means could therefore find an optimal basis with $d$ independence checks. Second, bases can be changed one arm at a time. If $B$ is a basis and $i\notin B$, then $B\cup\{i\}$ contains exactly one minimal dependent set, the \emph{fundamental circuit} of $i$. Removing any arm $j\neq i$ of this circuit gives another basis, $B-j+i=(B\setminus\{j\})\cup\{i\}$, and we say that $i$ \emph{can replace} $j$. In a graphic matroid, adding an outside edge $i$ to a spanning tree closes one cycle, and $i$ can replace exactly the tree edges on that cycle.

In each round $t$, the learner plays a basis $A_t$ and observes independent rewards $X_{t,i}\sim\operatorname{Bernoulli}(\mu_i)$ for $i\in A_t$, whose sum is its reward. The means $\mu=(\mu_i)_{i\in E}$ are unknown. With $\mu(A)=\sum_{i\in A}\mu_i$ and $\mu^\star$ the largest mean of a basis, the regret after $T$ rounds is
\[
 R_\mu(T)=\E_\mu\sum_{t=1}^T\bigl[\mu^\star-\mu(A_t)\bigr].
\]

When the matroid is known, the best achievable regret has an explicit constant. Fix an optimal basis $B^\star$. For an arm $i$ that belongs to no optimal basis, let $m_i$ be the smallest mean among the arms of $B^\star$ that $i$ can replace. Playing $i$ in place of that arm costs $\Delta_i=m_i-\mu_i>0$ per round, and the learner can rule $i$ out only after about $\log T/\kl(\mu_i,m_i)$ samples, where $\kl(p,q)$ is the Kullback--Leibler divergence between Bernoulli distributions with means $p$ and $q$. Adding these costs gives
\[
 C^\star(\mu)=\sum_{i}\frac{\Delta_i}{\kl(\mu_i,m_i)},
\]
where the sum runs over the arms that belong to no optimal basis. \citet{talebi2016} show that no learner that is consistent on every instance has regret smaller than $C^\star(\mu)\log T$ to first order, and that their KL-OSM attains this constant when the means are distinct. Section~\ref{sec:model} shows that $m_i$ does not depend on the choice of $B^\star$ and extends the lower bound to tied means.

KL-OSM, like most semi-bandit algorithms, optimizes over the feasible family in every round. For a matroid, this means a greedy pass with an independence check for every arm, so the number of checks grows linearly with the horizon. In some settings, however, these checks are costly. For a linear matroid, each check is a rank computation. For a transversal matroid, it asks whether a set of jobs can be assigned to distinct machines, which is a bipartite matching problem. For a gammoid, it asks whether a set of flows can be routed on vertex-disjoint paths, which is a max-flow problem. Even for graphic matroids, one check can take time linear in the size of the queried set, and \citet{banihashem2026} study a model in which a query costs its size. Rewards, by contrast, arrive in every round at no extra cost, and a basis that the learner has once certified can be replayed without another check.

Most matroids also cannot be written down explicitly. \citet{knuth1974} shows that the number $m_n$ of matroids on $n$ elements satisfies $\log_2\log_2m_n\ge n-\tfrac32\log_2n-O(1)$. A simple version of the counting argument goes as follows. Deleting from the bases of a uniform matroid any family of $r$-sets that pairwise share at most $r-2$ elements leaves a matroid \citep{oxley2011}. The $r$-subsets of $\{1,\ldots,n\}$ whose element sum has a fixed residue modulo $n$ form such a family, and for some residue the family has at least $\binom nr/n$ members. With $n=64$ and $r=32$, this gives more than $2^{10^{16}}$ matroids, so any encoding of all matroids on $64$ elements uses more than $10^{16}$ bits for some of them. A uniform matroid, by contrast, is described by $n$ and $r$ alone.

We therefore give the learner access to the matroid only through an \emph{independence oracle}, which answers whether a queried set $C\subseteq E$ is independent, and we count oracle queries separately from reward rounds. This is the standard access model for matroid algorithms \citep{karp1988}. Two recent algorithms reduce this access to $O(\log\log T)$ rounds with optimization calls (SROQ-CMAB, \citealp{kim2025}) or $O_\mu(\log\log T)$ basis-update rounds (MAUB, \citealp{delage2025}). In both cases, the access still grows with the horizon. This leads to our central question:
\begin{center}
\emph{Can a learner attain $C^\star(\mu)$ with finitely many oracle queries in expectation over an infinite run?}
\end{center}
We show that the answer is yes. Our algorithm, ECR-KL, makes $O(d^2\log(r+1))$ queries in expectation over an infinite run. Its regret still satisfies $R_\mu(T)/\log T\to C^\star(\mu)$ at every mean vector, ties included.

\subsection{Three obstacles}\label{sec:obstacles}
Three obstacles shape the design of ECR-KL.
First, learning the whole matroid is too expensive. Querying all $\binom dr$ rank-$r$ sets takes exponentially many queries at balanced rank ($r,d-r=\Theta(d)$). This cost cannot be avoided by a learner that must know when it has learned the matroid. On a uniform matroid, where every $r$-set is a basis, any set left unqueried could still be dependent, so such a learner queries them all (Proposition~\ref{prop:completion-main}). ECR-KL therefore learns only the part of the matroid that the regret depends on.

Second, an optimal basis is not enough, because the optimal sampling rate of an outside arm depends on which basis arm it can replace.

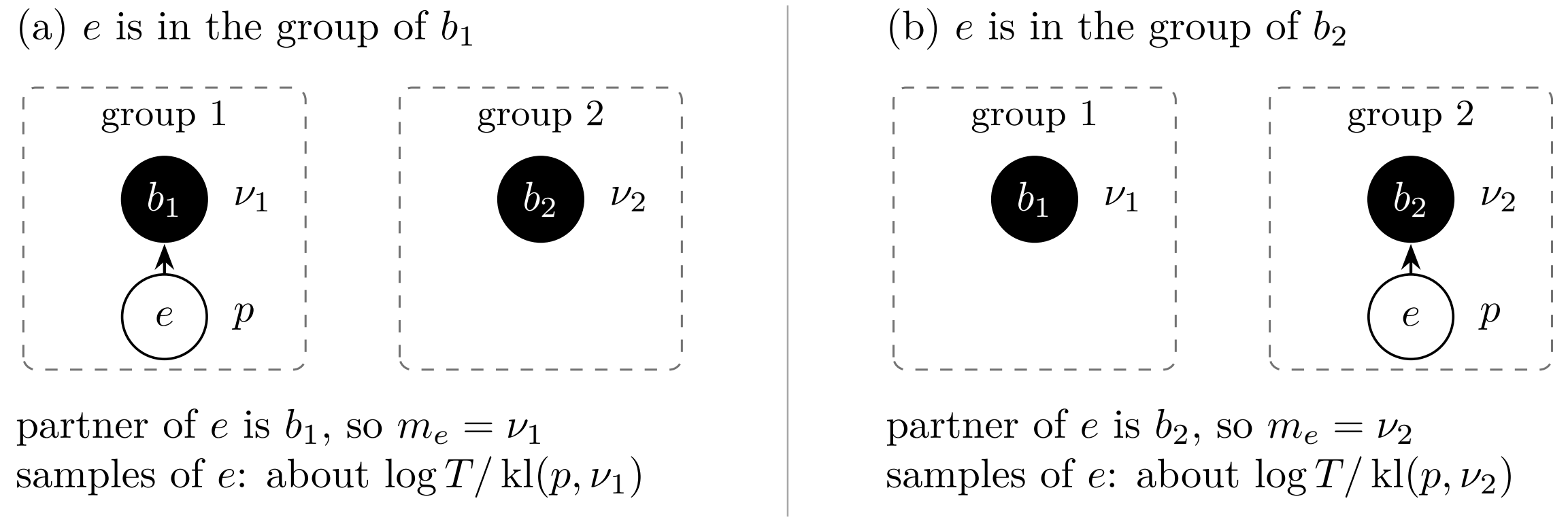
\begin{figure}[ht]
\centering
\resizebox{\linewidth}{!}{\input{figures/two_groups_tikz}}
\caption{The two structures of Example~\ref{ex:intro-two-groups}. Filled nodes form the optimal basis, which is the same in both panels, and the arrow points from $e$ to the anchor it can replace. The optimal number of samples of $e$ depends on this anchor, which only the oracle reveals.}\label{fig:two-groups}
\end{figure}

\begin{example}[Same means, same optimal basis, different sampling rates]\label{ex:intro-two-groups}
Consider a partition matroid with two groups, where a feasible set takes at most one arm from each group. The anchor arms $b_1$ and $b_2$ have means $\nu_1<\nu_2$, and a third arm $e$ of mean $p<\nu_1$ lies in one of the two groups (Figure~\ref{fig:two-groups}). In both structures, the anchors form the unique optimal basis. To be sure that $e$ is suboptimal, however, the learner must compare $e$ with the anchor it can replace. If $e$ shares a group with $b_1$, an optimal learner samples $e$ about $\log T/\kl(p,\nu_1)$ times. If it shares a group with $b_2$, the number becomes $\log T/\kl(p,\nu_2)$, which is smaller since $\nu_2$ is farther from $p$.
\end{example}

A learner that knows only the optimal basis cannot tell the two structures of Example~\ref{ex:intro-two-groups} apart, so it cannot sample $e$ at the right rate in both. With $d-r$ outside arms and $r$ anchors, there are $r^{d-r}$ such structures, and Theorem~\ref{thm:information} turns this observation into a lower bound of $(d-r)\log_2r$ expected queries. The learner must therefore learn, for every outside arm, which basis arms it can replace, since the smallest mean among them sets the arm's sampling rate.

Third, the means are unknown and may tie. Which basis arm an outside arm should be compared with depends on the order of the means, which the learner only estimates, so every comparison it relies on can be wrong. Correcting a wrong comparison must not cost unboundedly many queries, even when two means are equal and can never be separated. ECR-KL therefore tests the comparisons it relies on and repairs them with fresh samples.

\subsection{Our approach: exchange certificates}\label{sec:approach}
ECR-KL learns more than an optimal basis but far less than the whole matroid. It keeps a \emph{priority} $\sigma$, an order of the arms that serves as its current guess of the mean order. From $\sigma$, it builds an ordered basis $B$ by greedy and a map $j_\sigma$ that assigns to each arm $i\notin B$ a \emph{partner} $j_\sigma(i)\in B$ such that replacing $j_\sigma(i)$ by $i$ gives another basis. We call $(B,j_\sigma)$ a \emph{certificate}. It uses $O(d)$ words and gives two guarantees.

First, each basis arm and the outside arms assigned to it form a group, and any choice of one arm per group is a basis \citep{berczi2020rainbow}. This holds whatever the means are, so the learner can explore several outside arms at once without new queries. Second, the certificate encodes $d-1$ comparisons between the unknown arm means, namely $r-1$ comparisons along $B$ and one between each outside arm and its partner. When they all hold, $B$ is optimal, and each partner's mean equals the threshold that sets the known-matroid sampling rate of its arm. In Example~\ref{ex:intro-two-groups}, this threshold is $\nu_1$ or $\nu_2$, the mean of the anchor that $e$ can replace.

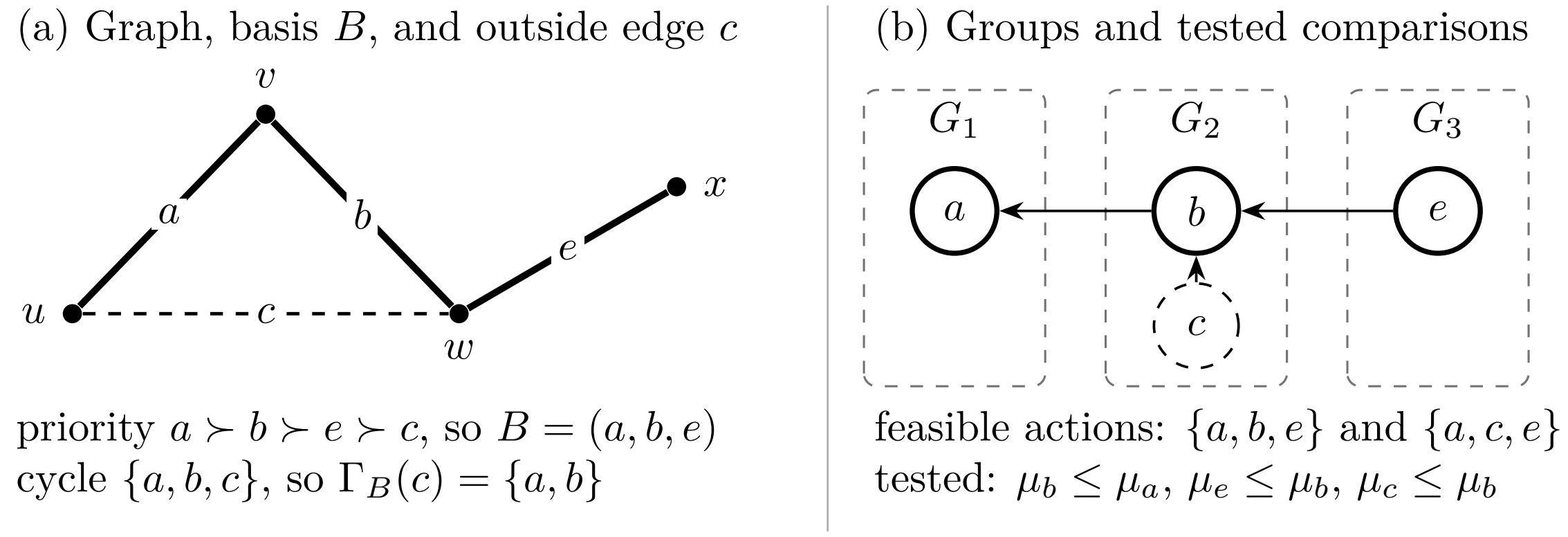
\begin{figure}[ht]
\centering
\resizebox{\linewidth}{!}{\input{figures/graphic_example_tikz}}
\caption{The certificate of Example~\ref{ex:intro-graphic}. (a)~Thick edges form the stored basis, and the dashed edge $c$ is the outside arm. (b)~Each group holds one basis edge and the outside edges whose partner it is. An arrow $x\to y$ is a tested comparison $\mu_x\le\mu_y$.}\label{fig:graphic-example}
\end{figure}

\begin{example}[A certificate on a graphic matroid]\label{ex:intro-graphic}
Take the graph of Figure~\ref{fig:graphic-example}(a), whose forests form a graphic matroid of rank $3$, and suppose the learner's current priority is $a\succ b\succ e\succ c$. Greedy keeps $a$, $b$, and $e$, which form a spanning tree $B=(a,b,e)$. The outside edge $c$ closes the cycle $\{a,b,c\}$, so it can replace $a$ or $b$. To find its partner, the learner adds $c$ to the prefixes of $B$. The prefix $\{a\}$ stays independent, and $\{a,b\}$ becomes dependent, so the partner of $c$ is $b$, the feasible removal that comes last in the priority. The groups are $G_1=\{a\}$, $G_2=\{b,c\}$, and $G_3=\{e\}$. Both choices of one edge per group, $\{a,b,e\}$ and $\{a,c,e\}$, are spanning trees. The certificate claims $\mu_b\le\mu_a$, $\mu_e\le\mu_b$, and $\mu_c\le\mu_b$. If these hold, $B$ is a maximum-weight spanning tree. The partner's mean $\mu_b=\min\{\mu_a,\mu_b\}$ is then the threshold that $c$ must exceed to enter an optimal tree.
\end{example}

The comparisons come from noisy estimates and can be wrong. ECR-KL therefore tests them on rewards and, when a test fails, re-estimates the mean order from a fresh batch of samples and rebuilds. When the batch is accurate, the pair that failed its test is separated while equal means stay together, so the estimated order moves toward the true order of the mean levels. An inaccurate batch is rare and costs at most $3d$ extra builds (Lemma~\ref{lem:progress}). The expected number of builds, and hence of queries, is therefore finite, and between builds the learner uses only rewards.

\subsection{Contributions}\label{sec:contributions}
\begin{itemize}[leftmargin=1.15em,itemsep=2pt,topsep=2pt]
\item \textbf{Finite-query learning.} ECR-KL uses $O(d)$ words and $O(d^2\log(r+1))$ expected oracle calls over an infinite run. Its expected last-rebuild time is finite, and $R_\mu(T)/\log T\to C^\star(\mu)$ at every mean vector, including those with nonunique optima (Theorem~\ref{thm:split}).
\item \textbf{Structural lower bound.} Any policy that always plays a basis and attains $C^\star$ on every instance with a unique optimal basis needs at least $(d-r)\log_2 r$ expected queries on some instance, even when the hard instances share their means and optimal basis (Theorem~\ref{thm:information}).
\item \textbf{Distinct means.} Full-Order ECR-KL uses a constant expected number of builds and $O(d\log d)$ expected queries at balanced rank, matching the lower bound in order (Theorem~\ref{thm:batch}).
\item \textbf{Experiments.} On our graphic and binary-linear instances, practical ECR-KL makes $0.45\%$ and $4.2\%$ as many oracle queries as KL-greedy, which reruns greedy with oracle checks in every round, at $25.5\%$ and $21.6\%$ higher mean pseudo-regret. In a planted-error study, all $192$ core repairs end with a correct certificate (Section~\ref{sec:experiments}).
\end{itemize}

\paragraph{Organization.}
Table~\ref{tab:oracle-models} compares these guarantees with prior work. Section~\ref{sec:model} defines the model and the known-matroid benchmark. Section~\ref{sec:algorithm} describes ECR-KL, and Section~\ref{sec:upper} states and sketches its guarantees. Section~\ref{sec:lower} proves the query lower bound and gives the distinct-means variant. Section~\ref{sec:experiments} reports experiments, Section~\ref{sec:related} discusses related work, and Section~\ref{sec:limitations} concludes. Appendix~\ref{app:algorithm-details} gives the full pseudocode, Appendices~\ref{app:auxiliary}--\ref{app:batch} contain all proofs, Appendix~\ref{app:variants} analyzes the variants used in the experiments, and Appendix~\ref{app:experiments} gives the experimental details.

\begin{table}[t]
\centering
\caption{Structural access and regret of algorithms for matroid semi-bandits. Structural access counts the oracle calls, or the rounds with oracle access, up to horizon $T$.}
\label{tab:oracle-models}
\vspace{2pt}
\small\setlength{\tabcolsep}{4pt}
\renewcommand{\arraystretch}{1.1}
\begin{tabular}{@{}lllc@{}}
\toprule
Method & Structural access & Regret & Finite total \\
\midrule
KL-OSM$^{\rm a}$ & $O(dT)$ independence calls & exact $C^\star$ & $\times$ \\
MAUB$^{\rm b}$ & $O_\mu(\log\log T)$ update rounds & $O_\mu(\log T)$ & $\times$ \\
SROQ-CMAB$^{\rm c}$ & $O(d\log\log T)$ optimization calls & $\widetilde O(r\sqrt{dT})$ & $\times$ \\
\midrule
ECR-KL (Theorem~\ref{thm:split}) & $O(d^2\log(r+1))$ expected calls & exact $C^\star$ & $\checkmark$ \\
Full-Order ECR-KL$^{\rm a}$ (Theorem~\ref{thm:batch}) & $O(d\log(r+1))$ expected calls & exact $C^\star$ & $\checkmark$ \\
\midrule
Required for exact $C^\star$ (Theorem~\ref{thm:information}) & $\ge(d-r)\log_2r$ expected calls & -- & -- \\
\bottomrule
\end{tabular}
\par\smallskip
\begin{minipage}{\linewidth}\footnotesize
Exact $C^\star$: $R_\mu(T)/\log T\to C^\star(\mu)$. Finite total: a proved bound on all calls that does not grow with $T$. $^{\rm a}$Assumes distinct arm means. $^{\rm b}$Assumes distinct basis values. $^{\rm c}$Uses an optimization oracle in place of an independence oracle. ECR-KL allows ties, and the lower bound holds even with distinct means.
\end{minipage}
\end{table}

\section{Model and regret benchmark}\label{sec:model}
\paragraph{Notation.}
Logarithms are natural unless base two is specified. Constants with subscript $\mu$, such as $A_\mu$, may depend on the instance $(\mathcal M,\mu)$. We use ``arm'' and ``element'' interchangeably.\footnote{Arms are the elements of the matroid's ground set.} Appendix~\ref{app:algorithm-state} collects notation and state variables.
\paragraph{Stochastic interaction.}
Let $E=[d]=\{1,\ldots,d\}$ index $d\ge2$ base arms, with $1\le r<d$. The learner knows $d,r$ and the model class, but not the mean vector $\mu\in(0,1)^d$ or the family of feasible bases $\B\subseteq\binom Er$.
Before choosing an action in round $t$, the learner may make finitely many adaptive oracle calls. Let $\mathcal H_t$ be the sigma-field generated by the history and policy randomness available at action selection. We require $A_t\in\B$ to be $\mathcal H_t$-measurable. The environment then draws $X_{t,i}\sim\operatorname{Bernoulli}(\mu_i)$, independently across $t$ and $i$. The learner observes $X_{t,i}$ for every $i\in A_t$ and receives the payoff
\begin{equation}\label{eq:interaction}
 Y_t=\sum_{i\in A_t}X_{t,i},\qquad
 \E_\mu[Y_t\mid\mathcal H_t]=\mu(A_t):=\sum_{i\in A_t}\mu_i.
\end{equation}
This is standard semi-bandit feedback \citep{kveton2014,cuvelier2021}, except that the feasible family is unknown. The observation counts, reward sums, and optimal mean reward are
\[
 N_i(T)=\sum_{t=1}^T\one\{i\in A_t\},\quad
 S_i(T)=\sum_{t=1}^T\one\{i\in A_t\}X_{t,i},\quad
 \mu^\star=\max_{B\in\B}\mu(B).
\]
The expected pseudo-regret is
\[
 R_\mu(T)=T\mu^\star-\E_\mu\sum_{t=1}^T Y_t
 =\E_\mu\sum_{t=1}^T[\mu^\star-\mu(A_t)],
\]
with expectations over rewards and policy randomness on a fixed instance.
\begin{definition}[Uniform efficiency, \citet{talebi2016}]\label{def:efficiency}
A policy is uniformly efficient (consistent, in the terms of \citet{lai1985}) if, on every fixed instance and for every $a>0$, $R_\mu(T)=o(T^a)$.
\end{definition}

\paragraph{Matroid constraints and structural access.}
We write $\mathcal M=(E,\mathcal I)$ for a matroid with independent sets $\mathcal I$, defined by properties (i)--(iii) of Section~\ref{sec:intro-model} \citep[Section~1.1]{oxley2011}. Its bases have common size $r$, the rank. We set $\B=\B(\mathcal M)$ and assume \emph{looplessness}: every singleton is independent. Since $\mu_i>0$, every optimal independent set is a basis.

The learner accesses $\mathcal M$ only through a noiseless independence oracle. A query $C\subseteq E$ returns the bit $\one\{C\in\mathcal I\}$ \citep[Section~3.1.1]{talebi2016}. Queries may occur before or between reward rounds and depend on all previous answers and observations. The learner sees nothing of $\mathcal M$ beyond these answers. A policy is \emph{universally feasible} if it plays a basis almost surely at every round on every admissible instance. Let $Q_T$ be the number of calls made through round $T$, including those before the first action. We seek a universally feasible policy that attains the known-matroid coefficient and satisfies
\[
 \E_\mu Q_\infty<\infty,\qquad Q_\infty=\sup_{T\ge1}Q_T.
\]
This implies finitely many queries almost surely, but imposes no deterministic cap. Learning continues after the last query, which the learner need never declare.

Section~\ref{sec:intro-model} recalled that greedy returns a maximum-weight basis \citep{edmonds1971} and that fundamental circuits describe the single exchanges with a basis. For $B\in\B$ and $i\notin B$, we write
\[
 \Gamma_B(i)=\{j\in B:B-j+i\in\B\},\qquad B-j+i=(B\setminus\{j\})\cup\{i\}.
\]
The set $\Gamma_B(i)$ of feasible removals equals $C_B(i)\setminus\{i\}$, where $C_B(i)$ is the fundamental circuit of $i$ in $B$ \citep{oxley2011}, so it is nonempty. It contains every element of $B$ in a uniform matroid, the selected member of $i$'s group in a capacity-one partition matroid, and the tree edges on the cycle created by adding $i$ in a graphic matroid.

\paragraph{Known-matroid benchmark.}
Define the insertion losses (the gaps of the arms), strictly suboptimal arms, and insertion thresholds by
\[
 \Delta_i:=\mu^\star-\max_{A\in\B:\,i\in A}\mu(A),\qquad
 E_+:=\{i:\Delta_i>0\},\qquad m_i:=\mu_i+\Delta_i.
\]
Looplessness guarantees that every arm belongs to some basis, so an arm lies in $E_+$ exactly when it belongs to no optimal basis. For any optimal basis $B^\star$ and $i\notin B^\star$,
\[
 m_i=\min_{j\in \Gamma_{B^\star}(i)}\mu_j.
\]
The left-hand side involves no basis, so the minimum is the same for every optimal basis. The identity follows from the exchange property of bases (Appendix~\ref{app:structure}). At a unique optimum, $E_+=E\setminus B^\star$ and every outside exchange has positive loss.

Let $I_i=\kl(\mu_i,m_i)$ for $i\in E_+$, where
$\kl(p,u)=p\log(p/u)+(1-p)\log((1-p)/(1-u))$.
The known-matroid regret coefficient is
\[
 C^\star(\mu):=\sum_{i\in E_+}\frac{\Delta_i}{I_i}.
\]
It is a lower bound for every uniformly efficient policy, even one that knows the matroid.
\begin{proposition}[Known-matroid lower bound]\label{prop:benchmark}
Fix a loopless matroid and a mean vector $\mu\in(0,1)^d$. Every universally feasible, uniformly efficient policy satisfies, for every $i\in E_+$,
\[
 \liminf_{T\to\infty}\frac{\E_\mu N_i(T)}{\log T}\ge\frac1{I_i},
 \qquad\text{and hence}\qquad
 \liminf_{T\to\infty}\frac{R_\mu(T)}{\log T}\ge C^\star(\mu).
\]
The bound holds even if the policy knows the matroid.
\end{proposition}
\citet[Theorem~2]{talebi2016} prove Proposition~\ref{prop:benchmark} for distinct means. Appendix~\ref{app:global-count} proves it for arbitrary means, ties included, as Lemma~\ref{lem:benchmark-lower}. Arms with zero insertion loss do not contribute. To see where the coefficient comes from, raise only $\mu_i$ above $m_i$. Then $i$ belongs to every optimal basis, so a change of measure \citep{lai1985} forces at least $I_i^{-1}\log T$ observations of $i$ to first order. By the definition of $\Delta_i$, each round that selects $i$ incurs regret at least $\Delta_i$.

We can now make Example~\ref{ex:intro-two-groups} precise.
\begin{example}[Example~\ref{ex:intro-two-groups}, continued]\label{ex:two-groups}
Take the capacity-one partition matroid with groups $\{b_1,e\}$ and $\{b_2\}$, and means $\mu_{b_1}=\nu_1<\mu_{b_2}=\nu_2$ and $\mu_e=p<\nu_1$. The optimal basis is $\{b_1,b_2\}$, the only feasible removal for $e$ is $b_1$, and so $m_e=\nu_1$, $\Delta_e=\nu_1-p$, and
\[
 C^\star(\mu)=\frac{\nu_1-p}{\kl(p,\nu_1)}.
\]
If instead $e$ shares a group with $b_2$, the means and the optimal basis are unchanged, but $m_e=\nu_2$ and $C^\star(\mu)=(\nu_2-p)/\kl(p,\nu_2)$. The optimal sampling rate of $e$ thus depends on its exchange partner, which only the oracle reveals. \end{example}

\section{The ECR-KL algorithm}\label{sec:algorithm}
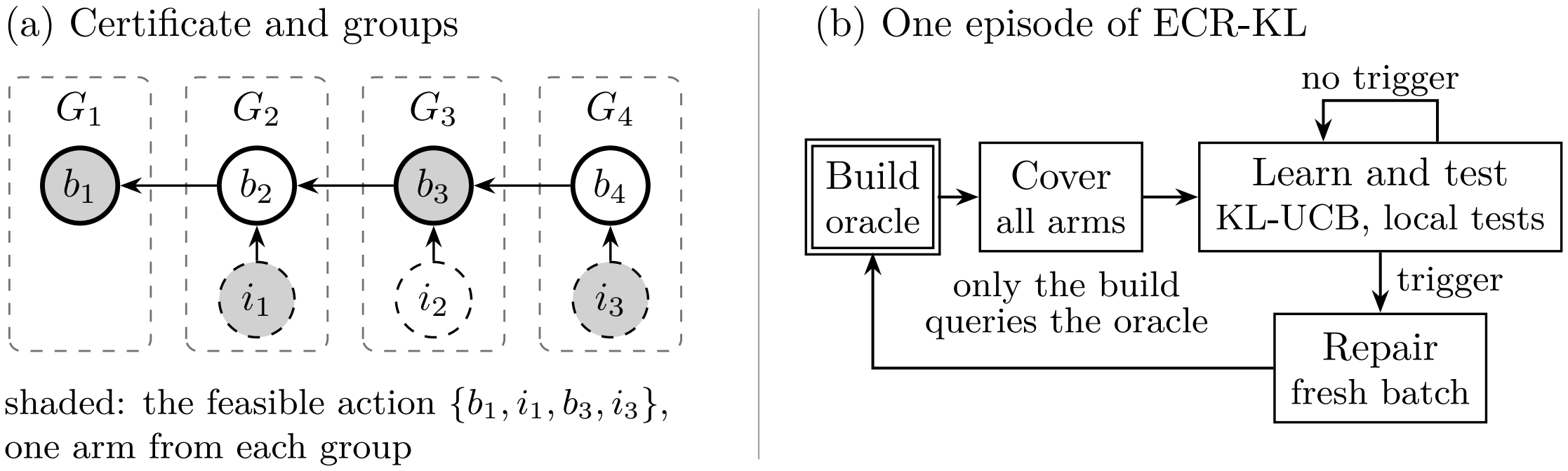
\begin{figure}[ht]
\centering
\resizebox{\linewidth}{!}{\input{figures/ordinal_kl_overview_tikz}}
\caption{(a) A certificate with $r=4$ and $d=7$. Each group holds one basis element and the outside arms whose partner it is. Thick circles are basis arms, and dashed circles are outside arms. Shaded nodes mark one feasible action, which swaps in two outside arms. An arrow $a\to b$ is a tested comparison $\mu_a\le\mu_b$. (b) The episode loop of Algorithm~\ref{alg:split}. Global statistics $(N,S)$ use all data, and local statistics $(n,s)$ use the current episode only. The groups make every such action feasible whatever the means, and the comparisons decide whether each partner has minimum mean.}\label{fig:certificate}\end{figure}

ECR-KL runs in episodes. Each episode follows the loop of Algorithm~\ref{alg:split}:
\begin{enumerate}[leftmargin=1.5em,itemsep=1pt,topsep=2pt]
\item \emph{Build.} Query the oracle to certify a basis $B$ and one partner for each outside arm (Section~\ref{sec:alg-build}). This is the only step that uses the oracle.
\item \emph{Cover.} Play $B$ and each stored exchange once, so that every arm is observed.
\item \emph{Learn and test.} Alternate plays of $B$ with optimistic plays, and test the certificate's mean comparisons once after the cover and after each later learning round (Section~\ref{sec:alg-learn}). The first rejection, called a \emph{trigger}, ends the episode.
\item \emph{Repair.} Collect a batch of fresh observations, whose size is fixed at the trigger, refine the estimated mean order, and start a new episode (Section~\ref{sec:alg-refine}).
\end{enumerate}
The build needs only oracle answers, while the other three steps estimate and correct the order of the means, which decides whether each partner has minimum mean. Figure~\ref{fig:certificate} illustrates a certificate and this loop.

\subsection{Certificate construction}\label{sec:alg-build}
The learner keeps its current guess of the mean order as a priority $\sigma$, a permutation of the arms from high to low estimated mean. Arms that no repair has separated yet share a block, so $\sigma$ lists the ordered blocks $\mathcal P=(P_1,P_2,\ldots)$ one after another and keeps the previous relative order inside each block. Initially $\mathcal P=([d])$ and $\sigma=(1,\ldots,d)$.

A build scans the arms in the order $\sigma$ and keeps each arm that is independent of those already kept. This greedy scan returns a basis $B=(b_1,\ldots,b_r)$, which is optimal when $\sigma$ sorts the means \citep{edmonds1971}. For each outside arm $i$, the build then finds its partner $j_\sigma(i)$, the feasible removal that comes last in $\sigma$:
\begin{equation*}
 j_\sigma(i)
 =\arg\max_{j\in \Gamma_B(i)}\operatorname{pos}_\sigma(j)=b_{k_i},\qquad
 k_i=\min\{k\in[r]:B_{\le k}\cup\{i\}\notin\mathcal I\},
\end{equation*}
where $\operatorname{pos}_\sigma(j)$ is the position of $j$ in $\sigma$ and $B_{\le k}=\{b_1,\ldots,b_k\}$. Adding $i$ to a longer prefix of $B$ can only create dependence, so binary search finds $k_i$ with at most $\lceil\log_2r\rceil$ queries. A build therefore uses at most $c_{d,r}=d+(d-r)\lceil\log_2r\rceil$ queries. When $\sigma$ orders the true means, the partner's mean equals the threshold $m_i$ of Section~\ref{sec:model}.

The certificate records the comparisons that this construction relies on:
\begin{equation*}
 \mathcal E_\sigma
 =\{(b_{k+1},b_k):k<r\}
 \cup\{(i,j_\sigma(i)):i\notin B\}.
\end{equation*}
Each edge $(a,b)$ claims $\mu_a\le\mu_b$. The basis edges form a chain, and each outside arm points to its partner. The partners also define structural groups and an action family,
\begin{equation}\label{eq:partition-actions}
 G_k=\{b_k\}\cup\{i\notin B:j_\sigma(i)=b_k\},\qquad
 \B_\sigma=\{\{a_1,\ldots,a_r\}:a_k\in G_k\},
\end{equation}
so each group holds one basis element and the outside arms that point to it.
\begin{lemma}[Certificate and partition reduction]\label{lem:regular}
Let $(B,j_\sigma)$ be the certificate built from a priority $\sigma$. Every action in $\B_\sigma$ is a basis. If every inequality in $\mathcal E_\sigma$ holds, with ties allowed, then $B$ is optimal and $\mu_{j_\sigma(i)}=\min_{j\in\Gamma_B(i)}\mu_j$ for every $i\notin B$. Otherwise, either $\mu_{b_{k+1}}>\mu_{b_k}$ for some $k<r$, or the chain inequalities hold and $\mu_i>\mu_{j_\sigma(i)}$ for some $i\notin B$.
\end{lemma}
The first claim is a standard partition reduction \citep[Lemma~10]{berczi2020rainbow}: one arm from each group always forms a basis, so the learner can try several outside arms at once without new queries. We call a certificate \emph{correct} when its comparisons hold, which the learner cannot observe directly. Appendix~\ref{app:structure} proves the lemma.

\subsection{Learning and local tests}\label{sec:alg-learn}
After a build, the learner plays the cover $\mathcal C_\sigma=(B,B-j_\sigma(i_1)+i_1,\ldots,B-j_\sigma(i_q)+i_q)$ once, where $E\setminus B=\{i_1<\cdots<i_q\}$ and $q=d-r$. This \emph{cover cycle} has $v=q+1$ actions and observes every arm. The learner then alternates a forced play of $B$ with an optimistic play. Forced plays keep every basis arm sampled, so an inverted chain edge is eventually detected. Optimistic plays use the KL-UCB index \citep{garivier2011}, computed from the global counts and reward sums $N_i=N_i(t-1)$ and $S_i=S_i(t-1)$, which include every observation so far, repairs included. With $\bar\mu_i=S_i/N_i$ for $N_i>0$,\footnote{We use the conventions $0\log0=0$ and $\kl(p,1)=\infty$ for $p<1$.}
\begin{equation}\label{eq:index}
 U_i(t)=\sup\{u\in[\bar\mu_i,1]:N_i\kl(\bar\mu_i,u)\le f(t)\},
 \quad f(t)=\log(t+1)+6\log\log(\mathrm e(t+1)),
\end{equation}
and $U_i(t)=1$ when $N_i=0$. The term $6\log\log$ in $f$ makes the number of rounds at which some index lies below its mean finite in expectation (Lemma~\ref{lem:undercoverage}). We did not optimize the constant. On an optimistic round, the learner picks a maximum-index arm in each group, breaking ties by arm label:
\begin{equation}\label{eq:optimistic-action}
 a_k(t)\in\arg\max_{i\in G_k}U_i(t),\qquad
 A_t^{\rm UCB}=\{a_1(t),\ldots,a_r(t)\}.
\end{equation}
By Lemma~\ref{lem:regular}, this action is a basis.

The tests use local counts and reward sums $(n_i,s_i)$, which reset at each build and include only the cover and the later learning rounds of the current episode. These observations also enter the global statistics, but the local samples of different episodes are disjoint, and repairs use a separate fresh batch.
\begin{remark}[Two sets of statistics]\label{rem:statistics}
The two sets of statistics serve different purposes. The indices use all data, so no observation is wasted and the count of suboptimal selections in Theorem~\ref{thm:split} runs across episodes. The tests use only samples drawn after the current build. Given the history at the build, these samples are independent of everything before, so the error bounds of the tests hold conditionally on the past.
\end{remark}
 Let $\epage$ count the cover and learning rounds since the last build. For $\alpha=1/(8d)$, set
\begin{equation*}
 \rho(n,\epage)=\sqrt{\frac{\log(4d\epage^6/\alpha)}{2n}},\qquad
 \widehat\mu_i=s_i/n_i.
\end{equation*}
After the cover and each later learning round, the learner checks the chain edges in basis order, then the outside edges in arm order, and triggers a repair at the first edge $(a,b)$ with
\begin{equation}\label{eq:trigger}
 \widehat\mu_a-\widehat\mu_b
 >2[\rho(n_a,\epage)+\rho(n_b,\epage)].
\end{equation}
By Hoeffding's inequality and a union bound over arms and ages, every local mean stays within its radius throughout the episode with probability at least $1-\alpha$. On this event a correct certificate never triggers, since then $\widehat\mu_a-\widehat\mu_b\le\rho(n_a,\epage)+\rho(n_b,\epage)$ for every edge. The factor $\epage^6$ in the radius makes a false rejection at age $\epage$ have probability $O(\epage^{-5})$. This is summable over ages, so completed correct episodes also have finite expected length.

\subsection{Repair and refinement}\label{sec:alg-refine}
A trigger indicates that some stored comparison is likely wrong, but not how to correct the order, so the repair collects new data. At a trigger, set $g=(\widehat\mu_a-\widehat\mu_b)/2>0$, $\eta=1/(8d)$, and
\begin{equation}\label{eq:batch}
 w=\frac{g}{4d},\qquad
 \nrep=\left\lceil\frac{8d^2}{g^2}\log\frac{2d}{\eta}\right\rceil.
\end{equation}
The learner plays $\nrep$ fresh cover cycles without queries. Each cycle gives every arm one \emph{designated} observation (from $B$ for basis arms, and from its own exchange for each outside arm). The mean $x_i$ of these $\nrep$ samples defines the interval $J_i=[x_i-w,x_i+w]$. All observations also enter the global statistics.

Refinement then splits blocks using these intervals. Within each block, we connect arms whose intervals overlap and replace the block by the resulting connected components, ordered from high to low. If the local confidence bounds hold at the trigger, \eqref{eq:trigger} gives $\mu_a-\mu_b>g$. If every interval also contains its mean, two means in one overlap component differ by at most $2dw=g/2$. So the triggering pair separates, while equal means in a block stay together. If $a$ and $b$ lie in different blocks, the learner first resets $\mathcal P$ to the single block $([d])$, since every stored comparison points backward in $\sigma$ and a true violation across blocks contradicts the current block order. Blocks keep their relative order, and arms inside a component keep their old priority, which gives the next $\sigma$. The repair always ends after $v\nrep$ rounds, even if no block splits.

In Algorithm~\ref{alg:split}, $\textsc{Observe}(A,1)$ plays $A$ and updates global and local statistics. During repairs, $\textsc{Observe}(A,0)$ updates only the global ones. Appendix~\ref{app:algorithm-details} gives the full routines. The state uses $O(d)$ words.\footnote{Memory is counted in the word-RAM model. Cover actions are reconstructed from the basis and partners, so they are not stored.}
\begin{remark}[Length of a uniform repair]\label{rem:repair}
A repair lasts $v\nrep=O(d^3g^{-2}\log d)$ rounds, which is long when the triggering gap $g$ is small. We use it because it samples every arm equally, so one confidence level covers all intervals and the analysis stays simple. Appendix~\ref{app:variants} analyzes cheaper alternatives, and the practical variant of Section~\ref{sec:experiments} rebuilds directly instead of repairing.
\end{remark}

\begin{algorithm}[t]
\caption{ECR-KL (core policy with uniform repair)}\label{alg:split}
\begin{algorithmic}[1]
\Require arms $E=[d]$, rank $r$, independence oracle $\mathcal O$
\State $t\gets1$; \ $(N_i,S_i)\gets(0,0)$ for all $i\in E$; \ $\mathcal P\gets([d])$; \ $\sigma\gets(1,\ldots,d)$
\Loop \Comment{one episode per iteration}
  \State $(B,j_\sigma,\mathcal G_\sigma,\mathcal E_\sigma)\gets\Call{Build}{\sigma}$ \Comment{the only oracle calls}
  \State $(n_i,s_i)\gets(0,0)$ for all $i\in E$; \ $\epage\gets0$
  \State $\Call{Observe}{A,1}$ for each $A\in\mathcal C_\sigma$ in cover order \Comment{initial cover}
  \State $e\gets\Call{Trig}{\mathcal E_\sigma,n,s,\epage}$ \Comment{first violated edge, or $\varnothing$}
  \While{$e=\varnothing$}
    \State $A\gets B$ if $\epage-v$ is even, else $A\gets A_t^{\rm UCB}$ from \eqref{eq:optimistic-action} \Comment{forced or optimistic}
    \State $\Call{Observe}{A,1}$
    \State $e\gets\Call{Trig}{\mathcal E_\sigma,n,s,\epage}$
  \EndWhile
  \State $(a,b)\gets e$; \ $g\gets(s_a/n_a-s_b/n_b)/2$
  \State $(J_i)_{i\in E}\gets\Call{Repair}{B,j_\sigma,g}$ \Comment{fresh batch, global statistics only}
  \State $(\mathcal P,\sigma)\gets\Call{Refine}{\mathcal P,\sigma,a,b,(J_i)_{i\in E}}$
\EndLoop
\end{algorithmic}
\end{algorithm}

\section{Finite structural queries and optimal regret}\label{sec:upper}
For Algorithm~\ref{alg:split}, the number $L$ of distinct mean levels controls the expected number of builds, although the algorithm takes neither $L$ nor any gap as input.
\begin{samepage}
\begin{theorem}[Finite queries and optimal regret]\label{thm:split}
Consider any loopless rank-$r$ matroid on $d$ arms and any $\mu\in(0,1)^d$, and let $L=|\{\mu_i:i\in[d]\}|$. Then Algorithm~\ref{alg:split} has the following properties.
\textup{(i)} It uses $O(d)$ words of memory.
\textup{(ii)} Its total number of queries satisfies
\begin{equation}\label{eq:querybound}
 \E Q_\infty\le\frac{4dL}{d+L+1}c_{d,r}<2dc_{d,r}.
\end{equation}
\textup{(iii)} The number $\tau_{\rm last}$ of reward rounds before its last build satisfies $\E\tau_{\rm last}<\infty$, and the last certificate is correct almost surely.
\textup{(iv)} With $f$ from \eqref{eq:index}, there is a constant $A_\mu<\infty$, depending only on $(\mathcal M,\mu)$, such that for all $T\ge1$,
\begin{equation}\label{eq:regret-bound}
 R_\mu(T)\le C^\star(\mu)f(T)+A_\mu(\sqrt{f(T)}+1),
 \qquad \lim_{T\to\infty}\frac{R_\mu(T)}{\log T}=C^\star(\mu).
\end{equation}
In particular, Algorithm~\ref{alg:split} is uniformly efficient. If $E_+=\varnothing$, then $\sup_T R_\mu(T)<\infty$.
\end{theorem}
\end{samepage}

\begin{remark}[Beyond the expectation, and a price per query]\label{rem:query-cost}
Each build makes at most $c_{d,r}$ queries, so $Q_\infty\le c_{d,r}K$, where $K$ is the number of builds. Lemma~\ref{lem:build-count} in Appendix~\ref{app:repair-control} shows that $\PP(K\ge M)\le2^{d/(2d-1)}e^{-\lambda_dM}$ for every integer $M\ge1$, with $\lambda_d=\log 2/(2d-1)-\log(1+1/(4d))>0$. A run with many more queries than \eqref{eq:querybound} is therefore exponentially unlikely.

Suppose now that each query costs $c>0$ in the units of regret, and let $J_T=R_\mu(T)+c\,\E Q_T$. Since $Q_T\le Q_\infty$, Theorem~\ref{thm:split} gives
\[
 J_T\le C^\star(\mu)f(T)+A_\mu\bigl(\sqrt{f(T)}+1\bigr)+c\,\frac{4dL}{d+L+1}\,c_{d,r},
\]
where the query term does not depend on $T$. An uncached greedy scan in every round, as in KL-OSM, makes at least $r$ queries per round, so its query term grows linearly in $T$. For MAUB, the query term grows with the number of update rounds, $O_\mu(\log\log T)$.
\end{remark}

To bound the number of queries, we count refinements. Call a completed refinement \emph{bad} if a local confidence bound fails at its trigger or some designated batch mean satisfies $|x_i-\mu_i|>w$. Otherwise, call it good.
\begin{lemma}[Refinement progress]\label{lem:progress}
Fix a sample path and an integer $R\ge0$ such that at least $R$ refinements are completed, and let $H_{\rm err}$ be the number of bad refinements among the first $R$. The number $K_R=R+1$ of builds made before the $(R+1)$st refinement satisfies
\begin{equation}\label{eq:progress-main}
 K_R\le L+(3d-L-1)H_{\rm err}.
\end{equation}
\end{lemma}
A good refinement never splits equal means, so an error-free run uses at most $L$ builds (Appendix~\ref{app:repair-control}).

\begin{proof}[Proof outline of Theorem~\ref{thm:split}]
We control three quantities in turn: the number of builds, the time an incorrect certificate survives, and the number of suboptimal selections under a correct certificate. We state each ingredient in the form used in Appendix~\ref{app:regret}, where the full proofs are.

\emph{Number of builds.} Let $\mathcal H^{\rm b}_k$ be the history right after build $k$. The local samples of episode $k$ are fresh given $\mathcal H^{\rm b}_k$, so Hoeffding's inequality and a union bound over arms give, at every age $\epage$ (Lemma~\ref{lem:episode-errors}),
\begin{equation}\label{eq:outline-errors}
\begin{aligned}
 \PP\bigl(\exists i:|\widehat\mu_i-\mu_i|>\rho(n_i,\epage)\bigm|\mathcal H^{\rm b}_k\bigr)&\le\frac{\alpha}{2\epage^5},\\
 \PP\bigl(\text{episode $k$ ends in a bad refinement}\bigm|\mathcal H^{\rm b}_k\bigr)&\le p_{\rm err}:=\alpha+\eta=\frac1{4d}.
\end{aligned}
\end{equation}
The second bound adds the probability $\eta$ that the fresh repair batch puts some mean outside its interval. Let $H_M$ count bad refinements among the first $M$ episodes. Lemma~\ref{lem:progress} gives $K\wedge M\le L+(3d-L-1)H_M$ on every path, and \eqref{eq:outline-errors} gives $\E H_M\le p_{\rm err}\E(K\wedge M)$. Hence
\[
 \E(K\wedge M)\le L+(3d-L-1)p_{\rm err}\,\E(K\wedge M).
\]
Since $(3d-L-1)p_{\rm err}=(3d-L-1)/(4d)<1$, we can rearrange and let $M\to\infty$:
\[
 \E K\le\frac{L}{1-(3d-L-1)/(4d)}=\frac{4dL}{d+L+1}.
\] Each build uses at most $c_{d,r}$ queries, which proves \eqref{eq:querybound}. Conditioning on $\mathcal H^{\rm b}_k$ one build at a time also gives $K$ a geometric tail (Lemma~\ref{lem:build-count}), so every moment of $K$ is finite.

\emph{Detection of an incorrect certificate.} By Lemma~\ref{lem:regular}, an incorrect certificate either inverts a chain edge, $\mu_{b_{h+1}}>\mu_{b_h}$, or has an outside arm $i$ with $\mu_i>\mu_{j_\sigma(i)}$. In the first case, the forced plays of $B$ sample both endpoints in every other round, so both have at least $(\epage-v)/2$ local samples at age $\epage$. Once the local means lie within their radii, the edge with gap $\gamma=\mu_{b_{h+1}}-\mu_{b_h}$ satisfies
\[
 \widehat\mu_{b_{h+1}}-\widehat\mu_{b_h}\ge\gamma-\rho(n_{b_{h+1}},\epage)-\rho(n_{b_h},\epage)
 >2\bigl[\rho(n_{b_{h+1}},\epage)+\rho(n_{b_h},\epage)\bigr]
\]
as soon as $3[\rho(n_{b_{h+1}},\epage)+\rho(n_{b_h},\epage)]<\gamma$. With $\Lambda(\epage)=\log(4d\epage^6/\alpha)$ and both counts at least $(\epage-v)/2$,
\[
 3\bigl[\rho(n_{b_{h+1}},\epage)+\rho(n_{b_h},\epage)\bigr]
 \le6\sqrt{\frac{\Lambda(\epage)}{\epage-v}}<\gamma
 \qquad\text{whenever}\qquad
 \epage-v>\frac{36\,\Lambda(\epage)}{\gamma^2}.
\]
In the second case, call $U_i(t)-U_{j_\sigma(i)}(t)$ the index gain of $i$, and charge each optimistic round to the selected outside arm with the largest index gain. Lemma~\ref{lem:escape} shows that an arm with $\mu_i\le\mu_{j_\sigma(i)}$ receives only $O_\mu(f(t))$ charges, apart from rounds with index underestimation. So the other optimistic rounds are charged to arms with $\mu_i>\mu_{j_\sigma(i)}$, one of which receives order $\epage/q$ local samples, and its edge fails the test as in the first case. Lemma~\ref{lem:escape} combines the two cases: if episode $k$ starts at round $\tau_k$ and has not triggered by age $\epage$, then
\begin{equation}\label{eq:outline-escape}
 \epage\le C_\mu\{f(\tau_k+\epage+1)+H+H_k+Z_k(\epage)+1\}.
\end{equation}
Here $H$ and $H_k$ are the times after which the global and the local means of episode $k$ stay within their confidence radii, both with exponential tails, and $Z_k(\epage)$ counts the rounds of the episode at which some index lies below its mean.

\emph{Summing over episodes.} Let $W_T$ count the rounds through $T$ that belong to episodes with an incorrect certificate, and let $s_T\le T$ be the last such round. By \eqref{eq:outline-errors}, a correct certificate triggers at age $\epage$ with probability at most $\alpha/(2\epage^5)$, so the total length $\Upsilon$ of completed correct episodes satisfies $\E\Upsilon\le\alpha\E K$. Each repair lasts at most a constant $\kappa_d$ times the episode that triggered it. Every round before $s_T$ is therefore an incorrect learning round, part of a completed correct episode, or a repair round, and
\[
 s_T\le(1+\kappa_d)(W_T+\Upsilon)+1.
\]
Summing \eqref{eq:outline-escape} over the at most $K$ incorrect episodes up to $s_T$, and using $f(t)\le C\log(\mathrm e+s_T)$ for $t\le s_T+1$, gives
\[
 W_T\le a_\mu K\log(\mathrm e+W_T)+\Xi_\mu,\qquad \E \Xi_\mu<\infty,
\]
where $\Xi_\mu$ collects $H$, the $H_k$, the underestimation counts, and $\log(1+\Upsilon)$, and does not depend on $T$. The logarithm is concave, so $a\log(\mathrm e+w)\le a\log(\mathrm e+2a)+w/2$ for $a,w\ge0$, and therefore
\[
 w\le a\log(\mathrm e+w)+b\quad\Longrightarrow\quad w\le 2a\log(\mathrm e+2a)+2b.
\]
With $a=a_\mu K$, this bounds $W_T$ by an integrable random variable that does not depend on $T$. Monotone convergence gives $\E W_\infty<\infty$, and the same decomposition bounds the expected repair time and $\E\tau_{\rm last}$ (Lemma~\ref{lem:finite-transient}). An incorrect final certificate would make $W_\infty$ infinite, so the last certificate is correct almost surely.

\emph{Regret.} Incorrect episodes, repairs, initial covers, and rounds with an index below its mean cost $O_\mu(1)$ in expectation, the last because $\E\sum_t\one\{\exists i:U_i(t)<\mu_i\}<\infty$ for our choice of $f$ (Lemma~\ref{lem:undercoverage}). On every other round, the certificate is correct, so $B$ is optimal and each partner has mean $m_i$, and
\[
 \mu^\star-\mu(A_t)=\sum_{i\in A_t\cap E_+}\Delta_i.
\]
For $i\in E_+$, let $M_i(T)$ count its selections on these rounds. Each selection needs $U_i(t)\ge U_{j_\sigma(i)}(t)\ge m_i$. The map $p\mapsto\kl(p,m_i)$ is convex with derivative $-a_i$ at $\mu_i$, where $a_i=\log\frac{m_i(1-\mu_i)}{\mu_i(1-m_i)}$, so $\kl(p,m_i)\ge I_i-a_i(p-\mu_i)$. If $i$ has $n$ observations and empirical mean $\bar\mu_{i,n}$, then $U_i(t)\ge m_i$ requires $n\kl(\bar\mu_{i,n},m_i)\le f(T)$, and hence
\[
 \bar\mu_{i,n}-\mu_i\ge\frac{I_i-f(T)/n}{a_i}.
\]
For $n>f(T)/I_i$, Hoeffding's inequality bounds the probability of this deviation by $\exp\{-2n(I_i-f(T)/n)^2/a_i^2\}$. Each value of $n$ is used at most once across all episodes, because every selection increases the global count. Summing over $n$ gives the classical KL-UCB count (Lemma~\ref{lem:retained-count})
\[
 \E M_i(T)\le\frac{f(T)}{I_i}+O_\mu\bigl(\sqrt{f(T)}+1\bigr).
\]
Summing $\Delta_i\E M_i(T)$ over $i\in E_+$ gives \eqref{eq:regret-bound}, and regret is bounded when $E_+=\varnothing$. The matching lower bound is Proposition~\ref{prop:benchmark}.
\end{proof}
ECR-KL never announces its last query. A policy that does announce it must already know the whole matroid, which costs exponentially many queries at balanced rank:
\begin{proposition}[Observable completion]\label{prop:completion-main}
Let a universally feasible, uniformly efficient policy have a stopping time $\tau_{\rm comp}$ after which it makes no query. On $\{\tau_{\rm comp}<\infty\}$, the answers received by $\tau_{\rm comp}$ determine the matroid almost surely. On a hidden uniform matroid $U_{r,d}$ with $2\le r<d$, the policy therefore makes at least $\binom dr$ queries by $\tau_{\rm comp}$ on this event.
\end{proposition}

\section{Query lower bound and distinct means}\label{sec:lower}
Even with the optimal basis and all means fixed, the optimal sampling rates depend on the exchange partners, so the number of queries must grow with $d$.
\begin{theorem}[Query lower bound]\label{thm:information}
Let $2\le r<d$, and let a universally feasible, uniformly efficient policy satisfy $R_\mu(T)/\log T\to C^\star(\mu)$ on every loopless rank-$r$ instance with a unique optimal basis. Then there is a family of $r^{d-r}$ loopless rank-$r$ instances that share one mean vector, with distinct entries, and one unique optimal basis, such that the average of $\E Q_\infty$ over the family is at least $(d-r)\log_2r$. In particular, some instance satisfies
\[
 \E Q_\infty\ge(d-r)\log_2r.
\]
The conclusion still holds if the policy is required to attain $C^\star(\mu)$ only on instances with distinct means.
\end{theorem}

\begin{proof}[Proof outline of Theorem~\ref{thm:information}]
We build $r^q$ instances, $q=d-r$, that a learner can tell apart only through its oracle answers, and then count the information these answers carry. Take anchors $b_1,\ldots,b_r$ with means $\nu_1<\cdots<\nu_r$ and outside arms $e_1,\ldots,e_q$ with distinct means $p_i<\nu_1$. A label $\theta\in[r]^q$ places $e_i$ in the capacity-one group of anchor $b_{\theta_i}$, as in Example~\ref{ex:intro-two-groups}. Every instance has the same means and the same optimal basis $\{b_1,\ldots,b_r\}$, and in instance $\theta$ the partner of $e_i$ is $b_{\theta_i}$. Draw $\Theta$ uniformly from $[r]^q$, independently of the reward streams and the policy randomness $\Omega$, and let $\mathsf Z_T$ be the string of oracle answers received by round $T$. Given $\Omega$, the learner's actions are a function of $\mathsf Z_T$, so its sampling counts are functions of $(\Omega,\mathsf Z_T)$.

\emph{The sampling counts reveal the label.} On instance $\theta$, the regret is $\sum_i(\nu_{\theta_i}-p_i)\E N_{e_i}(T)$, and the benchmark is $C^\star=\sum_i(\nu_{\theta_i}-p_i)/\kl(p_i,\nu_{\theta_i})$. The change-of-measure argument behind Proposition~\ref{prop:benchmark}, applied to $e_i$, forces $N_{e_i}(T)\ge(1-\epsilon)\log T/\kl(p_i,\nu_{\theta_i})$ with probability tending to one. Since the regret attains $C^\star\log T$ and every term has a positive weight, no arm can be sampled more on average either. Lemma~\ref{lem:allocation-exact} makes this precise:
\[
 \E_\theta\Bigl|\frac{N_{e_i}(T)}{\log T}-\frac1{\kl(p_i,\nu_{\theta_i})}\Bigr|\longrightarrow0\qquad(i\in[q]).
\]
The map $\nu\mapsto\kl(p_i,\nu)$ increases strictly on $(p_i,1)$, so these limits differ across labels. A decoder $\widehat\theta_T$ that picks, for each $i$, the label whose limit is closest to $N_{e_i}(T)/\log T$ therefore has error probability $\eta_T=\PP(\widehat\theta_T\ne\Theta)\to0$, by Markov's inequality and a union bound over $i$.

\emph{Only the answers carry information about $\Theta$.} Fix $\Omega$. If one terminal answer string were a proper prefix of another, the two runs would agree up to the end of the shorter string and would then make no further query, a contradiction. The answer strings therefore form a prefix-free binary code, and the Kraft inequality bounds their entropy by their expected length (Lemma~\ref{lem:answer-code}). Fano's inequality bounds the uncertainty left after decoding. In bits and with $h_2$ the binary entropy,
\[
 q\log_2r-h_2(\eta_T)-\eta_T\,q\log_2r
 \le H(\Theta)-H(\Theta\mid\Omega,\mathsf Z_T)
 =\mathbb I(\Theta;\mathsf Z_T\mid\Omega)
 \le H(\mathsf Z_T\mid\Omega)
 \le\E Q_T.
\]
Letting $T\to\infty$, the average of $\E Q_\infty$ over the $r^q$ instances is at least $q\log_2r$, so some instance attains the bound. Appendix~\ref{app:information} gives the full proof.
\end{proof}

\paragraph{Distinct means.}
When all means are distinct, a full sort can replace the repeated refinements. Full-Order ECR-KL retains the cover, action rule, and local test, with $\alpha=\eta=1/8$. After each trigger, it estimates the entire mean order in one ordering phase: it collects fresh cover cycles until all arm confidence intervals are pairwise disjoint, then sorts the arms and rebuilds.

\begin{theorem}[Full-Order ECR-KL under distinct means]\label{thm:batch}
On every instance with pairwise distinct arm means, Full-Order ECR-KL is uniformly efficient, satisfies \eqref{eq:regret-bound}, uses $O(d)$ words of memory, has $\E\tau_{\rm last}<\infty$, and obeys
\[
 \E Q_\infty\le\frac{113}{49}c_{d,r}.
\]
Consequently, at balanced rank, the minimax value of $\E Q_\infty$ on the distinct-means submodel, over the policies of Theorem~\ref{thm:information}, is $\Theta(d\log d)$.
\end{theorem}
\begin{proof}[Proof outline of Theorem~\ref{thm:batch}]
An ordering phase stops only when all confidence intervals are pairwise disjoint, and disjoint intervals that contain the means give the correct order. Given the history at its start, the intervals contain the means with probability at least $1-\eta$, and the phase length has an exponential tail. A correct order gives a correct certificate, whose fresh test triggers with probability at most $\alpha$. So another phase starts with conditional probability at most
\[
 p_{\rm next}=\eta+(1-\eta)\alpha=\tfrac18+\tfrac78\cdot\tfrac18=\tfrac{15}{64},
 \qquad \E K\le1+(1-p_{\rm next})^{-1}=113/49,
\]
where $K$ counts builds. Successive conditioning gives $K$ a geometric tail, so the total ordering time is integrable. The detection, summation, and regret arguments for Theorem~\ref{thm:split} then apply with ordering phases in place of repairs (Appendix~\ref{app:batch}).
\end{proof}

\section{Experiments}\label{sec:experiments}
\paragraph{Policies and setup.}
We ask how many queries ECR-KL saves, at what regret cost, and whether its repair behaves as the analysis predicts. Core repairs are long (Remark~\ref{rem:repair}), so the policy comparisons run a practical variant of ECR-KL (Appendix~\ref{app:exp-comparisons}). It keeps the certificate, the cover, and the action rule of Algorithm~\ref{alg:split}, whose optimistic plays may swap several outside arms into the basis at once. It adds three steps, each of which keeps the regret guarantee and adds a finite query cost (Appendix~\ref{app:variants}). First, it spends at most $d-r$ queries to test for a capacity-one partition matroid, where KL-UCB inside each group suffices. Second, it starts with a $2048$-round initialization. Third, after a trigger it rebuilds the certificate in empirical-mean order (at most $d$ times) in place of a repair. It also adds a test on the global statistics. Our baseline, KL-greedy, runs greedy with oracle checks on the KL-UCB indices \eqref{eq:index} in every round. Its \emph{structural-cache} version reuses the groups of its latest build to skip some of these queries. All policies keep the same 16-entry cache of past oracle answers. We call a query \emph{external} when this cache cannot answer it. Suite A has $8$ partition and graphic instances, Suite B has $12$ binary-linear, capacity-two, and sparse-paving instances, and Suite C has $4$ instances with tied means (Appendix~\ref{app:exp-protocol}). Every comparison uses $T=10^6$ and eight shared reward streams, and $\pm$ gives the half-width of a $95\%$ interval over seed-level averages on fixed instances. Each query count also charges the policy for one shared attempt to recognize components with at most eight arms.
 Table~\ref{tab:policies} summarizes the five policies.
\begin{table}[t]
\centering
\caption{Policies in the experiments. All policies use the KL-UCB indices \eqref{eq:index} and the same 16-entry cache of oracle answers. Appendix~\ref{app:variants} proves the guarantees of the practical variant, and Appendix~\ref{app:exp-comparisons} gives its parameters.}\label{tab:policies}
\small
\begin{tabular}{@{}lll@{}}
\toprule
Policy & Structural access & After a failed test \\
\midrule
Core ECR-KL (Algorithm~\ref{alg:split}) & one build per episode & uniform repair, block refinement \\
Practical ECR-KL & capacity-one test, $2048$-round & rebuild in empirical-mean order \\
 & bootstrap prefix, builds & (at most $d$ times), global test \\
\quad + refreshes & as practical ECR-KL & as practical, plus three \\
 & & scheduled rebuilds \\
KL-greedy & greedy with oracle checks & -- \\
 & in every round & \\
\quad + structural cache & reuses the groups of its & -- \\
 & latest build & \\
\bottomrule
\end{tabular}
\end{table}

\begin{table}[t]
\centering
\caption{Mean pseudo-regret $R$ and mean external queries $Q$ at $T=10^6$, with $95\%$ intervals over eight seeds. Graphic and binary-linear columns average four instances each (Table~\ref{tab:recognition-baseline}), and the refresh study averages $16$ instances (Table~\ref{tab:refresh-summary}). All counts include the shared recognition step. The two greedy policies take the same actions, so they have the same regret. Refreshes were run only in the refresh study, so dashes mark settings without such runs.}\label{tab:exp-summary}
\setlength{\tabcolsep}{3.5pt}
\begin{tabular}{@{}lrrrrrr@{}}
\toprule
 & \multicolumn{2}{c}{Graphic} & \multicolumn{2}{c}{Binary linear} & \multicolumn{2}{c}{Refresh study}\\
\cmidrule(lr){2-3}\cmidrule(lr){4-5}\cmidrule(l){6-7}
Policy & $R$ & $Q$ & $R$ & $Q$ & $R$ & $Q$\\
\midrule
Practical ECR-KL & $3\,633\pm294$ & $514$ & $4\,029\pm373$ & $465$ & $6\,509\pm213$ & $494$\\
\quad + three refreshes & --- & --- & --- & --- & $4\,973\pm145$ & $558$\\
KL-greedy & $2\,895\pm110$ & $114\,101$ & $3\,314\pm155$ & $10\,957$ & $4\,824\pm88$ & $39\,224$\\
\quad with structural cache & $2\,895\pm110$ & $8\,504$ & $3\,314\pm155$ & $18\,740$ & $4\,824\pm88$ & $19\,725$\\
\bottomrule
\end{tabular}
\end{table}

\paragraph{Queries and regret.}
On graphic instances (Table~\ref{tab:exp-summary}), practical ECR-KL makes $514$ external queries per run, against $114\,101$ for KL-greedy, at $25.5\%$ higher mean pseudo-regret. On binary-linear instances, the counts are $465$ and $10\,957$, at $21.6\%$ higher regret. So ECR-KL trades a moderate regret increase for two orders of magnitude fewer queries on graphic instances and one order on binary-linear instances. Even with its structural cache, greedy makes $16.5$ and $40.3$ times as many queries as ECR-KL. KL-greedy recomputes the best basis from the current indices in every round, while a certificate built on early, noisy means can keep a feasible partner that is not of minimum mean until a test rejects it. The refresh study below tests whether this explains the regret gap.

\begin{figure}[t]
\centering
\includegraphics[width=\linewidth]{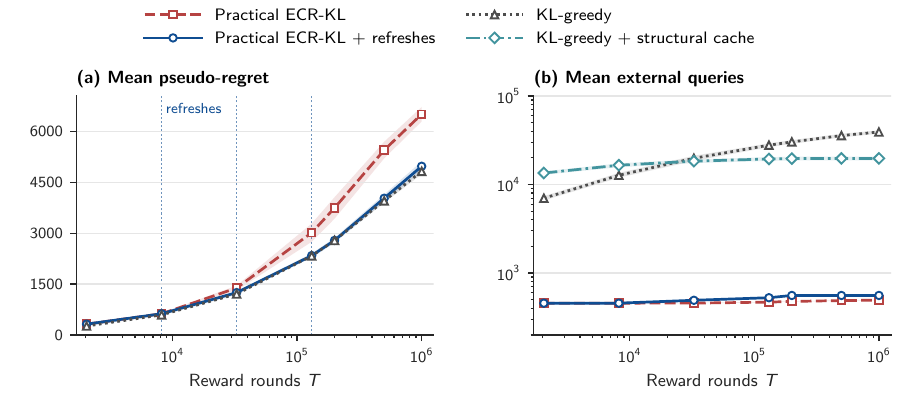}
\caption{Refresh study on 16 graphic and binary-linear instances. (a)~Mean pseudo-regret. Dotted vertical lines mark the three refreshes. KL-greedy with the structural cache takes the same actions as KL-greedy, so its regret curve is the same and is not drawn. (b)~Mean external queries on a log scale, including recognition, initialization, and rebuilds. Shaded bands are $95\%$ $t$-intervals over eight seed-level averages. With refreshes, ECR-KL comes within $3.1\%$ of the regret of KL-greedy while making $70$ times fewer queries.}\label{fig:parallel-results}\label{fig:refresh-regret}\label{fig:refresh-queries}
\end{figure}

\paragraph{Refreshes.}
Practical ECR-KL rebuilds only after a trigger, so a certificate built from early, noisy means can stay in use. A \emph{refresh} rebuilds it from the current empirical means at a fixed round and keeps every observation. We schedule refreshes after rounds $8192$, $32768$, and $131072$ on $16$ new graphic and binary-linear instances. Three refreshes cut the mean pseudo-regret from $6509$ to $4973$ ($23.6\%$, paired difference $-1536\pm276$) for $65\pm3$ extra external queries. The refreshed policy makes $558$ external queries, against $39\,224$ for KL-greedy, at $3.1\%$ higher regret (Figure~\ref{fig:parallel-results}).

\paragraph{Larger stress instances.}
The comparisons above are favorable to ECR-KL, and Appendix~\ref{app:exp-initialization} also reports a less favorable one. On eight larger partition and graphic instances with small exchange gaps, serial ECR-KL with a bootstrap prefix and targeted repair makes about $558$ queries per run, against $21$ million for KL-OSM, but its mean regret is $8.02$ times that of KL-OSM (Table~\ref{tab:stress-aggregate}). All $25$ repairs that start in this study are still running at $T=10^6$, and only $7$ of $128$ runs have a correct active certificate. Repairs triggered by small gaps are long (Remark~\ref{rem:repair} gives the uniform case), and the practical variant avoids them by rebuilding directly.

\paragraph{Certificate repair.}
On the $12$ binary-linear, capacity-two, and sparse-paving instances of Suite B (Appendix~\ref{app:exp-protocol}), all $96$ ECR-KL runs at $T=10^6$ store an optimal basis, but only $57$ satisfy every comparison of their certificate. A flat query count therefore does not show that the certificate is correct. Since these runs never start a repair, we give the core algorithm a certificate with one wrong comparison, an outside arm whose mean is $\Delta$ above its partner's (Appendix~\ref{app:exp-repair}). In all $192$ runs ($4\le d\le32$), the trigger fires once on this comparison and the repaired certificate is correct. At $\Delta=0.1$, the trigger fires after about $1.3\times10^5$ rounds for every $d$, but at $d=32$ the median uniform repair takes $529$ to $544$ million rounds, as the repair length \eqref{eq:batch} predicts with $g\approx\Delta/2$ (Tables~\ref{tab:repair-duration} and~\ref{tab:repair-large}).

\section{Related work}\label{sec:related}
\paragraph{Optimal regret in combinatorial semi-bandits.}
Asymptotically optimal bandit algorithms rest on two classical ingredients. Change-of-measure lower bounds \citep{lai1985,graves1997} fix how often each suboptimal arm must be sampled, and KL-UCB indices \citep{garivier2011} sample each arm at exactly this rate for one-parameter families such as Bernoulli rewards. Combinatorial semi-bandit algorithms built on these tools \citep{gai2012,chen2013,combes2015,cuvelier2021} compute, in every round, a feasible set that maximizes an optimistic estimate of the reward, so they solve a combinatorial optimization problem over the feasible family in every round. For matroids, greedy solves this problem, and the matroid bandits of \citet{kveton2014} run greedy on optimistic indices in every round. \citet{talebi2016} then derived the instance-dependent benchmark $C^\star(\mu)$ for Bernoulli matroid semi-bandits and attained it with KL-OSM, which runs a greedy pass on KL-UCB indices, with independence checks, in every round. Our Proposition~\ref{prop:benchmark} is their lower bound, extended to arbitrary ties, and our target is the same coefficient.

\paragraph{Fewer calls to the structural oracle.}
Two recent works reduce how often the learner consults the structure. \citet{kim2025} study combinatorial semi-bandits with an optimization oracle and call it only at the starts of $O(\log\log T)$ epochs. Their adaptive and scheduled variants keep worst-case regret of order $\widetilde O(\sqrt{T})$ while making $O(d\log\log T)$ oracle calls, so the number of calls grows with the horizon, slowly but without bound. MAUB \citep{delage2025} is closer to our setting. It uses the unimodal structure of matroid bases under single exchanges \citep{combes2014}, compares the current leader basis with one randomized challenger per round, and limits its oracle interactions to $O_\mu(\log\log T)$ rounds. Both lines of work show that structural access can grow much more slowly than $T$. Our question is whether it needs to grow at all, and our answer requires a different object: instead of revisiting the structure on a schedule, ECR-KL stores a certificate and revisits the structure only when rewards contradict it.

\paragraph{Other limited resources.}
Several lines of work limit a different resource than the total number of oracle queries. Batched bandits \citep{perchet2016,gao2019} limit the number of rounds at which the policy may change, and bandits with switching constraints \citep{simchilevi2019} limit the number of switches, so they restrict when the policy may adapt. Other works reduce the computation per round. \citet{perrault2019} exploit the structure of the uncertainty to make matroid semi-bandit algorithms efficient, and \citet{tzeng2024} maintain an approximate maximum-weight basis dynamically, so that each round takes time sublinear in the number of arms for uniform, partition, and graphic matroids while the regret matches that of CUCB. On the algorithmic side, \citet{blikstad2023} design fast matroid algorithms for a dynamic oracle, whose queries are cheap when they differ little from earlier ones. In our setting, a learner may change its action in every round and may spend any computation, and only the oracle queries are counted.

\paragraph{Learning a matroid from queries.}
Without rewards, a learner can recover structure from oracle queries alone. In exact learning \citep{angluin1988}, the goal is to identify a hidden object, and \citet{coullard1996} relate independence and port oracles for matroids and apply them to learning matroids from queries. Parallel basis search \citep{karp1988,khanna2025graphic} asks how many adaptive rounds of independence queries are needed to find a basis, and \citet{banihashem2026} charge each query by its size and show that a basis costs quadratically many query units in general. Our setting sits between these problems and bandit learning. Theorem~\ref{thm:information} shows that an optimal learner must learn more than an optimal basis, while Theorem~\ref{thm:split} and Proposition~\ref{prop:completion-main} show that it need not, and in general cannot cheaply, learn the whole matroid. The rewards decide which part of the structure is worth learning.

\section{Conclusion and limitations}\label{sec:limitations}
ECR-KL attains $C^\star(\mu)$ at every mean vector with finitely many queries in expectation. The certificate it stores is small, a basis and one exchange partner per outside arm, and rewards alone decide when it must be rebuilt.

\paragraph{Limitations.}
The main limitation is the transient, the time before the last build. The expected query bound does not depend on the spacing of the mean levels. The time to the last build can, even when the smallest spacing lies between two suboptimal arms and does not enter $C^\star(\mu)$. For Full-Order ECR-KL with ordering gap $0.01$, none of the $16$ runs completes its first ordering phase by round $10^6$ (Table~\ref{tab:adaptive-gap}). The uniform repair of the core policy is also slow in practice (Remark~\ref{rem:repair}), which is why our comparisons use a practical variant. Our analysis assumes a noiseless oracle, independent Bernoulli rewards with means in $(0,1)$, and exact KL indices.

\paragraph{Open problems.}
When ties are allowed and $L$ is unknown, our upper and lower bounds on the expected number of queries differ by a factor of order $d$ at balanced rank. A known $L$ or components of bounded size close this gap (Appendix~\ref{app:batch} and Corollary~\ref{cor:components}). Other natural next steps are a transient governed only by positive insertion losses, noisy oracles, and sub-Gaussian rewards.

\section*{Use of AI tools}
Generative AI tools assisted with literature retrieval, manuscript organization and editing, proof checking, experimental design, and construction and checking of numerical diagnostics. The authors checked cited references against their sources and manually reviewed every AI-assisted claim, derivation, proof, and numerical conclusion against the stated assumptions and definitions. Numerical diagnostics served only as checks on the mathematical arguments. The public code release was prepared with the help of Claude Code, and the authors checked it against the original experiment code. The authors take full responsibility for all text, claims, proofs, experiments, and reported results.

\section*{Code and reproducibility}
Algorithm~\ref{alg:split} and the pseudocode in Appendix~\ref{app:algorithm-details} specify every routine of ECR-KL, and Appendix~\ref{app:variants} describes each variant used in the experiments. Appendices~\ref{app:auxiliary}--\ref{app:batch} contain complete proofs of all theoretical claims. Appendix~\ref{app:experiments} reports the experimental settings in full: the instances and how they are generated, policy parameters, initialization rules, horizons, numbers of seeds, the coupling of reward streams across policies, and the computation of uncertainty intervals. Appendix~\ref{app:validation} describes the structural and numerical checks of the implementation. Code that reproduces all experiments, together with a reference implementation of ECR-KL, is available at \url{https://github.com/nguyennam2017/ECR_KL}.
\input{appendix}

\vskip 0.2in
\bibliography{iclr2027_conference}
\end{document}

%% file: math_commands.tex
\usepackage{amsmath,amsfonts,bm}

\def\eqref#1{(\ref{#1})}

\def\1{\bm{1}}

\DeclareMathAlphabet{\mathsfit}{\encodingdefault}{\sfdefault}{m}{sl}
\SetMathAlphabet{\mathsfit}{bold}{\encodingdefault}{\sfdefault}{bx}{n}

\newcommand{\E}{\mathbb{E}}

\newcommand{\PP}{\mathbb P}
\newcommand{\kl}{\operatorname{kl}}
\newcommand{\B}{\mathcal B}

\newcommand{\one}{\mathbf 1}

\counterwithin{theorem}{section}

\theoremstyle{definition}
\newtheorem{example}[theorem]{Example}
\newtheorem{remark}[theorem]{Remark}
\theoremstyle{plain}
\newtheorem{auxlemma}{Lemma}[section]
\theoremstyle{definition}
\theoremstyle{plain}
\newcommand{\cl}{\operatorname{cl}}
\newcommand{\epage}{\ell}
\newcommand{\nrep}{m_{\mathrm{rep}}}

%% file: figures/two_groups_tikz.tex
\begin{tikzpicture}[
 x=1cm,y=1cm,
 font=\small,
 basis/.style={circle,draw=black,fill=black,text=white,line width=.6pt,minimum size=.72cm,inner sep=0pt},
 outside/.style={circle,draw=black,fill=white,line width=.6pt,minimum size=.72cm,inner sep=0pt},
 group/.style={draw=black!55,dashed,line width=.5pt,rounded corners=3pt},
 swap/.style={-{Stealth[length=2.2mm]},line width=.7pt},
]
\foreach \ox/\lab in {0/{(a) $e$ is in the group of $b_1$}, 7.4/{(b) $e$ is in the group of $b_2$}}{
 \begin{scope}[shift={(\ox,0)}]
  \node[anchor=west] at (0,3.05) {\lab};
  \draw[group] (.2,.15) rectangle (2.6,2.55);
  \draw[group] (3.4,.15) rectangle (5.8,2.55);
  \node[font=\footnotesize] at (1.4,2.3) {group 1};
  \node[font=\footnotesize] at (4.6,2.3) {group 2};
  \node[basis] at (1.4,1.6) {$b_1$};
  \node[basis] at (4.6,1.6) {$b_2$};
  \node[anchor=west] at (1.85,1.6) {$\nu_1$};
  \node[anchor=west] at (5.05,1.6) {$\nu_2$};
 \end{scope}
}
\node[outside] (ea) at (1.4,.6) {$e$};
\node[anchor=west] at (1.85,.6) {$p$};
\draw[swap] (ea) -- (1.4,1.22);
\node[outside] (eb) at (12.0,.6) {$e$};
\node[anchor=west] at (12.45,.6) {$p$};
\draw[swap] (eb) -- (12.0,1.22);
\node[anchor=north west,align=left] at (0,-.05) {partner of $e$ is $b_1$, so $m_e=\nu_1$\\ samples of $e$: about $\log T/\kl(p,\nu_1)$};
\node[anchor=north west,align=left] at (7.4,-.05) {partner of $e$ is $b_2$, so $m_e=\nu_2$\\ samples of $e$: about $\log T/\kl(p,\nu_2)$};
\draw[black!35,line width=.4pt] (6.7,-1.1) -- (6.7,3.25);
\end{tikzpicture}

%% file: figures/graphic_example_tikz.tex
\begin{tikzpicture}[
 x=1cm,y=1cm,
 font=\small,
 vtx/.style={circle,fill=black,minimum size=4.5pt,inner sep=0pt},
 tree/.style={line width=1.6pt},
 outedge/.style={line width=.8pt,dashed},
 elab/.style={fill=white,inner sep=1.5pt},
 basis/.style={circle,draw=black,line width=1.2pt,fill=white,minimum size=.7cm,inner sep=0pt},
 outside/.style={circle,draw=black,line width=.6pt,dashed,fill=white,minimum size=.7cm,inner sep=0pt},
 group/.style={draw=black!55,dashed,line width=.5pt,rounded corners=3pt},
 cmp/.style={-{Stealth[length=2mm]},line width=.6pt},
]
\node[anchor=west] at (0,3.05) {(a) Graph, basis $B$, and outside edge $c$};
\node[anchor=west] at (7.1,3.05) {(b) Groups and tested comparisons};
\node[vtx,label=left:$u$] (u) at (.6,.7) {};
\node[vtx,label=above:$v$] (v) at (2.2,2.35) {};
\node[vtx,label=below:$w$] (w) at (3.8,.7) {};
\node[vtx,label=right:$x$] (x) at (5.6,1.75) {};
\draw[tree] (u) -- node[elab] {$a$} (v);
\draw[tree] (v) -- node[elab] {$b$} (w);
\draw[tree] (w) -- node[elab] {$e$} (x);
\draw[outedge] (u) -- node[elab] {$c$} (w);
\node[anchor=north west,align=left] at (0,.05) {priority $a\succ b\succ e\succ c$, so $B=(a,b,e)$\\ cycle $\{a,b,c\}$, so $\Gamma_B(c)=\{a,b\}$};
\foreach \x/\k in {7.9/1,9.9/2,11.9/3}{
 \draw[group] (\x-.75,.1) rectangle (\x+.75,2.55);
 \node at (\x,2.3) {$G_{\k}$};
}
\node[basis] (A) at (7.9,1.55) {$a$};
\node[basis] (Bb) at (9.9,1.55) {$b$};
\node[basis] (E) at (11.9,1.55) {$e$};
\node[outside] (C) at (9.9,.6) {$c$};
\draw[cmp] (Bb) -- (A);
\draw[cmp] (E) -- (Bb);
\draw[cmp] (C) -- (Bb);
\node[anchor=north west,align=left] at (7.1,.05) {feasible actions: $\{a,b,e\}$ and $\{a,c,e\}$\\ tested: $\mu_b\le\mu_a$, $\mu_e\le\mu_b$, $\mu_c\le\mu_b$};
\draw[black!35,line width=.4pt] (6.85,-1.1) -- (6.85,3.25);
\end{tikzpicture}

%% file: figures/ordinal_kl_overview_tikz.tex
\begin{tikzpicture}[
 x=1cm,y=1cm,
 font=\small,
 basis/.style={circle,draw=black,line width=1.2pt,fill=white,minimum size=.66cm,inner sep=0pt},
 outside/.style={circle,draw=black,line width=.6pt,dashed,fill=white,minimum size=.66cm,inner sep=0pt},
 chosen/.style={fill=black!18},
 group/.style={draw=black!55,dashed,line width=.5pt,rounded corners=3pt},
 cmp/.style={-{Stealth[length=1.9mm]},line width=.6pt},
 box/.style={draw=black,line width=.6pt,minimum height=.95cm,inner xsep=4pt,align=center},
 flow/.style={-{Stealth[length=2mm]},line width=.7pt},
 note/.style={font=\footnotesize},
]
\path[use as bounding box] (-.05,.05) rectangle (14.0,4.2);
\node[anchor=west] at (0,3.95) {(a) Certificate and groups};
\node[anchor=west] at (7.1,3.95) {(b) One episode of ECR-KL};
\draw[black!35,line width=.4pt] (6.75,.15) -- (6.75,4.1);
\foreach \x/\k in {.8/1,2.35/2,3.9/3,5.45/4}{
 \draw[group] (\x-.62,1.1) rectangle (\x+.62,3.5);
 \node at (\x,3.22) {$G_{\k}$};
}
\node[basis,chosen] (b1) at (.8,2.55) {$b_1$};
\node[basis] (b2) at (2.35,2.55) {$b_2$};
\node[basis,chosen] (b3) at (3.9,2.55) {$b_3$};
\node[basis] (b4) at (5.45,2.55) {$b_4$};
\node[outside,chosen] (i1) at (2.35,1.55) {$i_1$};
\node[outside] (i2) at (3.9,1.55) {$i_2$};
\node[outside,chosen] (i3) at (5.45,1.55) {$i_3$};
\draw[cmp] (b4) -- (b3);
\draw[cmp] (b3) -- (b2);
\draw[cmp] (b2) -- (b1);
\draw[cmp] (i1) -- (b2);
\draw[cmp] (i2) -- (b3);
\draw[cmp] (i3) -- (b4);
\node[note,anchor=north west,align=left] at (0,.92) {shaded: the feasible action $\{b_1,i_1,b_3,i_3\}$,\\ one arm from each group};
\node[box,double,double distance=1pt] (build) at (7.75,2.45) {Build\\[-1pt]{\footnotesize oracle}};
\node[box] (cover) at (9.4,2.45) {Cover\\[-1pt]{\footnotesize all arms}};
\node[box] (learn) at (12.2,2.45) {Learn and test\\[-1pt]{\footnotesize KL-UCB, local tests}};
\draw[flow] (build) -- (cover);
\draw[flow] (cover) -- (learn);
\draw[flow] ([xshift=5mm]learn.north) -- ++(0,.36) -| ([xshift=-5mm]learn.north);
\node[note,anchor=south,inner sep=1pt] at ($(learn.north)+(0,.36)$) {no trigger};
\node[box] (repair) at (12.2,.95) {Repair\\[-1pt]{\footnotesize fresh batch}};
\draw[flow] (learn.south) -- node[right,note] {trigger} (repair.north);
\draw[flow] (repair.west) -- (7.75,.95) -- (build.south);
\node[note,align=center] at (9.45,1.5) {only the build\\[-2pt] queries the oracle};
\end{tikzpicture}

%% file: appendix.tex
\clearpage
\appendix
\newenvironment{restated}[2]{\par\addvspace{\medskipamount}\noindent\textbf{#1}~(#2, restated)\textbf{.}\ \itshape\ignorespaces}{\par\addvspace{\medskipamount}}
\hypersetup{bookmarksnumbered=true}
\addtocontents{toc}{\protect\setcounter{tocdepth}{2}}
\section{Pseudocode and notation}\label{app:algorithm-details}
The subroutines below implement Algorithm~\ref{alg:split} with uniform repair. Full-Order and the variants in Appendices~\ref{app:batch}--\ref{app:variants} are specified separately.

\subsection{Notation and algorithm state}\label{app:algorithm-state}
The ordered blocks $\mathcal P$ record the comparisons that the learner still treats as unresolved, and refinement updates them after each repair. The groups $\mathcal G_\sigma$ instead certify feasible combinations of arms, and each build recomputes them from the resulting priority. Neither partition is assumed to describe the full matroid.

\begin{table}[ht]
\centering\normalsize
\caption{Notation and core algorithm state. Stored arrays have total length $O(d)$. Rows are grouped into instance notation, persistent state, episode state, and analysis-only quantities.}
\label{tab:algorithm-state}
\begin{tabular}{@{}>{\raggedright\arraybackslash}p{.21\linewidth}>{\raggedright\arraybackslash}p{.73\linewidth}@{}}
\toprule
State & Meaning and update rule \\
\midrule
\multicolumn{2}{@{}l}{\textit{Instance and benchmark}} \\[1pt]
$E,d,r,\mathcal M,\B$ & Ground set, number of arms, rank, matroid, and its family of bases. \\[3pt]
$\mu_i,\mu^\star,R_\mu(T)$ & Arm mean, optimal basis reward, and expected pseudo-regret. \\[3pt]
$B,B^\star,\Gamma_B(i),j_\sigma(i)$ & Stored basis, optimal basis, feasible removals $\Gamma_B(i)=C_B(i)\setminus\{i\}$, where $C_B(i)$ is the fundamental circuit of $i$ in $B$, and the stored exchange partner, also written $j(i)$ when the priority is clear. \\[3pt]
$\Delta_i,m_i,E_+$ & Insertion loss, threshold $m_i=\mu_i+\Delta_i$, and arms with positive insertion loss. \\[3pt]
$I_i,C^\star(\mu)$ & $I_i=\kl(\mu_i,m_i)$ for $i\in E_+$, and the optimal logarithmic regret coefficient. \\[3pt]
$Q_T,Q_\infty,c_{d,r}$ & Calls by round $T$, total calls, and the per-build query bound. \\[3pt]
\multicolumn{2}{@{}l}{\textit{Persistent state}} \\[1pt]
$\mathcal P=(P_1,P_2,\ldots),\sigma$ & Ordered mean blocks and a priority listing each block consecutively. Refinement preserves the old priority within each new block. \\[3pt]
$t,(N_i,S_i)_{i\in E}$ & Next reward round and global counts and sums. Initially $t=1$ and $(N,S)=0$; every observation is retained. \\[3pt]
\multicolumn{2}{@{}l}{\textit{Episode state}} \\[1pt]
$\epage,(n_i,s_i)_{i\in E}$ & Episode age and local counts and sums. Reset at a build. They include the initial cover and the later learning rounds, but not repairs. After the cover, even values of $\epage-v$ select $B$ and odd values select $A_t^{\rm UCB}$. \\[3pt]
$\mathcal G_\sigma,\B_\sigma,\mathcal E_\sigma$ & Structural groups, their feasible transversals, and mean-comparison edges. Recomputed at a build. \\[3pt]
$g,w,\nrep$ & Trigger scale, interval radius, and number of uniform-repair cover cycles. \\[3pt]
\multicolumn{2}{@{}l}{\textit{Analysis only}} \\[1pt]
$L,K,M_i(T),\Xi_\mu$ & Number of mean levels, total builds, nonexceptional selections of arm $i$, and an integrable random remainder in the stabilization proof. \\[3pt]
$W_T,\Psi_T,\Upsilon$ & Rounds of episodes with incorrect certificates (covers included) and repair rounds through round $T$, and the total duration of completed correct episodes. \\[3pt]
$\mathcal H^{\rm b}_k,\chi_k,p_{\rm err}$ & History immediately after build $k$, indicator that episode $k$ ends in a bad refinement, and the bound $p_{\rm err}=\alpha+\eta$ on its conditional probability. \\
\bottomrule
\end{tabular}
\end{table}

In the routines below, $\textsc{Observe}(A,\lambda)$ plays the certified action $A$ at round $t$ and returns $X=(X_i)_{i\in A}$, where $X_i=X_{t,i}$. It performs the following updates exactly once:
\[
 (N_i,S_i)\gets(N_i+1,S_i+X_i)\quad(i\in A),
 \qquad t\gets t+1.
\]
If $\lambda=1$, it also updates $(n_i,s_i)\gets(n_i+1,s_i+X_i)$ for $i\in A$ and $\epage\gets \epage+1$. If $\lambda=0$, the local state is unchanged. Unselected arms are unchanged in either case. This routine makes no oracle calls.

For the initial cover, call $\textsc{Observe}(A,1)$ once for each action of $\mathcal C_\sigma$, in the stated order. This leaves $\epage=v$ and every $n_i\ge1$, and the first test runs only after this cycle is complete. Here $v=d-r+1$ is the cover length. The first test uses $\epage=v$, and the first post-cover action plays $B$. Each later learning round also uses $\lambda=1$. Repair observations use $\lambda=0$, and no test runs during a repair. The build that follows a repair resets $(n,s)$ and $\epage$, but leaves $(N,S)$ and $t$ untouched.

\subsection{Certificate construction and actions}\label{app:algorithm-build}
Let $\mathcal O(C)=\one\{C\in\mathcal I\}$ denote a counted independence call. In Algorithm~\ref{alg:build-detail}, $B$ is an ordered list, and set expressions use its underlying set. The prefix $B_{\le k}$ means its first $k$ elements, with $B_{\le0}=\varnothing$. We reconstruct prefixes and cover actions when needed instead of storing separate copies.

\begin{algorithm}[H]
\caption{Certificate construction}
\label{alg:build-detail}
\begin{algorithmic}[1]
\Require priority $\sigma$, rank $r$, independence oracle $\mathcal O$
\Ensure ordered basis $B$, partners $j_\sigma$, groups $\mathcal G_\sigma$, ordered edge list $\mathcal E_\sigma$
\Procedure{Build}{$\sigma$}
  \State $B\gets()$; \ $p\gets1$
  \While{$|B|<r$} \Comment{greedy scan in the order $\sigma$}
    \State $i\gets\sigma_p$; \ $p\gets p+1$
    \If{$\mathcal O(B\cup\{i\})=1$}
      \State append $i$ to $B$
    \EndIf
  \EndWhile
  \State write $B=(b_1,\ldots,b_r)$ and set $G_k\gets\{b_k\}$ for $k\in[r]$
  \For{$i\in E\setminus B$ in increasing order} \Comment{binary search for $k_i$}
    \State $\mathrm{lo}\gets1$; \ $\mathrm{hi}\gets r$
    \While{$\mathrm{lo}<\mathrm{hi}$}
      \State $k\gets\lfloor(\mathrm{lo}+\mathrm{hi})/2\rfloor$
      \If{$\mathcal O(B_{\le k}\cup\{i\})=1$}
        \State $\mathrm{lo}\gets k+1$
      \Else
        \State $\mathrm{hi}\gets k$
      \EndIf
    \EndWhile
    \State $j_\sigma(i)\gets b_{\mathrm{lo}}$; \ $G_{\mathrm{lo}}\gets G_{\mathrm{lo}}\cup\{i\}$
  \EndFor
  \State $\mathcal G_\sigma\gets(G_1,\ldots,G_r)$
  \State $\mathcal E_\sigma\gets\bigl((b_2,b_1),\ldots,(b_r,b_{r-1})\bigr)$ followed by $(i,j_\sigma(i))$ for $i\in E\setminus B$ in increasing order
  \State \Return $(B,j_\sigma,\mathcal G_\sigma,\mathcal E_\sigma)$
\EndProcedure
\end{algorithmic}
\end{algorithm}

The search finds the first prefix that becomes dependent when $i$ is added, and the last element of that prefix is the exchange partner. The binary-search invariant is $k_i\in[\mathrm{lo},\mathrm{hi}]$: $B_{\le\mathrm{lo}-1}+i$ is independent and $B_{\le\mathrm{hi}}+i$ is dependent. Initially these facts follow from looplessness and rank. At $r=1$ the search makes no calls. The greedy scan uses at most $d$ calls, and each search at most $\lceil\log_2r\rceil$. The routine reads no rewards and does not change the reward clock or statistical arrays.

\begin{algorithm}[H]
\caption{Optimistic action}
\label{alg:optimistic-detail}
\begin{algorithmic}[1]
\Require groups $\mathcal G_\sigma=(G_1,\ldots,G_r)$, global statistics $(N,S)$ before round $t$
\Ensure an action in $\mathcal B_\sigma$ (no oracle calls, no state changes)
\Procedure{OptimisticAction}{$\mathcal G_\sigma,N,S,t$}
  \For{$i=1,\ldots,d$}
    \State compute $U_i(t)$ by \eqref{eq:index}, with $U_i(t)=1$ if $N_i=0$
  \EndFor
  \For{$k=1,\ldots,r$}
    \State $a_k\gets\min\arg\max_{i\in G_k}U_i(t)$ \Comment{smallest label among maximizers}
  \EndFor
  \State \Return $\{a_1,\ldots,a_r\}$
\EndProcedure
\end{algorithmic}
\end{algorithm}
Within each group, the smallest label among all index maximizers is selected. This differs from the strictly positive-gain requirement in the serial variant, but satisfies the weak index inequality used in the regret proof.

\subsection{Local tests and repair batches}\label{app:algorithm-repair}
The edge list passed to $\textsc{Trig}$ has the order returned by $\textsc{Build}$. Its first $r-1$ entries are the chain edges $(b_{k+1},b_k)$ in increasing order of $k$. The rest test outside arms in increasing label order. At rank one the chain part is empty.

\begin{algorithm}[H]
\caption{Local trigger test}
\label{alg:trigger-detail}
\begin{algorithmic}[1]
\Require ordered edge list $\mathcal E_\sigma$, local statistics $(n,s)$, age $\epage\ge v$ with every $n_i\ge1$, level $\alpha=1/(8d)$
\Ensure the first edge that fails its test, or $\varnothing$ (no state changes)
\Procedure{Trig}{$\mathcal E_\sigma,n,s,\epage$}
  \For{$i\in E$}
    \State $\widehat\mu_i\gets s_i/n_i$; \ $\rho_i\gets\sqrt{\log(4d\epage^6/\alpha)/(2n_i)}$
  \EndFor
  \For{$(a,b)\in\mathcal E_\sigma$ in list order} \Comment{chain edges first}
    \If{$\widehat\mu_a-\widehat\mu_b>2(\rho_a+\rho_b)$}
      \State \Return $(a,b)$
    \EndIf
  \EndFor
  \State \Return $\varnothing$
\EndProcedure
\end{algorithmic}
\end{algorithm}

The budgets $\alpha=\eta=1/(8d)$ give a bad-refinement probability of at most $1/(4d)$ per reached build (Lemma~\ref{lem:episode-errors}). With $w=g/(4d)$, an overlap path spans at most $2dw=g/2$, too little to connect the triggering pair on the confidence event. The choice of $\nrep$ bounds the batch error by $\eta$. The sixth power in the local radius gives the age bound \eqref{eq:localfailure}, and the coefficient $6$ of $\log\log$ in \eqref{eq:index} makes global index underestimation summable (Lemma~\ref{lem:undercoverage}). These constants are not optimized.

At a trigger, the local estimates determine $g=(s_a/n_a-s_b/n_b)/2>0$. The following routine keeps the current basis and partners fixed throughout the batch. It calls $\textsc{Observe}$ with local updates disabled. The temporary sums $z_i$ contain only designated observations and are distinct from both global sums $S_i$ and episode-local sums $s_i$.

\begin{algorithm}[H]
\caption{Uniform repair batch}
\label{alg:repair-detail}
\begin{algorithmic}[1]
\Require certified basis $B$, partners $j_\sigma$, half-gap $g>0$, level $\eta=1/(8d)$
\Ensure intervals $J_i=[x_i-w,x_i+w]$ for $i\in E$ (every batch observation enters the global statistics)
\Procedure{Repair}{$B,j_\sigma,g$}
  \State $w\gets g/(4d)$; \ $\nrep\gets\lceil8d^2g^{-2}\log(2d/\eta)\rceil$; \ $z_i\gets0$ for $i\in E$
  \For{$h=1,\ldots,\nrep$} \Comment{one cover cycle per iteration}
    \State $X\gets\Call{Observe}{B,0}$; \ $z_j\gets z_j+X_j$ for $j\in B$
    \For{$i\in E\setminus B$ in increasing order}
      \State $X\gets\Call{Observe}{B-j_\sigma(i)+i,0}$; \ $z_i\gets z_i+X_i$
    \EndFor
  \EndFor
  \For{$i\in E$}
    \State $x_i\gets z_i/\nrep$; \ $J_i\gets[x_i-w,x_i+w]$
  \EndFor
  \State \Return $(J_i)_{i\in E}$
\EndProcedure
\end{algorithmic}
\end{algorithm}

Each cycle adds one designated observation to every $z_i$ and advances the reward clock by exactly $v$. Incidental basis observations during outside exchanges still enter $(N,S)$, but not $z$. Thus the duration is exactly $v\nrep$, including after a false trigger, and the routine makes no oracle queries. Algorithm~\ref{alg:split} passes these intervals to $\textsc{Refine}$ before the next build.

\subsection{Block refinement}\label{app:algorithm-refine}
The interval-overlap components can be found by a sweep, without storing a graph. Write $J_i=[l_i,u_i]$. Sort each parent block by $l_i$, breaking equal lower endpoints by the old priority. Keep the largest upper endpoint in the current component. An interval starts a new component exactly when its lower endpoint exceeds that upper endpoint. Touching closed intervals remain connected.

\begin{algorithm}[H]
\caption{Block refinement}
\label{alg:refine-detail}
\begin{algorithmic}[1]
\Require ordered blocks $\mathcal P$, compatible priority $\sigma$, triggering edge $(a,b)$, intervals $J_i=[l_i,u_i]$
\Ensure refined ordered blocks $\mathcal P'$ and a compatible priority $\sigma'$
\Procedure{Refine}{$\mathcal P,\sigma,a,b,(J_i)_{i\in E}$}
  \If{$a$ and $b$ lie in different blocks of $\mathcal P$}
    \State $\mathcal P\gets(E)$ \Comment{reset}
  \EndIf
  \State $\mathcal P'\gets()$
  \For{each block $C$ of $\mathcal P$, in order}
    \State sort $C$ by $(l_i,\operatorname{pos}_\sigma(i))$ \Comment{sweep for overlap components}
    \State $\mathrm{Comp}\gets()$; \ $D_{\rm cur}\gets\varnothing$; \ $u\gets-\infty$
    \For{$i\in C$ in sorted order}
      \If{$D_{\rm cur}\ne\varnothing$ and $l_i>u$}
        \State append $D_{\rm cur}$ to $\mathrm{Comp}$; \ $D_{\rm cur}\gets\varnothing$; \ $u\gets-\infty$
      \EndIf
      \State $D_{\rm cur}\gets D_{\rm cur}\cup\{i\}$; \ $u\gets\max\{u,u_i\}$
    \EndFor
    \State append $D_{\rm cur}$ to $\mathrm{Comp}$
    \State append the blocks of $\mathrm{Comp}$ to $\mathcal P'$ in reverse order \Comment{high means first}
  \EndFor
  \State $\sigma'\gets$ stable sort of $\sigma$ by block index in $\mathcal P'$
  \State \Return $(\mathcal P',\sigma')$
\EndProcedure
\end{algorithmic}
\end{algorithm}

The sweep produces components from low to high, and reversing them orders their disjoint hulls from high to low. Parent blocks keep their order, and the final stable sort preserves the old priority within each component, exactly as the refinement rule requires. For example, starting from $\mathcal P=(E)$ and $\sigma=(2,1,4,3)$, the intervals $[.2,.3]$, $[.25,.35]$, $[.6,.7]$, and $[.65,.75]$ of arms $1,2,3,4$ give $\mathcal P'=(\{3,4\},\{1,2\})$ and $\sigma'=(4,3,2,1)$, since the stable sort keeps the old priority inside each component. After a reset, $\sigma$ still breaks ties in the same way.

The routine returns even when no block splits. It does not use the true means or test certificate correctness directly. Sorting costs $O(d\log d)$ comparisons in total, and the interval endpoints, block labels, and workspace all use $O(d)$ words. Only the next build can issue new structural queries.

\paragraph{Variants of the routines.}
Serial ECR-KL changes only $\textsc{OptimisticAction}$ (Appendix~\ref{app:serial}). Full-Order sets $\alpha=\eta=1/8$ and replaces the fixed batch and block refinement by a sequential ordering phase over all arms (Appendix~\ref{app:batch}). Targeted refinement changes its prescribed counts and adds a finite fallback (Appendix~\ref{app:targeted}). Packed sampling changes only how the prescribed observations are scheduled (Appendix~\ref{app:packing}). A direct rebuild bypasses the batch entirely and resets to one unresolved block. Its credit and global-test rules appear in Appendix~\ref{app:practical}. Direct rebuilds and finite prefixes have the additional query budgets stated in Appendix~\ref{app:rebuilds}. Changes to the sampling schedule alone retain the core query bound.

\clearpage

\section{Auxiliary results}\label{app:auxiliary}
This appendix collects the standard tools used in the later proofs: basis-exchange matching and a change-of-measure identity (Appendix~\ref{app:aux-exchange}), the concentration bounds of Hoeffding, Chernoff, and Ville (Appendix~\ref{app:aux-concentration}), and the inequalities of Pinsker, Kraft, and Fano (Appendix~\ref{app:aux-information}).

All expectations concern a fixed instance unless a prior on matroids is
specified. For $S\subseteq E$, write $S+i=S\cup\{i\}$ and
$r(S)=\max\{|I|:I\subseteq S,\ I\in\mathcal I\}$. The closure is
$\cl(S)=\{i:r(S+i)=r(S)\}$. A flat is a set equal to its closure.

\subsection{Basis exchange and change of measure}\label{app:aux-exchange}
A circuit is an inclusion-wise minimal dependent set. For a basis $B$ and
$i\notin B$, the fundamental circuit $C_B(i)$ is the unique circuit in
$B+i$, and $\Gamma_B(i)=C_B(i)\setminus\{i\}$
\citep[Section~3.1]{talebi2016}.

\begin{auxlemma}[Basis-exchange matching, {\citealp[Lemma~1]{talebi2016}}]\label{lem:aux-exchange}
For any bases $A,B$, there is a bijection $\phi:A\to B$ such that
$\phi(i)=i$ for $i\in A\cap B$ and
$B-\phi(i)+i\in\B$ for $i\in A\setminus B$.
\end{auxlemma}
\begin{proof}
We apply Hall's theorem to the exchange graph between $A\setminus B$ and $B\setminus A$. Put $I=A\cap B$, and form a bipartite graph on $A\setminus B$ and $B\setminus A$, joining $i$ to $j$ exactly when $j\in \Gamma_B(i)$.

For $S\subseteq A\setminus B$, let $N(S)$ be its neighborhood. Suppose $|N(S)|<|S|$. Then $I\cup N(S)$ and $I\cup S$ are independent, with the first strictly smaller. Augmentation gives an $i\in S$ such that $I\cup N(S)+i$ is independent. But $C_B(i)\setminus\{i\}\subseteq I\cup N(S)$, since every element of $\Gamma_B(i)$ outside $I$ is adjacent to $i$. The enlarged set contains $C_B(i)$, a contradiction.

Thus $|N(S)|\ge|S|$ for every $S$. Hall's theorem gives a matching that covers $A\setminus B$. Since $|A\setminus B|=|B\setminus A|$, this matching is a bijection. Extending it by $\phi(i)=i$ on $I$ gives the required map.
\end{proof}

\phantomsection\label{app:aux-change}
\begin{auxlemma}[Change of measure, {\citealp[Lemmas~1 and~18]{kaufmann2016}}]\label{lem:aux-change}
Fix a matroid and a policy. Let $P_\mu^T,P_{\mu'}^T$ be its
laws of the full interaction history at a deterministic horizon $T$,
for Bernoulli mean vectors $\mu,\mu'\in(0,1)^d$. Histories include oracle queries and answers
and the policy randomness revealed by $T$. For arm $i$'s $n$th
observation $\xi_{i,n}$, set
\[
 \ell_T=\sum_{i=1}^d\sum_{n=1}^{N_i(T)}
 \log\frac{\mu_i^{\xi_{i,n}}(1-\mu_i)^{1-\xi_{i,n}}}
 {(\mu_i')^{\xi_{i,n}}(1-\mu_i')^{1-\xi_{i,n}}}.
\]
For every event $E$ determined by the history up to round $T$,
\begin{align*}
 \PP_\mu(E)&=\E_{\mu'}[\one_E e^{\ell_T}],\\
 \mathrm{KL}(P_\mu^T,P_{\mu'}^T)
 &=\sum_{i=1}^d\E_\mu N_i(T)\kl(\mu_i,\mu_i')
 \ge\kl\bigl(\PP_\mu(E),\PP_{\mu'}(E)\bigr).
\end{align*}
\end{auxlemma}
\begin{proof}
We compare the two likelihoods factor by factor along the history. At any given history, the two models induce the same conditional laws for the learner's decisions and the same oracle answers, since they share the matroid and the policy. Only the selected rewards contribute to their ratio.

Reveal the selected rewards in a fixed arm order within each round. Multiplying their Bernoulli likelihood ratios gives
\[
 \frac{dP_\mu^T}{dP_{\mu'}^T}=e^{\ell_T}.
\]
This ratio is positive and finite: there are at most $rT$ reward factors and all means belong to $(0,1)$. The number of queries may be random, but it is finite at a finite horizon and contributes no additional likelihood factor. Integrating over $E$ proves the first identity.

Since $A_t$ is chosen before the round-$t$ rewards, the conditional expectation of each reward log-likelihood factor is its Bernoulli KL divergence. Hence
\[
 \E_\mu\ell_T
 =\sum_{t=1}^T\E_\mu\sum_{i\in A_t}\kl(\mu_i,\mu_i')
 =\sum_{i=1}^d\E_\mu N_i(T)\kl(\mu_i,\mu_i').
\]
All sums are finite. The left-hand side is $\mathrm{KL}(P_\mu^T,P_{\mu'}^T)$. Applying data processing to the indicator of $E$ gives the binary-KL lower bound.
\end{proof}

\subsection{Concentration inequalities}\label{app:aux-concentration}
We use Hoeffding's inequality \citep[Theorem~2, Eq.~(2.6)]{hoeffding1963} in the following form. For independent $X_j$ with deterministic bounds $a_j\le X_j\le b_j$ and $\sum_j(b_j-a_j)^2>0$,
\[
 \PP\!\left(\sum_{j=1}^n(X_j-\E X_j)\ge u\right)
 \le\exp\!\left(-\frac{2u^2}{\sum_{j=1}^n(b_j-a_j)^2}\right),\qquad u>0.
\]
The lower tail has the same bound. In particular, independent $[0,1]$-valued observations with common mean $\mu$ satisfy
\[
 \PP(|\widehat\mu_n-\mu|\ge\varepsilon)
 \le2e^{-2n\varepsilon^2},\qquad \varepsilon>0.
\]

For Bernoulli observations we also use the exponential martingale behind Chernoff's bound \citep{chernoff1952}. Let $V_n$ be the sum of $n$ independent $\operatorname{Bernoulli}(\mu)$ variables, $\mu\in(0,1)$. For every $\lambda\in\mathbb R$,
\[
 M_n=\exp\bigl\{\lambda V_n-n\log(1-\mu+\mu e^\lambda)\bigr\},\qquad n\ge0,
\]
is a nonnegative martingale with $M_0=1$. For $\xi\in(0,1)$, the choice $\lambda=\log\frac{\xi(1-\mu)}{\mu(1-\xi)}$ gives $1-\mu+\mu e^\lambda=(1-\mu)/(1-\xi)$ and hence
\begin{equation}\label{eq:chernoff-identity}
 \lambda\xi-\log(1-\mu+\mu e^\lambda)=\kl(\xi,\mu).
\end{equation}
If $\xi<\mu$, then $\lambda<0$, so $V_n\le n\xi$ implies $M_n\ge e^{n\kl(\xi,\mu)}$, and Markov's inequality gives $\PP(V_n\le n\xi)\le e^{-n\kl(\xi,\mu)}$.

We also use Ville's inequality: if $(M_n)_{n\ge0}$ is a nonnegative supermartingale with $M_0\le1$ almost surely, then
\[
 \PP\!\left(\sup_{n\ge0}M_n\ge\delta^{-1}\right)\le\delta,
 \qquad 0<\delta<1.
\]
See \citet{ville1939} or the restatement in \citet[Lemma~1, Eq.~(2.11)]{howard2020}. We use Hoeffding's inequality at deterministic sample sizes, and Ville's inequality for the maximum over each block of sample sizes in Lemma~\ref{lem:undercoverage}.

\subsection{Information-theoretic inequalities}\label{app:aux-information}
Entropies are in bits, and $h_2(x)=-x\log_2x-(1-x)\log_2(1-x)$ is the binary entropy. We use three classical inequalities \citep[Lemma~11.6.1, Theorem~5.2.1, and Theorem~2.10.1]{cover2006}.

\emph{Pinsker's inequality for Bernoulli laws.} For $p,u\in[0,1]$,
\[
 \kl(p,u)\ge2(p-u)^2.
\]

\emph{Kraft's inequality.} If a countable set $\mathcal W$ of finite binary strings is prefix-free, then $\sum_{w\in\mathcal W}2^{-|w|}\le1$. Consequently, every random string $\mathsf Z$ with values in $\mathcal W$ satisfies $H(\mathsf Z)\le\E|\mathsf Z|$, since the relative entropy between the law of $\mathsf Z$ and the subprobability $2^{-|w|}$ is nonnegative.

\emph{Fano's inequality.} Let $\Theta$ take values in a finite set of size $m\ge2$, and let $\widehat\theta$ be a function of a random variable $Y$. With $\eta=\PP(\widehat\theta\ne\Theta)$,
\[
 H(\Theta\mid Y)\le h_2(\eta)+\eta\log_2(m-1).
\]

\section{\texorpdfstring{Proofs for Sections~\ref{sec:model} and~\ref{sec:algorithm}}{Proofs for Sections 2 and 3} (certificates and insertion losses)}\label{app:structure}
We prove Lemma~\ref{lem:regular} and then show that insertion thresholds do not depend on which optimal basis is chosen (Lemma~\ref{lem:insertion}). We use both results throughout the proof of Theorem~\ref{thm:split}.
\subsection{\texorpdfstring{Proof of Lemma~\ref{lem:regular}}{Proof of the certificate lemma} (certificate and partition reduction)}\label{app:proof-regular}
\begin{restated}{Lemma~\ref{lem:regular}}{Certificate and partition reduction}
Let $(B,j_\sigma)$ be the certificate built from a priority $\sigma$. Every action in $\B_\sigma$ is a basis. If every inequality in $\mathcal E_\sigma$ holds, with ties allowed, then $B$ is optimal and $\mu_{j_\sigma(i)}=\min_{j\in\Gamma_B(i)}\mu_j$ for every $i\notin B$. Otherwise, either $\mu_{b_{k+1}}>\mu_{b_k}$ for some $k<r$, or the chain inequalities hold and $\mu_i>\mu_{j_\sigma(i)}$ for some $i\notin B$.
\end{restated}
\begin{proof}[Proof of Lemma~\ref{lem:regular}]
The proof has three parts: the partner is located by a monotone prefix test, the groups give feasible actions, and correct comparisons make $B$ and its partners optimal.

Fix a priority $\sigma$ and its greedy basis $B=(b_1,\ldots,b_r)$.

If greedy rejects $i$, the accepted prefix together with $i$ contains a circuit. That prefix is contained in $B$, and the only circuit in $B+i$ is $C_B(i)$. Hence every element of $\Gamma_B(i)$ was accepted before $i$. If greedy reaches rank $r$ before scanning $i$, all of $B$ precedes $i$ instead. In either case, every feasible removal precedes $i$ in $\sigma$.

Put $B_{\le h}=\{b_1,\ldots,b_h\}$ and $k_i=\max\{h:b_h\in C_B(i)\}$. A prefix becomes dependent after inserting $i$ precisely when it contains all of the fundamental circuit:
\[
 B_{\le h}+i\notin\mathcal I
 \iff C_B(i)\subseteq B_{\le h}+i
 \iff h\ge k_i.
\]
So the first dependent prefix ends at the last basis element of the fundamental circuit, which is the index $k_i$ of Section~\ref{sec:alg-build}. Looplessness and rank supply the endpoints at $h=0,r$. Binary search therefore finds $j_\sigma(i)=b_{k_i}$ with at most $\lceil\log_2r\rceil$ calls. Together with greedy, a build costs at most $c_{d,r}$ calls and uses $O(d)$ words. Both chain edges and outside edges point backward in $\sigma$.

To show that every action in $\B_\sigma$ is a basis, set $F_k=\cl(B_{\le k})$. Looplessness gives $F_0=\varnothing$. For an outside element,
\[
 i\in F_k\quad\Longleftrightarrow\quad \Gamma_B(i)\subseteq B_{\le k}
 \quad\Longleftrightarrow\quad k_i\le k\qquad(i\notin B).
\]
Hence an outside element lies in $F_k\setminus F_{k-1}$ exactly when $k_i=k$, that is, when $j_\sigma(i)=b_k$. Since also $b_k\in F_k\setminus F_{k-1}$ and $b_h\notin F_k\setminus F_{k-1}$ for $h\ne k$, the structural groups are exactly $G_k=F_k\setminus F_{k-1}$.

Choose any $a_k\in G_k$ and write $A_k=\{a_1,\ldots,a_k\}$. The empty set $A_0$ is independent and spans $F_0$. If $A_{k-1}$ is independent and spans $F_{k-1}$, then $a_k\notin F_{k-1}=\cl(A_{k-1})$, so $A_k$ is independent. The resulting set has size $k$ and lies in the rank-$k$ flat $F_k$, which it therefore spans. At $k=r$, $A_r$ is a basis. This chain-of-flats argument follows \citet[Lemma~10]{berczi2020rainbow} and does not use the means.

If the chain inequalities hold, the last feasible removal also has the smallest mean:
\[
 \mu_{b_1}\ge\cdots\ge\mu_{b_r},\qquad
 \mu_{j_\sigma(i)}=\min_{j\in \Gamma_B(i)}\mu_j.
\]
If the outside inequalities also hold, take any basis $A$ and its exchange matching from Lemma~\ref{lem:aux-exchange}. Each matched removal has mean at least that of the stored partner, so
\[
 \mu(A)-\mu(B)
 =\sum_{i\in A\setminus B}(\mu_i-\mu_{\phi(i)})
 \le\sum_{i\in A\setminus B}(\mu_i-\mu_{j_\sigma(i)})\le0.
\]
Thus $B$ is optimal and every stored partner minimizes the removal mean. If the certificate fails, either a chain edge is inverted or the chain is ordered and an outside edge has $\mu_i>\mu_{j_\sigma(i)}$. The optimality argument uses only weak inequalities and therefore includes ties.
\end{proof}

\subsection{Insertion losses and the regret decomposition}\label{app:insertion}
\begin{auxlemma}[Insertion losses]\label{lem:insertion}
For every optimal basis $B$ and $i\notin B$,
\[
 \min_{j\in \Gamma_B(i)}\mu_j=m_i=\mu_i+\Delta_i.
\]
For every basis $A$, and for every policy and $T\ge1$,
\begin{equation}\label{eq:exchange-regret}
 \mu^\star-\mu(A)\ge\sum_{i\in A}\Delta_i,
 \qquad R_\mu(T)\ge\sum_{i\in E_+}\Delta_i\E_\mu N_i(T).
\end{equation}
\end{auxlemma}
\begin{proof}
We prove $\Delta_i=m-\mu_i$ by two inequalities, then derive \eqref{eq:exchange-regret}. Fix an optimal basis $B$ and an outside arm $i$, write $m=\min_{j\in \Gamma_B(i)}\mu_j$, and choose a minimizing $j$.

The basis $B-j+i$ contains $i$ and has mean $\mu^\star-m+\mu_i$. The definition of insertion loss gives $\Delta_i\le m-\mu_i$.

For the reverse inequality, consider any basis $A$ containing $i$. Match $A\setminus B$ into $B\setminus A$ using Lemma~\ref{lem:aux-exchange}. Each $B-\phi(k)+k$ is a basis, so optimality of $B$ gives $\mu_k-\mu_{\phi(k)}\le0$ for every matched pair. Dropping all terms except the one for $i$ gives
\[
 \mu(A)-\mu^\star
 =\sum_{k\in A\setminus B}(\mu_k-\mu_{\phi(k)})
 \le\mu_i-\mu_{\phi(i)}\le\mu_i-m.
\]
Maximizing over bases containing $i$ gives $\Delta_i\ge m-\mu_i$. Hence $\Delta_i=m-\mu_i$ and $m_i=m$. In particular, $m_i\in(0,1)$ for $i\in E_+$.

For an arbitrary basis $A$, use the matching again: each $i\in A\setminus B$ is matched to some $\phi(i)\in\Gamma_B(i)$, so $\mu_{\phi(i)}\ge m_i$ and $\mu_{\phi(i)}-\mu_i\ge\Delta_i$. Arms in $A\cap B$ have zero insertion loss. Summing proves the first inequality in \eqref{eq:exchange-regret}. Applying it to each action, summing over rounds, and taking expectations proves the second.
\end{proof}

\subsection{Further remarks on certificates}\label{app:certificate-remarks}
\paragraph{Why the outside comparisons alone do not certify optimality.}
The outside inequalities alone do not make $B$ optimal. For $U_{2,3}$, take priority $(1,2,3)$ and
means $(0.4,0.9,0.6)$. The build returns $B=\{1,2\}$ and $j_\sigma(3)=2$,
so the stored actions are $\{1,2\}$ and $\{1,3\}$, with means $1.3$ and
$1.0$. The outside inequality $\mu_3\le\mu_2$ holds, but the omitted
action $\{2,3\}$ is optimal, with mean $1.5$. Restricting play to the stored
actions would therefore incur at least $0.2T$ pseudo-regret. The chain inequality for $(2,1)$
is violated here, since $0.9>0.4$.

\paragraph{Degenerate ranks.}
At rank one the chain is empty and the partner is known without
binary search. When the rank equals $d$, a case excluded from our model, the only
basis is $E$ and no structural query is needed.

\section{\texorpdfstring{Proofs for Section~\ref{sec:upper}}{Proofs for Section 4} (finite queries and optimal regret)}\label{app:regret}
Theorem~\ref{thm:split} follows from five lemmas, which we prove after it. Appendix~\ref{app:repair-control} bounds the number of builds, Appendix~\ref{app:escape} bounds the time spent with incorrect certificates and in repair, and Appendix~\ref{app:global-count} counts suboptimal selections across episodes.
Throughout, $q=d-r$, $v=q+1$, and $\alpha=\eta=1/(8d)$. The finite instance-dependent constants $C_\mu,a_\mu$ may grow between displays.

\subsection{\texorpdfstring{Proof of Theorem~\ref{thm:split}}{Proof of the main theorem} (finite queries and optimal regret)}\label{app:proof-split}
\begin{restated}{Theorem~\ref{thm:split}}{Finite queries and optimal regret}
Consider any loopless rank-$r$ matroid on $d$ arms and any $\mu\in(0,1)^d$, and let $L=|\{\mu_i:i\in[d]\}|$. Then Algorithm~\ref{alg:split} has the following properties.
\textup{(i)} It uses $O(d)$ words of memory.
\textup{(ii)} Its total number of queries satisfies
\begin{equation*}\tag{\ref*{eq:querybound}}
 \E Q_\infty\le\frac{4dL}{d+L+1}c_{d,r}<2dc_{d,r}.
\end{equation*}
\textup{(iii)} The number $\tau_{\rm last}$ of reward rounds before its last build satisfies $\E\tau_{\rm last}<\infty$, and the last certificate is correct almost surely.
\textup{(iv)} There is a constant $A_\mu<\infty$, depending only on $(\mathcal M,\mu)$, such that for all $T\ge1$,
\begin{equation*}\tag{\ref*{eq:regret-bound}}
 R_\mu(T)\le C^\star(\mu)f(T)+A_\mu(\sqrt{f(T)}+1),
 \qquad \lim_{T\to\infty}\frac{R_\mu(T)}{\log T}=C^\star(\mu).
\end{equation*}
In particular, Algorithm~\ref{alg:split} is uniformly efficient. If $E_+=\varnothing$, then $\sup_T R_\mu(T)<\infty$.
\end{restated}
\begin{proof}[Proof of Theorem~\ref{thm:split}]
We prove the four claims in order. The lemmas we use are stated and proved right after this proof, in Appendices~\ref{app:repair-control}--\ref{app:global-count}.

Claim~(i) holds because every stored array in Table~\ref{tab:algorithm-state}, and the interval workspace of a repair, has length at most $d$. Cover actions are reconstructed from the basis and the partner array, so they are not stored. For claim~(ii), each build makes at most $c_{d,r}$ queries. Lemma~\ref{lem:build-count} shows that the number $K$ of builds satisfies $\E K\le4dL/(d+L+1)$ and has an exponential tail, which gives \eqref{eq:querybound}.

For claim~(iii), let $W_\infty$ count the rounds of episodes with incorrect certificates and $\Psi_\infty$ count repair rounds. Lemma~\ref{lem:finite-transient} shows that both have finite expectation, that $\E\tau_{\rm last}<\infty$, and that the last certificate is correct almost surely.

For claim~(iv), we split the rounds into exceptional rounds and the rest. Call a round exceptional if it is in an incorrect episode, a repair batch, or an initial cover, or if the event $\mathcal U_t$ that some index lies below its mean occurs. By Lemma~\ref{lem:undercoverage}, the number $Z$ of rounds with $\mathcal U_t$ has finite expectation. Each round incurs regret at most $r$, so the total expected exceptional regret is at most
\begin{equation}\label{eq:exceptional-regret}
 A_0:=r\E\{W_\infty+\Psi_\infty+vK+Z\}<\infty.
\end{equation}
The categories may overlap, so this sum is only an upper bound.

On any remaining round, the certificate is correct, so Lemma~\ref{lem:regular} makes the stored basis $B$ optimal and each partner a minimum-mean feasible removal. Lemma~\ref{lem:insertion} then gives $\mu_{j(i)}=m_i$ for every outside arm. Each selected outside arm displaces a different partner, so
\begin{equation}\label{eq:correct-round-loss}
 \mu^\star-\mu(A_t)
 =\sum_{i\in A_t\setminus B}(\mu_{j(i)}-\mu_i)
 =\sum_{i\in A_t\cap E_+}\Delta_i.
\end{equation}

A selected $i\in E_+$ cannot belong to $B$, and group maximization together with the absence of index underestimation gives
\begin{equation}\label{eq:correct-round-index}
 U_i(t)\ge U_{j(i)}(t)\ge m_i.
\end{equation}

Let $\widetilde N_i(m,T)$ count the rounds $t\le T$ at which $i$ is selected with $U_i(t)\ge m$, across all episodes. Then the number $M_i(T)$ of nonexceptional selections of $i$ is at most $\widetilde N_i(m_i,T)$. The insertion threshold $m_i$ is the same for every optimal basis, so Lemma~\ref{lem:retained-count}, applied once per arm, gives
\[
 R_\mu(T)\le A_0+\sum_{i\in E_+}\Delta_i\E \widetilde N_i(m_i,T)
 \le C^\star(\mu)f(T)+A_\mu(\sqrt{f(T)}+1).
\]
The constant is finite because there are finitely many arms and $I_i>0$ on $E_+$. This logarithmic bound proves uniform efficiency at every mean vector.

If $E_+=\varnothing$, all nonexceptional losses vanish and $R_\mu(T)\le A_0$ for every $T$.

Combining this upper bound with the known-matroid lower bound of Lemma~\ref{lem:benchmark-lower} and $f(T)/\log T\to1$ gives the exact asymptotic coefficient. For later use, the same calculation shows that any exceptional set $\mathcal X$ satisfying $\E|\mathcal X|<\infty$ and \eqref{eq:correct-round-loss}--\eqref{eq:correct-round-index} outside $\mathcal X$ gives
\[
 R_\mu(T)\le r\E|\mathcal X|
       +\sum_{i\in E_+}\Delta_i\E \widetilde N_i(m_i,T). \qedhere
\]
\end{proof}
\begin{remark}
The condition $E_+=\varnothing$ does not force every basis to be optimal. On $U_{2,3}$ with means $(.4,.4,.8)$, each arm belongs to an optimal basis, but the basis $\{1,2\}$ is suboptimal.
\end{remark}

\subsection{\texorpdfstring{Number of builds and proof of Lemma~\ref{lem:progress}}{Number of builds and refinement progress}}\label{app:repair-control}
Lemma~\ref{lem:episode-errors} bounds the probability that an episode ends in a bad refinement, and Lemma~\ref{lem:build-count} combines this bound with Lemma~\ref{lem:progress} to bound the number of builds.

Let $\mathcal A_k$ be the event that build $k$ is reached, and let $\tau_k$ be the number of reward rounds completed before it, so its first cover action is played in round $\tau_k+1$. Let $\mathcal H^{\rm b}_k$ be the sigma-field of the interaction history immediately after the build, including its oracle answers.
By convention, $\tau_1=0$. Statements conditional on $\mathcal H^{\rm b}_k$ apply on
$\mathcal A_k$. Variables for episodes not reached are set to zero in unconditional sums.
The learning duration is $D_k\in\{v,v+1,\ldots\}\cup\{\infty\}$, with
$D_k=\infty$ when no trigger occurs.

\begin{auxlemma}[Fresh observations at adaptive starts]\label{lem:fresh-tail}
Let $\mathcal H$ be the history at a reached build, trigger, or batch start, and let $C_i$ be the number of observations of arm $i$ in $\mathcal H$. Conditional on $\mathcal H$, the tails $(\xi_{i,C_i+n})_{n\ge1}$, $i\in[d]$, are mutually independent, and each is an i.i.d.\ Bernoulli$(\mu_i)$ sequence.
\end{auxlemma}
\begin{proof}
We use that the history depends on each stream only through an initial segment. Represent arm $i$ by an independent stream $(\xi_{i,n})_{n\ge1}$ of Bernoulli$(\mu_i)$ variables, independent of the policy seed. Selecting $i$ reveals its next unused entry. Predictability of the actions makes this representation equivalent to the round-indexed model.

Let $\mathcal H$ be the history at a finite reached start and $C_i$ the number of entries already revealed from stream $i$. For a fixed count vector $c$, every event $A\in\mathcal H$ contained in $\{C=c\}$ is determined by the policy seed and the prefixes $(\xi_{i,n}:n\le c_i)_{i\in[d]}$. Since the seed and these prefixes are independent of the later entries, for finite lengths $h_i$ and sets $\mathcal S_i\subseteq\{0,1\}^{h_i}$,
\[
 \PP\!\left(A\cap\bigcap_i
 \{(\xi_{i,c_i+1},\ldots,\xi_{i,c_i+h_i})\in \mathcal S_i\}\right)
 =\PP(A)\prod_i\operatorname{Bernoulli}(\mu_i)^{\otimes h_i}(\mathcal S_i).
\]
Summing over $c$ gives the same identity with the random counts $C_i$. This is the asserted product law conditional on $\mathcal H$.
\end{proof}

\begin{auxlemma}[Episode error bounds]\label{lem:episode-errors}
Let $\mathcal F_{k,\epage}$ be the event that episode $k$ is tested at age $\epage$
and $|\widehat\mu_i-\mu_i|>\rho(n_i,\epage)$ for some arm $i$ at that test. Let $\chi_k$
indicate that the local confidence bounds fail at the trigger or some
repair interval misses its mean. Set $\chi_k=0$ if the episode never triggers. Then, on $\mathcal A_k$ and for every $\epage\ge1$,
\begin{align}
 \PP(\mathcal F_{k,\epage}\mid\mathcal H^{\rm b}_k)
 &\le\frac{\alpha}{2\epage^5},\label{eq:localfailure}\\
 \PP(\chi_k=1\mid\mathcal H^{\rm b}_k)
 &\le p_{\rm err}:=\alpha+\eta=\frac1{4d}.\label{eq:badprob}
\end{align}
If the certificate at $\mathcal H^{\rm b}_k$ is correct, then for $0\le s<4$,
\begin{equation}\label{eq:duration}
 \E[D_k^s\one\{D_k<\infty\}\mid\mathcal H^{\rm b}_k]
 \le\frac\alpha2\sum_{\epage\ge1}\epage^{s-5}<\infty,
 \qquad
 \E[D_k\one\{D_k<\infty\}\mid\mathcal H^{\rm b}_k]<\alpha.
\end{equation}
We set products involving $D_k=\infty$ to zero.
\end{auxlemma}
\begin{proof}
Two error sources can make a refinement bad: a local confidence failure during the episode and a batch error after its trigger.

Let $\widehat\mu_{k,i,n}$ be the mean of the first $n$ unused observations of arm $i$ at build $k$. No repair occurs inside an episode, so the local mean of arm $i$ at local count $n$ equals $\widehat\mu_{k,i,n}$. For deterministic $1\le n\le \epage$, freshness and Hoeffding's inequality give
\[
 \PP(|\widehat\mu_{k,i,n}-\mu_i|>\rho(n,\epage)\mid\mathcal H^{\rm b}_k)
 \le2e^{-2n\rho(n,\epage)^2}=\frac\alpha{2d\epage^6}.
\]
At age $\epage$, every local count lies in $\{1,\ldots,\epage\}$. A union bound over arms and counts therefore gives, at the adaptive counts,
\[
 \PP(\mathcal F_{k,\epage}\mid\mathcal H^{\rm b}_k)
 \le\sum_{i=1}^d\sum_{n=1}^{\epage}\PP\bigl(|\widehat\mu_{k,i,n}-\mu_i|>\rho(n,\epage)\bigm|\mathcal H^{\rm b}_k\bigr)
 \le d\epage\cdot\frac{\alpha}{2d\epage^6}=\frac{\alpha}{2\epage^5},
\]
which is \eqref{eq:localfailure}.

For the repair batch, let $\mathcal T_k$ be the history at a reached trigger. The values $g,w,\nrep$ are $\mathcal T_k$-measurable, and the designated observations are fresh, so
\[
 \PP(\exists i:|x_i-\mu_i|>w\mid\mathcal T_k)
 \le2de^{-2\nrep w^2}\le\eta.
\]
A bad refinement requires either a local error at a tested age or a batch error following a finite trigger. Conditioning the batch bound back on $\mathcal H^{\rm b}_k$ gives
\begin{align*}
 \PP(\chi_k=1\mid\mathcal H^{\rm b}_k)
 &\le\sum_{\epage\ge1}\PP(\mathcal F_{k,\epage}\mid\mathcal H^{\rm b}_k)
      +\eta\,\PP(D_k<\infty\mid\mathcal H^{\rm b}_k)\\
 &\le(\alpha/2)\zeta(5)+\eta\le\alpha+\eta=p_{\rm err}.
\end{align*}
Here the conditioning remains at the build: $\mathcal H^{\rm b}_k$ does not include the event $D_k<\infty$.

For a correct certificate, if all local errors are within their radii, an edge's empirical gain is at most the sum of its two radii and cannot pass the trigger threshold. Therefore $\{D_k=\epage\}\subseteq\mathcal F_{k,\epage}$. Multiply the probability bound by $\epage^s$ and sum over $\epage$ to obtain \eqref{eq:duration}. The series converges for $s<4$. At $s=1$ it equals $(\alpha/2)\zeta(4)<\alpha$, since $\zeta(4)=\pi^4/90<2$.
\end{proof}

\begin{remark}[Role of fresh samples]
The global statistics $(N_i,S_i)$, and hence the indices, keep every observation. Only the local tests and the repair intervals use fresh samples, and Lemma~\ref{lem:fresh-tail} turns freshness into the conditional bound \eqref{eq:badprob} at every reached build. Reusing old samples in the tests would require a different argument, since one large deviation could then affect every later refinement. Time-uniform confidence sequences \citep{howard2021} with error levels summable over builds are a natural candidate. The global test of Proposition~\ref{prop:direct} already reuses all observations, but only for a bounded number of direct rebuilds.
\end{remark}

\begin{restated}{Lemma~\ref{lem:progress}}{Refinement progress}
Fix a sample path and an integer $R\ge0$ such that at least $R$ refinements are completed, and let $H_{\rm err}$ be the number of bad refinements among the first $R$. The number $K_R=R+1$ of builds made before the $(R+1)$st refinement satisfies
\begin{equation*}\tag{\ref*{eq:progress-main}}
 K_R\le L+(3d-L-1)H_{\rm err}.
\end{equation*}
\end{restated}
\begin{proof}[Proof of Lemma~\ref{lem:progress}]
We show that a good refinement separates the triggering pair without splitting equal means, and we charge each reset after a good trigger to a distinct earlier bad refinement. Counting block gains and losses then gives \eqref{eq:progress-main}.

Call a partition \emph{ordered by mean} when every element in an earlier block has mean at least that of every element in a later block. The initial one-block partition is ordered by mean. For a good refinement, $\widehat\mu_a-\widehat\mu_b=2g$ and the local bounds at the trigger imply
\begin{equation}\label{eq:truegap}
 \mu_a-\mu_b\ge2g-\rho(n_a,D_k)-\rho(n_b,D_k)>g>0.
\end{equation}

For a good refinement, every batch interval also contains its true mean. Equal means in the same parent block therefore have intersecting intervals and remain together. Distinct overlap components have disjoint interval hulls, so ordering those hulls orders their true means within the parent block.

The triggering pair cannot remain in one component. Otherwise an overlap path with at most $d-1$ edges would imply
\[
 |x_a-x_b|\le2w(d-1),\qquad
 \mu_a-\mu_b\le|x_a-x_b|+2w\le2wd=g/2,
\]
contradicting \eqref{eq:truegap}. Thus a good refinement without a reset adds at least one block, and a good refinement after a reset leaves at least two.

Certificate edges point backward in the priority. Call a trigger \emph{cross-block} if its edge joins two different blocks. In a good cross-block refinement, $\mu_a>\mu_b$ even though $b$ lies in an earlier block, so the current block order cannot be correct. A good nonreset refinement preserves a correct block order, and a good reset restores it. Hence each good reset is preceded by a bad refinement since initialization or the previous good reset. Assigning a reset to the last such bad refinement is injective.

Among $R$ refinements, let $R_{\rm g}$, $R_{\rm r}$, and $H_{\rm err}$ count good nonreset refinements, good resets, and bad refinements, and let $m_R$ be the number of blocks after them. We have $R_{\rm r}\le H_{\rm err}$.

A good nonreset refinement adds at least one block, a good reset removes at most $d-2$ blocks, and a bad refinement removes at most $d-1$ blocks. Starting from one block,
\[
 R=R_{\rm g}+R_{\rm r}+H_{\rm err},\qquad R_{\rm r}\le H_{\rm err},\qquad
 m_R\ge1+R_{\rm g}-(d-2)R_{\rm r}-(d-1)H_{\rm err}.
\]
We solve the last inequality for $R_{\rm g}$ and substitute it into the first identity. Together with $m_R\le d$ and $R_{\rm r}\le H_{\rm err}$, this gives
\begin{equation}\label{eq:pathcount}
\begin{split}
 R&\le\bigl(m_R-1+(d-2)R_{\rm r}+(d-1)H_{\rm err}\bigr)+R_{\rm r}+H_{\rm err}\\
 &=m_R-1+(d-1)R_{\rm r}+dH_{\rm err}
 \le d-1+(2d-1)H_{\rm err}.
\end{split}
\end{equation}
If $H_{\rm err}=0$, no tie has been split and $m_R\le L$. If $H_{\rm err}\ge1$, then $m_R\le d\le L+(d-L)H_{\rm err}$. In both cases $m_R\le L+(d-L)H_{\rm err}$, and the middle expression in \eqref{eq:pathcount} gives
\[
\begin{split}
 K_R=R+1&\le m_R+(d-1)R_{\rm r}+dH_{\rm err}\\
 &\le L+(d-L)H_{\rm err}+(d-1)H_{\rm err}+dH_{\rm err}
 =L+(3d-L-1)H_{\rm err}. \qedhere
\end{split}
\]
\end{proof}

\begin{auxlemma}[Number of builds]\label{lem:build-count}
Let $K=\sum_{k\ge1}\one_{\mathcal A_k}$. Then
\begin{equation}\label{eq:build-expectation}
 \E Q_\infty\le c_{d,r}\E K
 \le\frac{4dL}{d+L+1}c_{d,r}<2dc_{d,r},
\end{equation}
and, for every integer $M\ge1$,
\begin{equation}\label{eq:build-tail}
 \PP(K\ge M)\le\min\{1,2^{d/(2d-1)}e^{-\lambda_d M}\},\qquad
 \lambda_d=\frac{\log2}{2d-1}-\log(1+p_{\rm err})>0.
\end{equation}
In particular, $\E K^s<\infty$ for every $s>0$.
\end{auxlemma}
\begin{proof}
For the expectation we use \eqref{eq:progress-main}, which keeps the dependence on $L$. For the upper tail the cruder bound \eqref{eq:pathcount} is enough.

Allow $K=\infty$, and for $M\ge1$ set $K_M=K\wedge M$ and $H_M=\sum_{k<M}\one_{\mathcal A_k}\chi_k$. Every triggered batch finishes and is followed by a build. Thus $H_M$ counts exactly the bad refinements before build $K_M$. We apply Lemma~\ref{lem:progress} pathwise to the first $K_M-1$ completed refinements and then take expectations. The conditional error bound and Lemma~\ref{lem:progress} give
\[
 \E H_M\le p_{\rm err}\sum_{k<M}\PP(\mathcal A_k)\le p_{\rm err}\E K_M,
 \qquad
 \E K_M\le L+(3d-L-1)p_{\rm err}\E K_M.
\]
Since $1-(3d-L-1)p_{\rm err}=(d+L+1)/(4d)>0$, $\E K_M\le4dL/(d+L+1)$ uniformly in $M$. Monotone convergence gives the same bound for $\E K$. Multiplying by the per-build cost $c_{d,r}$ proves \eqref{eq:build-expectation}.

On $\mathcal A_M$, build $M$ follows $R=M-1$ completed refinements, so \eqref{eq:pathcount} gives
\[
 M-1\le d-1+(2d-1)H_{\rm err},\qquad\text{that is,}\qquad H_{\rm err}\ge\frac{M-d}{2d-1}.
\] Define, with indicators for unreached builds set to zero,
\[
 V_m=\one_{\mathcal A_m}2^{\sum_{k<m}\chi_k}.
\]
On $\mathcal A_k$ we have $\one_{\mathcal A_{k+1}}2^{\chi_k}\le1+\chi_k$, and hence
\[
 \E[\one_{\mathcal A_{k+1}}2^{\chi_k}\mid\mathcal H^{\rm b}_k]\le1+p_{\rm err}.
\]
Previous errors are measurable at $\mathcal H^{\rm b}_k$, so no independence between episodes is needed. Multiplication by $V_k$ and the tower property give $\E V_{k+1}\le(1+p_{\rm err})\E V_k$. Since $V_1=1$, we obtain $\E V_M\le(1+p_{\rm err})^{M-1}$. Markov's inequality now gives
\[
 \PP(K\ge M)\le2^{-(M-d)/(2d-1)}(1+p_{\rm err})^{M-1}
 \le2^{d/(2d-1)}e^{-\lambda_dM}.
\]
Since $\log(1+p_{\rm err})<1/(4d)<\log2/(2d-1)$, we have $\lambda_d>0$. Taking the minimum with one proves \eqref{eq:build-tail}. Since $K\ge1$, it suffices to bound $\E K^s$ for integers $s\ge1$. Summing the tail and using $M^s-(M-1)^s\le sM^{s-1}$ gives
\[
 \E K^s=\sum_{M\ge1}\bigl(M^s-(M-1)^s\bigr)\PP(K\ge M)
 \le2^{d/(2d-1)}\sum_{M\ge1}sM^{s-1}e^{-\lambda_dM}<\infty.
\]
\end{proof}

\subsection{Detection and the finite transient}\label{app:escape}
We first bound, on each sample path, how long an incorrect certificate can remain undetected (Lemma~\ref{lem:escape}). Lemma~\ref{lem:finite-transient} then shows that the expected total time spent with incorrect certificates or in repair is finite.

Set $\Lambda(\epage)=\log(4d\epage^6/\alpha)$. At a trigger of age $D_k<\infty$, the trigger rule and $n_a,n_b\le D_k$ imply
\[
 g>\rho(n_a,D_k)+\rho(n_b,D_k)
 \ge\sqrt{2\Lambda(D_k)/D_k},\qquad
 \nrep\le1+\frac{4d^2D_k\log(2d/\eta)}{\Lambda(D_k)}.
\]
Thus the duration $D^{\rm rep}_k=v\nrep$ of the repair that follows episode $k$ (set to zero if the episode never triggers) satisfies, on every sample path,
\begin{equation}\label{eq:phasebound} D^{\rm rep}_k\le\kappa_dD_k,\qquad
 \kappa_d=v\left(1+
 \frac{4d^2\log(2d/\eta)}{\log(4d/\alpha)}\right).
\end{equation}
Let $W_T$ count the rounds through $T$ that belong to episodes with incorrect certificates, covers included, let $\Psi_T$ count the repair rounds through $T$, and let
\[
 \Upsilon=\sum_{k\ge1}\one_{\mathcal A_k}\one\{k\text{ correct}\}
                   D_k\one\{D_k<\infty\}.
\]
Only completed correct episodes enter $\Upsilon$. Since correctness and reachability are measurable at $\mathcal H^{\rm b}_k$, summing \eqref{eq:duration} over reached builds bounds its expectation. Each repair, even one still unfinished at $T$, is charged to the whole learning episode that triggered it, including its cover. Thus
\begin{equation}\label{eq:correct-time}
 \E \Upsilon\le\alpha\E K<\infty,\qquad
 \Psi_T\le\kappa_d(W_T+\Upsilon).
\end{equation}

For $\varepsilon>0$, let $\bar\xi_{i,n}$ be the mean of the first $n$ rewards in
arm $i$'s stream and define
\[
 H_\varepsilon=1+\sup\{n\ge1:\exists i,\ |\bar\xi_{i,n}-\mu_i|>\varepsilon\},
 \qquad \sup\varnothing=0.
\]
For every $n\ge H_\varepsilon$, all $d$ stream means are within $\varepsilon$ of their expectations. This threshold is random in the observation count and is not a stopping time. A union bound gives
\begin{equation}\label{eq:burntail}
 \PP(H_\varepsilon>h)
 \le2d\sum_{n\ge h}e^{-2n\varepsilon^2}
 =\frac{2de^{-2h\varepsilon^2}}{1-e^{-2\varepsilon^2}},\qquad h\in\mathbb N,\ h\ge1.
\end{equation}
Define $H_{k,\varepsilon}$ from the unused streams at build $k$.
Lemma~\ref{lem:fresh-tail} gives the same conditional tail bound and hence
\[
 \E H_\varepsilon^s<\infty,\qquad
 \E[H_{k,\varepsilon}^s\mid\mathcal H^{\rm b}_k]\le C_{\varepsilon,s}<\infty
 \quad(s>0).
\]
The moment bounds follow by summing
$((h+1)^s-h^s)\PP(H_\varepsilon>h)$ over integers $h\ge0$.
The bound needs no independence between the thresholds $H_{k,\varepsilon}$ of different builds.

For this analysis, define $U_i(t)$ by \eqref{eq:index} at every round,
including covers and repairs, whether or not the action rule uses it.

\begin{auxlemma}[Summable index underestimation]\label{lem:undercoverage}
For any policy, with $U_i(t)$ defined by \eqref{eq:index} at every round and $\mathcal U_t=\{\exists i:U_i(t)<\mu_i\}$,
\begin{equation}\label{eq:Z}
 Z:=\sum_{t\ge1}\one_{\mathcal U_t},\qquad \E Z<\infty.
\end{equation}
\end{auxlemma}
\begin{proof}
We cover the possible sample sizes by geometric blocks, bound each block with an exponential supermartingale and Ville's inequality, and sum the resulting $O(1/(t\log^4t))$ probabilities over $t$.

For a Bernoulli stream of mean $\mu$, write $V_n=\sum_{s\le n}X_s$ and $\widehat\mu_n=V_n/n$. Fix $x\ge1$ and $t\ge2$. Cover $[1,t]$ by geometric intervals $[u,u']$, where $u=(1+1/x)^j$ and $u'=\min\{(1+1/x)u,t\}$. Since $\log(1+1/x)\ge1/(x+1)$, the number of intervals is at most
\[
 \Bigl\lceil\frac{\log t}{\log(1+1/x)}\Bigr\rceil+1\le(x+1)\log t+2.
\]

For $n\in[u,u']$, the event
\[
 \widehat\mu_n<\mu,\qquad n\kl(\widehat\mu_n,\mu)>x
\]
forces $\widehat\mu_n\le\xi$, where $\xi\in[0,\mu)$ solves $\kl(\xi,\mu)=x/u'$. Indeed, $\kl(\widehat\mu_n,\mu)>x/n\ge x/u'$, and $p\mapsto\kl(p,\mu)$ decreases on $[0,\mu]$. If $x/u'>\kl(0,\mu)$, the event is empty. Otherwise, when $0<\xi<\mu$, use the exponential martingale
\[
 \lambda=\log\frac{\xi(1-\mu)}{\mu(1-\xi)}<0,\qquad
 M_n=\exp\{\lambda V_n-n\log(1-\mu+\mu e^\lambda)\}.
\]
This choice of $\lambda$ satisfies the identity \eqref{eq:chernoff-identity}. On the event, $V_n\le n\xi$ and $\lambda<0$, so
\[
 \log M_n\ge n\{\lambda\xi-\log(1-\mu+\mu e^\lambda)\}
 =n\kl(\xi,\mu)\ge\frac{ux}{u'}
 \ge\frac{x}{1+1/x}\ge x-1.
\]
The process $(M_n)$ is a nonnegative martingale with $M_0=1$, so Ville's inequality bounds the probability of this event anywhere in the interval by $e^{1-x}$. For $x=1$ the same bound is trivial. At the endpoint $\xi=0$, use $M_n=\one\{V_n=0\}(1-\mu)^{-n}$. Summing over intervals yields
\[
 \PP(\exists n\le t:\widehat\mu_n<\mu,\ n\kl(\widehat\mu_n,\mu)>x)
 \le\mathrm e\{(x+1)\log t+2\}e^{-x}.
\]

With adaptive counts, an unobserved arm has index one. For every other arm,
\[
 \{U_i(t)<\mu_i\}\subseteq
 \bigcup_{1\le n\le t-1}
 \{\widehat\mu_{i,n}<\mu_i,\ n\kl(\widehat\mu_{i,n},\mu_i)>f(t)\}.
\]
Indeed, if $N_i(t-1)=n\ge1$ and $U_i(t)<\mu_i$, then $\widehat\mu_{i,n}<\mu_i$ and $n\kl(\widehat\mu_{i,n},\mu_i)>f(t)$, because $u\mapsto\kl(\widehat\mu_{i,n},u)$ increases on $[\widehat\mu_{i,n},1]$. The bound above with $x=f(t)\ge1$ therefore applies at the adaptive count $N_i(t-1)$ without conditioning on that count. Summing over arms gives
\[
 \PP(\mathcal U_t)\le
 d\mathrm e\{(f(t)+1)\log t+2\}e^{-f(t)}
 =O\!\left(\frac1{t\log^4t}\right).
\]
Summing this bound and including the finitely many initial times gives, by Tonelli's theorem, $\E Z=\sum_t\PP(\mathcal U_t)<\infty$, proving \eqref{eq:Z}.
\end{proof}

If the means are not all equal, set
\[
 \gamma=\min_{\mu_i\ne\mu_j}|\mu_i-\mu_j|>0,\qquad
 \varepsilon=\gamma/32,\qquad H=H_\varepsilon,\quad H_k=H_{k,\varepsilon},
\]
and $Z_k(\epage)=\sum_{t=\tau_k+1}^{\tau_k+\epage}\one_{\mathcal U_t}$.

\begin{auxlemma}[Detection of an incorrect certificate]\label{lem:escape}
Assume that the arm means are not all equal. Suppose episode $k$ has an incorrect certificate and no test has triggered
through age $\epage\ge v$. With $t_*=\tau_k+\epage+1$,
\begin{equation}\label{eq:escapeone}
 \epage\le C_\mu\{f(t_*)+H+H_k+Z_k(\epage)+1\},
\end{equation}
where $C_\mu<\infty$ depends only on the instance and not on $k$, $\epage$, or the history.
\end{auxlemma}
\begin{proof}
We treat the two failure types of Lemma~\ref{lem:regular} separately. Every forced play samples both ends of an inverted basis edge, so its test fires once both have enough local observations. Call an outside arm $i$ \emph{improving} if $\mu_i>\mu_{j(i)}$. For an improving outside exchange, we charge each optimistic round to a selected outside arm with the largest index gain. Arms without positive gain receive only $O_\mu(f(t))$ charges, so at least one improving arm, possibly different from the one that starts the argument, collects enough local observations for its test to fire.

Fix the arm streams and write $F_*=f(t_*)$. By Lemma~\ref{lem:regular}, either a basis edge is inverted or the ordered chain has an improving outside exchange.

Pinsker's inequality (Appendix~\ref{app:aux-information}) implies
\begin{equation}\label{eq:index-upper}
 \bar\mu_i(t-1)\le U_i(t)
 \le\bar\mu_i(t-1)+\sqrt{\frac{f(t)}{2N_i(t-1)}}
 \quad\text{when }N_i(t-1)>0.
\end{equation}
Let $n_j(v+u)$ be the local count of $j$ after the cover and $u$ further rounds. Forced plays give
\begin{equation}\label{eq:basis-observation-quota}
 n_j(v+u)\ge1+\lceil u/2\rceil\qquad(j\in B,\ u\ge0).
\end{equation}

\emph{Case 1: an inverted basis edge.}
Suppose
\[
 \epage\ge2v+4,\qquad \epage\ge4H_k,\qquad
 \epage\ge128\Lambda(\epage)/\gamma^2.
\]
Then $n_j\ge\epage/4\ge H_k$ and $\rho(n_j,\epage)\le\gamma/8$ for every $j\in B$. An inverted edge $(a,b)$ satisfies
\[
 \widehat\mu_a-\widehat\mu_b\ge\gamma-2\varepsilon=15\gamma/16
 >\gamma/2\ge2[\rho(n_a,\epage)+\rho(n_b,\epage)],
\]
contradicting the absence of a trigger.

\emph{Case 2: an ordered chain and an improving outside exchange.}
There is an improving outside arm $a$, and $\mu_a-\mu_{j(a)}\ge\gamma$ because both are means of distinct levels. Call $i\notin B$ \emph{nonimproving} when $\mu_i\le\mu_{j(i)}$. Suppose
\begin{equation}\label{eq:escape-basis-thresholds}
 \epage\ge8(v+3),\qquad \epage\ge8H,\qquad
 \epage\ge4096F_*/\gamma^2.
\end{equation}
We use the first half of the episode to make the basis indices accurate and the second half to count informative optimistic plays.

\emph{(a) Accurate basis indices.} Consider local rounds $\lfloor \epage/2\rfloor+1,\ldots,\epage$. They all follow the cover. Before the first of them, every basis arm has at least
\[
 1+\lceil(\lfloor \epage/2\rfloor-v)/2\rceil\ge \epage/8
\]
local observations, and at least as many global ones. Alternation also gives
\begin{equation}\label{eq:late-maximization-count}
 \#\{\text{optimistic rounds in the second half}\}
 \ge\lfloor\lceil\epage/2\rceil/2\rfloor\ge\epage/8.
\end{equation}
Since $\epage/8\ge H$, \eqref{eq:index-upper} and \eqref{eq:escape-basis-thresholds} give, for every basis arm $j$ throughout the second half,
\[
 \mu_j-\varepsilon\le U_j(t)
 \le\mu_j+\varepsilon+\sqrt{4F_*/\epage}
 \le\mu_j+\gamma/16.
\]

\emph{(b) Each eligible round has a selected arm with a large index gain.} Take an optimistic round outside $\mathcal U_t$. The selected maximizer $a^+_t$ in $a$'s group satisfies
\[
 U_{a^+_t}(t)-U_{j(a)}(t)\ge U_a(t)-U_{j(a)}(t)\ge15\gamma/16,
\]
so $a^+_t\notin B$. Among the selected outside arms, let $c_t$ maximize the index gain, with ties broken by label, and charge the round to $c_t$. Each eligible round is charged to exactly one arm, even when several outside arms are selected, and
\begin{equation}\label{eq:detection-charge}
 c_t\in A_t\setminus B,\qquad
 U_{c_t}(t)-U_{j(c_t)}(t)>\gamma/2.
\end{equation}
Each charge increases both the global and the local count of $c_t$.

\emph{(c) Nonimproving arms receive few charges.} Let $i$ be nonimproving with $N_i(t-1)\ge\max\{H,8F_*/\gamma^2\}$. By \eqref{eq:index-upper}, $U_i(t)\le\mu_i+\varepsilon+\sqrt{F_*/(2N_i(t-1))}$. Part~(a) gives $U_{j(i)}(t)\ge\mu_{j(i)}-\varepsilon\ge\mu_i-\varepsilon$. Hence
\[
 U_i(t)-U_{j(i)}(t)
 \le2\varepsilon+\sqrt{F_*/(2N_i(t-1))}
 \le5\gamma/16<\gamma/2,
\]
and $i$ cannot be charged. A given pre-observation count of $i$ occurs on at most one charge to $i$. So the charges to nonimproving arms in the second half number at most
\begin{equation}\label{eq:nonimproving-charge-budget}
 \beta_q=q\{H+\lceil8F_*/\gamma^2\rceil+1\}.
\end{equation}

\emph{(d) Some improving arm triggers.} At most $Z_k(\epage)$ optimistic rounds lie in $\mathcal U_t$. Suppose
\[
 \epage\ge16\{Z_k(\epage)+\beta_q+1\},\qquad
 \epage\ge32qH_k,\qquad \epage\ge512q\Lambda(\epage)/\gamma^2.
\]
By \eqref{eq:late-maximization-count} and part~(c), at least $\epage/8-Z_k(\epage)-\beta_q\ge \epage/16$ rounds are charged to improving arms. There are at most $q$ improving arms, so one of them, say $i$ (possibly different from $a$), has $n_i\ge\epage/(16q)$ local observations. Its partner has $n_{j(i)}\ge\epage/8$. Therefore
\begin{equation}\label{eq:escape-local-accuracy}
 \min\{n_i,n_{j(i)}\}\ge H_k,\qquad
 \max\{\rho(n_i,\epage),\rho(n_{j(i)},\epage)\}
 \le\sqrt{\frac{8q\Lambda(\epage)}{\epage}}\le\frac\gamma8.
\end{equation}
The empirical gain of the edge $(i,j(i))$ is then at least $\gamma-2\varepsilon=15\gamma/16$, while the trigger threshold is at most $\gamma/2$. The edge triggers, a contradiction.

In either case, absence of a trigger requires at least one threshold to fail. Each threshold is bounded by the right-hand side below. Hence
\begin{equation}\label{eq:escape-explicit}
\begin{split}
 \epage\le{}&16(v+3)+(8+16q)H+32qH_k+16Z_k(\epage)+32q+16\\
       &+\gamma^{-2}\{(4096+128q)F_*+512q\Lambda(\epage)\}.
\end{split}
\end{equation}
Finally, $\epage\le t_*$ gives $\Lambda(\epage)\le\log(4d/\alpha)+6f(t_*)$. Absorbing the fixed instance-dependent coefficients into $C_\mu$ proves \eqref{eq:escapeone}.
\end{proof}

\begin{auxlemma}[Finite transient duration]\label{lem:finite-transient}
Under the assumptions of Theorem~\ref{thm:split}, the total number $W_\infty$ of incorrect learning rounds and the total repair duration $\Psi_\infty$ of Algorithm~\ref{alg:split} satisfy
\begin{equation}\label{eq:stabilization}
 \E W_\infty<\infty,\qquad
 \E \Psi_\infty\le\kappa_d\E(W_\infty+\Upsilon)<\infty.
\end{equation}
Also, $\E\tau_{\rm last}<\infty$, and the last certificate is correct almost surely.
\end{auxlemma}
\begin{proof}
We apply Lemma~\ref{lem:escape} to every incorrect episode, sum the bounds up to the last incorrect round, and solve the resulting self-bounding inequality for $W_T$. Repair durations are then controlled by the episodes that trigger them.

\emph{Constant means.} If all means coincide, every certificate is correct. Then $W_\infty=0$, and \eqref{eq:correct-time} gives $\E \Psi_\infty<\infty$. The last-build argument below still applies. For the rest of the proof, assume at least two mean levels.

Apply Lemma~\ref{lem:escape} to each incorrect episode's portion observed by $T$. If it triggers at age $D_k>v$, apply the lemma at $D_k-1$ and add the triggering round. An episode triggering at its first test, or a prefix shorter than $v$, contributes at most $v$ rounds per build.

Let $s_T$ be the last incorrect learning round by $T$, taking $s_T=0$ when $W_T=0$. Stopping the sum at $s_T$ replaces $\log(\mathrm e+T)$ by $\log(\mathrm e+s_T)$, which we can control through $W_T$. Every application above has $t_*\le s_T+1$, so $f(t_*)\le C\log(\mathrm e+s_T)$ for an absolute constant $C$. Episode portions are disjoint, and hence their underestimation counts sum to at most $Z$. We obtain
\begin{equation}\label{eq:escape-sum}
 W_T\le C_\mu K\log(\mathrm e+s_T)+\Xi_{\mu,0},\qquad
 \Xi_{\mu,0}=C_\mu\left(KH+\sum_{k\le K}H_k+Z+K\right).
\end{equation}
The tail bounds in \eqref{eq:build-tail} and \eqref{eq:burntail}, together with freshness at reached builds, give
\[
 \E(KH)\le(\E K^2\,\E H^2)^{1/2}<\infty,\qquad
 \E\sum_{k\le K}H_k
 =\sum_k\E[\one_{\mathcal A_k}\E(H_k\mid\mathcal H^{\rm b}_k)]
 \le C_\mu\E K<\infty.
\]
Together with $\E Z<\infty$, these bounds give $\E\Xi_{\mu,0}<\infty$.

All correct episodes before $s_T$ have ended, so their durations are included in $\Upsilon$. The remaining rounds are incorrect learning or repair rounds. Therefore
\[
 s_T\le W_T+\Upsilon+\Psi_{s_T}+1
 \le(1+\kappa_d)(W_T+\Upsilon)+1.
\]
Expanding the right-hand side shows $\mathrm e+s_T\le(2+\kappa_d)(\mathrm e+W_T)(1+\Upsilon)$. Taking logarithms in \eqref{eq:escape-sum} gives
\begin{equation}\label{eq:escape-closure}
 W_T\le a_\mu K\log(\mathrm e+W_T)+\Xi_\mu,\qquad
 \Xi_\mu=\Xi_{\mu,0}+a_\mu K\{\log(2+\kappa_d)+\log(1+\Upsilon)\}.
\end{equation}
The new remainder is integrable. Since $\log(1+y)\le\sqrt y$ for $y\ge0$, the Cauchy--Schwarz inequality gives
\[
 \E[K\log(1+\Upsilon)]\le\E[K\sqrt\Upsilon]\le(\E K^2\,\E \Upsilon)^{1/2}<\infty,
\]
and therefore $\E \Xi_\mu<\infty$.

It remains to solve \eqref{eq:escape-closure} for $W_T$. For $a,w\ge0$, the function $w\mapsto\log(\mathrm e+w)$ is concave, so it lies below its tangent at $w=2a$:
\[
 a\log(\mathrm e+w)
 \le a\log(\mathrm e+2a)+\frac{a(w-2a)}{\mathrm e+2a}
 \le a\log(\mathrm e+2a)+w/2.
\]
Thus, for $a,b,w\ge0$,
\[
 w\le a\log(\mathrm e+w)+b
 \ \Longrightarrow\ w\le2a\log(\mathrm e+2a)+2b.
\]
We apply this with $a=a_\mu K$ and $b=\Xi_\mu$. For every $T$,
\[
 W_T\le2a_\mu K\log(\mathrm e+2a_\mu K)+2\Xi_\mu.
\]
The right-hand side does not depend on $T$, and its expectation is finite by \eqref{eq:build-tail}. Monotone convergence proves $\E W_\infty<\infty$. Then \eqref{eq:correct-time} gives the repair-time bound in \eqref{eq:stabilization}.

Since $K<\infty$ almost surely and every episode before the last build is completed,
\[
 \tau_{\rm last}\le W_\infty+\Upsilon+\Psi_\infty,\qquad
 \E\tau_{\rm last}<\infty.
\]
An incorrect final certificate would create infinitely many incorrect learning rounds, contradicting $\E W_\infty<\infty$. This pathwise inequality does not require $\tau_{\rm last}$ to be a stopping time. The learner need not be able to identify the last build when it occurs (Appendix~\ref{app:completion}).
\end{proof}

\paragraph{A general form of the stabilization argument.}\phantomsection\label{app:stabilization-interface}
The variants in Appendix~\ref{app:variants} change how long repairs and prefixes take, so we record the argument above in a form they can reuse. Suppose \eqref{eq:escape-sum} holds with $\E K^2<\infty$, $\E\Xi_{\mu,0}<\infty$, and
\begin{equation}\label{eq:variant-clock}
 s_T\le c(h_0+W_T+\Upsilon+V+1),\qquad \E(\Upsilon+V)<\infty,
\end{equation}
where $h_0\ge0$, $c\ge1$ are deterministic and $V\ge0$ is additional sampling time. The inequality
\[
 \mathrm e+s_T\le(\mathrm e+c)(1+h_0)(\mathrm e+W_T)(1+\Upsilon+V)
\]
gives $W_T\le a_\mu K\log(\mathrm e+W_T)+\widetilde\Xi_\mu$, where
\[
 \widetilde\Xi_\mu=
 \Xi_{\mu,0}+a_\mu K\{\log(\mathrm e+c)+\log(1+h_0)+\log(1+\Upsilon+V)\}.
\]
The remainder is integrable because
\[
 \E[K\log(1+\Upsilon+V)]\le(\E K^2\,\E(\Upsilon+V))^{1/2}<\infty.
\]
Also, $K\log(\mathrm e+2a_\mu K)\le C_\mu(1+K^2)$. The same tangent bound therefore yields an integrable upper bound,
\begin{equation}\label{eq:variant-transient}
 W_T\le2a_\mu K\log(\mathrm e+2a_\mu K)+2\widetilde\Xi_\mu,
 \qquad \E W_\infty<\infty.
\end{equation}
For constant means, $W_\infty=0$ without a detection estimate.

\subsection{Selection counts and the known-matroid lower bound}\label{app:global-count}
On each nonexceptional round, regret comes only from selected outside arms with positive insertion loss. Lemma~\ref{lem:retained-count} counts these selections across all episodes, using only the global statistics, so the count does not restart at each build.
\begin{auxlemma}[KL-UCB selection count across episodes]\label{lem:retained-count}
Fix any policy, an arm $i$, and $m\in(\mu_i,1)$. Let
\[
 \widetilde N_i(m,T)=\sum_{t=1}^T\one\{i\in A_t,\ U_i(t)\ge m\},\qquad
 I=\kl(\mu_i,m),\quad
 a=\log\frac{m(1-\mu_i)}{\mu_i(1-m)}>0.
\]
For all $T\ge1$,
\begin{equation}\label{eq:KLcount}
 \E \widetilde N_i(m,T)\le\frac{f(T)}I+
 C_{\mu_i,m}(\sqrt{f(T)}+1),
\end{equation}
where $C_{\mu_i,m}<\infty$ is independent of the certificate sequence.
\end{auxlemma}
\begin{proof}
Beyond $f(T)/I$ global observations, a selection with index at least $m$ requires an upward deviation of the empirical mean. The tangent bound \eqref{eq:kl-tangent} turns this event into a deviation of a Bernoulli sum, and we sum its probability over the sample size.

Write $V_n=\sum_{s\le n}\xi_{i,s}$ and $\widehat\mu_n=V_n/n$. Convexity of $p\mapsto\kl(p,m)$, whose derivative at $\mu_i$ is $-a$, gives
\begin{equation}\label{eq:kl-tangent}
 \kl(p,m)\ge I-a(p-\mu_i),\qquad p\in[0,1].
\end{equation}
Suppose $i$ is selected at $t\le T$, with $n=N_i(t-1)>f(T)/I$ and $U_i(t)\ge m$. If $\widehat\mu_n<m$, then $U_i(t)\ge m$ gives $n\kl(\widehat\mu_n,m)\le f(t)$, because $u\mapsto\kl(\widehat\mu_n,u)$ increases on $[\widehat\mu_n,1]$. With \eqref{eq:kl-tangent} at $p=\widehat\mu_n$, this gives
\[
 nI-an(\widehat\mu_n-\mu_i)
 \le n\kl(\widehat\mu_n,m)\le f(t)\le f(T).
\]
If $\widehat\mu_n\ge m$, \eqref{eq:kl-tangent} at $p=m$ gives
$an(\widehat\mu_n-\mu_i)\ge an(m-\mu_i)\ge nI$.
Thus, in either case,
\begin{equation}\label{eq:count-deviation}
 V_n-n\mu_i\ge\frac{nI-f(T)}a.
\end{equation}

Every selection increments the global count $N_i$, so each pre-selection count appears at most once, even across episodes. Put $h=f(T)/I$. There are at most $\lfloor h\rfloor+1$ possible counts from zero through $h$, and all later qualifying counts satisfy \eqref{eq:count-deviation}. Hence
\[
 \widetilde N_i(m,T)\le\lfloor h\rfloor+1+
 \sum_{n>h}\one\!\left\{V_n-n\mu_i\ge\frac{I(n-h)}a\right\}.
\]
Taking expectations and applying Hoeffding at each deterministic count gives
\[
 \E \widetilde N_i(m,T)\le h+1+
 \sum_{n>h}\exp\!\left(-\frac{2I^2(n-h)^2}{a^2n}\right).
\]

We split the sum at $n=2h$. For $h<n\le2h$, we use $n\le2h$ in the denominator. The resulting summand decreases in $n-h$, so comparison with an integral gives
\[
\begin{split}
 \sum_{h<n\le2h}\exp\!\left(-\frac{2I^2(n-h)^2}{a^2n}\right)
 &\le\sum_{h<n\le2h}\exp\!\left(-\frac{I^2(n-h)^2}{a^2h}\right)\\
 &\le1+\int_0^\infty e^{-I^2u^2/(a^2h)}\,du
 =1+\frac{a\sqrt{\pi h}}{2I},
\end{split}
\]
where the extra one covers noninteger $h$. For $n>2h$, we have $n-h>n/2$, so
\[
 \sum_{n>2h}\exp\!\left(-\frac{2I^2(n-h)^2}{a^2n}\right)
 \le\sum_{n\ge1}e^{-I^2n/(2a^2)}
 \le\frac1{1-e^{-I^2/(2a^2)}}.
\] The total remainder above $f(T)/I$ is thus at most
\[
 2+\frac{a\sqrt\pi}{2I^{3/2}}\sqrt{f(T)}
   +\frac1{1-e^{-I^2/(2a^2)}}.
\]
This proves \eqref{eq:KLcount} with a constant depending only on $\mu_i$ and $m$, not on the certificates.
\end{proof}

\begin{auxlemma}[Known-matroid lower bound, Proposition~\ref{prop:benchmark}]\label{lem:benchmark-lower}
For any universally feasible, uniformly efficient policy and every mean vector,
\begin{equation}\label{eq:mean-allocation-lower}
 \liminf_{T\to\infty}\frac{\E_\mu N_i(T)}{\log T}\ge I_i^{-1}
 \quad(i\in E_+),
\end{equation}
and $\liminf_{T\to\infty}R_\mu(T)/\log T\ge C^\star(\mu)$.
The bound holds even if the policy knows the matroid.
\end{auxlemma}
\begin{proof}
We use the standard change-of-measure argument \citep{lai1985} on a single arm.

Fix $i\in E_+$ and $u\in(m_i,1)$. Keep the matroid fixed and change only $\mu_i$ to $u$, calling the new vector $\mu'$. By Lemma~\ref{lem:insertion}, some basis $B_i\ni i$ has $\mu(B_i)=\mu^\star-\Delta_i$. For every basis $A$ with $i\notin A$,
\[
\begin{split}
 \mu'(B_i)-\mu'(A)&=\mu(B_i)+(u-\mu_i)-\mu(A)\\
 &\ge(\mu^\star-\Delta_i)+(u-\mu_i)-\mu^\star=u-m_i>0.
\end{split}
\]
Under $\mu'$, every basis that omits $i$ therefore loses at least $u-m_i$. Under $\mu$, by \eqref{eq:exchange-regret}, each selection of $i$ costs at least $\Delta_i$. Uniform efficiency on both instances therefore gives, for every $a>0$,
\[
 \E_\mu N_i(T)\le R_\mu(T)/\Delta_i=o(T^a),\qquad
 \E_{\mu'}[T-N_i(T)]\le R_{\mu'}(T)/(u-m_i)=o(T^a).
\]

Set $E_T=\{N_i(T)\le T/2\}$, $p_T=\PP_\mu(E_T)$, and $q_T=\PP_{\mu'}(E_T)$. Markov's inequality gives, for $0<a<1$,
\[
 1-p_T\le\frac{2\E_\mu N_i(T)}T\longrightarrow0,\qquad
 q_T\le\frac{2\E_{\mu'}[T-N_i(T)]}T=o(T^{a-1}).
\]
Since only arm $i$ changes, Lemma~\ref{lem:aux-change} yields
\[
 \E_\mu N_i(T)\kl(\mu_i,u)
 \ge\kl(p_T,q_T)\ge p_T\log(1/q_T)-\log2.
\]
The last inequality follows by bounding binary entropy by $\log2$ and dropping the nonnegative term $(1-p_T)\log(1/(1-q_T))$. Since $p_T\to1$ and $\liminf_T\log(1/q_T)/\log T\ge1-a$,
\[
 \liminf_{T\to\infty}
 \frac{\E_\mu N_i(T)\kl(\mu_i,u)}{\log T}\ge1-a.
\]

First let $a\downarrow0$, then $u\downarrow m_i$. Continuity of KL gives \eqref{eq:mean-allocation-lower}. Summing the arm bounds in \eqref{eq:exchange-regret} proves the regret lower bound. Neither step assumes distinct means or an unknown matroid.
\end{proof}

\section{\texorpdfstring{Proofs of the query lower bounds (Theorem~\ref{thm:information} and Proposition~\ref{prop:completion-main})}{Proofs of the query lower bounds}}\label{app:information}
The family below has a common mean vector and optimal basis, but structure-dependent optimal sampling rates. These rates identify the hidden group labels.

\subsection{\texorpdfstring{Proof of Theorem~\ref{thm:information}}{Proof of the query lower bound} (query lower bound)}\label{app:proof-information}
Until Appendix~\ref{app:completion}, let $2\le r<d$ and $q=d-r$. The anchor subscripts label groups in increasing order of mean. Fix anchors $b_1,\ldots,b_r$, outside elements $e_1,\ldots,e_q$,
and means
\[
 0<p_1<\cdots<p_q<\nu_1<\cdots<\nu_r<1.
\]
For $\theta\in[r]^q$, let $\mathcal M_\theta$ be the capacity-one partition
matroid with groups
\[
 G_j(\theta)=\{b_j\}\cup\{e_i:\theta_i=j\},\qquad j\in[r].
\]
These loopless rank-$r$ instances share the means
$\mu_{b_j}=\nu_j$, $\mu_{e_i}=p_i$, and the unique optimal basis
$B^\star=\{b_1,\ldots,b_r\}$. Also,
$\Gamma_{B^\star}(e_i)=\{b_{\theta_i}\}$. Write
\[
 I_{\theta,i}=\kl(p_i,\nu_{\theta_i}),\qquad
 v_{\theta,i}=I_{\theta,i}^{-1},\qquad
 \Delta_{\theta,i}=\nu_{\theta_i}-p_i>0.
\]
A feasible basis selects exactly one arm per group, so
\begin{equation}\label{eq:partition-regret-identity}
 R_\theta(T)=\sum_{i=1}^q\Delta_{\theta,i}\E_\theta N_{e_i}(T),\qquad
 C^\star_\theta=\sum_{i=1}^q\Delta_{\theta,i}v_{\theta,i}.
\end{equation}
For $T\ge2$, write $x_{i,T}=N_{e_i}(T)/\log T$.

\begin{restated}{Theorem~\ref{thm:information}}{Query lower bound}
Let $2\le r<d$, and let a universally feasible, uniformly efficient policy satisfy $R_\mu(T)/\log T\to C^\star(\mu)$ on every loopless rank-$r$ instance with a unique optimal basis. Then there is a family of $r^{d-r}$ loopless rank-$r$ instances that share one mean vector, with distinct entries, and one unique optimal basis, such that the average of $\E Q_\infty$ over the family is at least $(d-r)\log_2r$. In particular, some instance satisfies
\[
 \E Q_\infty\ge(d-r)\log_2r.
\]
The conclusion still holds if the policy is required to attain $C^\star(\mu)$ only on instances with distinct means.
\end{restated}
\begin{proof}[Proof of Theorem~\ref{thm:information}]
We decode the hidden labels from the sampling counts, and then bound the information that makes this possible by the expected number of queries. Two lemmas, proved in Appendices~\ref{app:allocation-lb} and~\ref{app:allocation-recovery} below, supply the ingredients. Lemma~\ref{lem:allocation-exact} shows that an optimal learner samples $e_i$ at the rate $v_{\theta,i}$ in $L^1$, and Lemma~\ref{lem:answer-code} bounds the information in the answer string by $\E Q_T$.

Define $v_{i,j}=1/\kl(p_i,\nu_j)$ and
$\delta_i=\min_{j\ne k}|v_{i,j}-v_{i,k}|>0$. Positivity follows from
\[
 \partial_u\kl(p_i,u)=\frac{u-p_i}{u(1-u)}>0\qquad(u>p_i).
\]
For the lower-bound argument we give the decoder the common mean vector, while the policy still observes only the feedback of Section~\ref{sec:model}. Let $\widehat\theta_{T,i}$ be the index whose target $v_{i,j}$ is closest
to $x_{i,T}$, with ties broken by index. An error on arm $i$
requires $|x_{i,T}-v_{\theta,i}|\ge\delta_i/2$. Markov's inequality,
a union bound, and \eqref{eq:allocation-L1} give
\begin{equation}\label{eq:decoder-error}
 \PP_\theta(\widehat\theta_T\ne\theta)
 \le\sum_{i=1}^q\frac2{\delta_i}
          \E_\theta|x_{i,T}-v_{\theta,i}|\longrightarrow0.
\end{equation}

The decoder is measurable with respect to $(\Omega,\mathsf Z_T)$. Let $\eta_T=\PP(\widehat\theta_T\ne\Theta)$. Then \eqref{eq:decoder-error} and finiteness of the family imply $\eta_T\to0$. Fano's inequality (Appendix~\ref{app:aux-information}), applied with $Y=(\Omega,\mathsf Z_T)$ and $m=r^q$, gives
\[
 H(\Theta\mid\Omega,\mathsf Z_T)
 \le h_2(\eta_T)+\eta_T\log_2(r^q-1),
\]
Since the uniform prior has $H(\Theta)=q\log_2r$, Lemma~\ref{lem:answer-code} gives
\[
 \frac1{r^q}\sum_{\theta\in[r]^q}\E_\theta Q_T
 \ge q\log_2r-h_2(\eta_T)-\eta_T\log_2(r^q-1).
\]

The error terms vanish and monotone convergence applies to $Q_T\uparrow Q_\infty$:
\[
 \frac1{r^q}\sum_{\theta\in[r]^q}\E_\theta Q_\infty\ge q\log_2r.
\]

At least one instance therefore has expected query count at least $q\log_2r$. The family and the single-arm alternatives used above all have distinct means, so the argument also holds when the model is restricted to that submodel.
\end{proof}

\subsection{Sampling rates under optimal regret}\label{app:allocation-lb}
We show that an optimal learner must sample each outside arm at the rate set by its own group, neither less nor more.
\begin{auxlemma}[Sampling rates under optimal regret]\label{lem:allocation-exact}
Let a universally feasible, uniformly efficient policy be run on $\mathcal M_\theta$. For every $i\in[q]$ and $\epsilon>0$, as $T\to\infty$,
\begin{equation}\label{eq:prob-allocation-lower}
 \PP_\theta\!\left(
 \frac{N_{e_i}(T)}{\log T}<v_{\theta,i}-\epsilon\right)\longrightarrow0.
\end{equation}
If, in addition, $R_\theta(T)/\log T\to C^\star_\theta$, then for every $i\in[q]$,
\begin{equation}\label{eq:allocation-L1}
 \E_\theta\left|
 \frac{N_{e_i}(T)}{\log T}-v_{\theta,i}\right|\longrightarrow0.
\end{equation}
\end{auxlemma}
\begin{proof}
A change of measure gives the lower sampling rate. Optimal regret, with positive regret weights, then rules out sampling above that rate, which gives $L^1$ convergence.

Fix $\beta\in(0,v_{\theta,i})$. At $u=\nu_{\theta_i}$, $\beta\kl(p_i,u)<1$ because $\beta<v_{\theta,i}$. By continuity, choose $u\in(\nu_{\theta_i},1)$ close enough that this remains true, avoiding all other arm means. Keep $\mathcal M_\theta$ fixed and change only the mean of $e_i$ to $u$. Its unique optimal basis now contains $e_i$, and omitting $e_i$ costs at least $u-\nu_{\theta_i}$. Uniform efficiency implies
\begin{equation}\label{eq:alternative-omission}
 \E_{\theta,u}[T-N_{e_i}(T)]=o(T^a)\qquad(a>0).
\end{equation}

Let $\ell_n$ be the log-likelihood ratio of the original model to the alternative, based on the first $n$ observations $(\xi_{e_i,s})_{s\le n}$ of $e_i$:
\[
 \ell_n=\sum_{s=1}^n
 \log\frac{p_i^{\xi_{e_i,s}}(1-p_i)^{1-\xi_{e_i,s}}}
 {u^{\xi_{e_i,s}}(1-u)^{1-\xi_{e_i,s}}},\qquad \ell_0=0.
\]
Under $\PP_\theta$, the increments of $\ell_n$ are independent, have mean $k$, and lie in an interval of length $A$, where
\[
 k=\kl(p_i,u),\qquad A=\log\frac{u(1-p_i)}{p_i(1-u)}>0.
\]

Choose $c\in(\beta k,1)$. For $1\le n\le \beta\log T$, the threshold $c\log T$ exceeds the mean $nk$ by at least $(c-\beta k)\log T$, so Hoeffding's inequality gives
\[
 \PP_\theta(\ell_n>c\log T)\le\exp\Bigl\{-\frac{2(c-\beta k)^2\log^2T}{nA^2}\Bigr\}.
\]
A union bound over the possible positive counts gives
\begin{equation}\label{eq:llr-low-count}
 \PP_\theta\!\left(
 \max_{0\le n\le\lfloor \beta\log T\rfloor}\ell_n>c\log T\right)
 \le \beta\log T\;T^{-2(c-\beta k)^2/(\beta A^2)}=o(1).
\end{equation}

For $E_T=\{N_{e_i}(T)\le \beta\log T,\ \ell_{N_{e_i}(T)}\le c\log T\}$, Lemma~\ref{lem:aux-change}, applied with only the mean of $e_i$ changed, gives
\begin{align*}
 \PP_\theta(E_T)
 &=\E_{\theta,u}[\one_{E_T}e^{\ell_{N_{e_i}(T)}}]\\
 &\le T^c\PP_{\theta,u}(N_{e_i}(T)\le \beta\log T)\\
 &\le\frac{T^c\E_{\theta,u}[T-N_{e_i}(T)]}{T-\beta\log T}=o(1).
\end{align*}

For the last step choose $0<a<1-c$ in \eqref{eq:alternative-omission}. The denominator is positive for large $T$. Since
\[
 \{N_{e_i}(T)\le \beta\log T\}\subseteq E_T\cup
 \left\{\max_{0\le n\le\lfloor \beta\log T\rfloor}\ell_n>c\log T\right\},
\]
Equation~\eqref{eq:llr-low-count} proves $\PP_\theta(N_{e_i}(T)\le \beta\log T)\to0$. Set $\beta=v_{\theta,i}-\epsilon$ when this is positive. Otherwise the event in \eqref{eq:prob-allocation-lower} is empty.

Since $x_{i,T}=N_{e_i}(T)/\log T\ge0$, for every $\epsilon>0$ we have
\[
 \E_\theta(v_{\theta,i}-x_{i,T})_+
 \le\epsilon+v_{\theta,i}
       \PP_\theta(x_{i,T}<v_{\theta,i}-\epsilon).
\]
By \eqref{eq:prob-allocation-lower}, taking $\limsup_{T\to\infty}$ and then $\epsilon\downarrow0$ gives $\E_\theta(v_{\theta,i}-x_{i,T})_+\to0$.

The shortfall is bounded, and optimal regret forces the weighted excess to vanish because every weight is strictly positive. Writing the regret identity in \eqref{eq:partition-regret-identity} in terms of positive and negative parts gives
\[
 \sum_i\Delta_{\theta,i}\E_\theta(x_{i,T}-v_{\theta,i})_+
 =\frac{R_\theta(T)}{\log T}-C^\star_\theta
  +\sum_i\Delta_{\theta,i}\E_\theta(v_{\theta,i}-x_{i,T})_+
 \longrightarrow0.
\]
Every term on the left is nonnegative and every weight $\Delta_{\theta,i}$ is positive. Hence each expected excess also vanishes. The expected absolute deviation is the sum of these two parts, proving \eqref{eq:allocation-L1}.
\end{proof}

\subsection{Information in the oracle answers}\label{app:allocation-recovery}
Given the reward streams and policy randomness, the oracle answers are the only source of information about the labels. We bound this information by the expected number of queries.

\begin{auxlemma}[Information in the oracle answers]\label{lem:answer-code}
Let $\Theta$ be uniform on $[r]^q$, and let $\Omega$, independent of
$\Theta$, contain the common reward streams and policy randomness.
For any policy run on $\mathcal M_\Theta$ and the oracle answer string $\mathsf Z_T$ at a deterministic horizon $T$,
\begin{equation}\label{eq:answer-information}
 \mathbb I(\Theta;\Omega,\mathsf Z_T)\le\E Q_T.
\end{equation}
Information and entropy are measured in bits.
\end{auxlemma}
\begin{proof}
Given $\Omega$, the answer strings form a prefix-free code, and Kraft's inequality bounds their entropy. Fix $\Omega=\omega$. Given the answers, the policy's actions, queries, query times, and observed counts are deterministic. For almost every $\omega$, all attainable terminal strings are finite: the family has only $r^q$ members, and each makes finitely many queries by $T$.

For this fixed $\omega$, suppose both $w$ and a proper extension $ww'$ were terminal answer strings. The two runs agree through the answers in $w$. Thereafter their actions and rewards still agree until a further query is requested. If one run reaches $T$ without another query, the other must do the same, contradicting the extension. The strings are therefore prefix-free conditional on $\Omega$. Query times are also determined by the answers and $\omega$, so they require no additional symbols.

Write $p_w$ for the conditional probability of string $w$. Prefix-freeness gives $c_\omega=\sum_w2^{-|w|}\le1$ by Kraft's inequality (Appendix~\ref{app:aux-information}). Nonnegativity of relative entropy between $p_w$ and $2^{-|w|}/c_\omega$ yields
\[
 H(\mathsf Z_T\mid\Omega=\omega)
 \le\E[|\mathsf Z_T|\mid\Omega=\omega]+\log_2c_\omega
 \le\E[Q_T\mid\Omega=\omega].
\]
Averaging over $\Omega$ and using its independence from $\Theta$ gives
\[
 \mathbb I(\Theta;\Omega,\mathsf Z_T)
 =\mathbb I(\Theta;\mathsf Z_T\mid\Omega)
 \le H(\mathsf Z_T\mid\Omega)\le\E Q_T. \qedhere
\]
\end{proof}

\subsection{\texorpdfstring{Proof of Proposition~\ref{prop:completion-main}}{Proof of the completion proposition} (observable completion)}\label{app:completion}
A learner that announces its last query must first identify the whole matroid (Proposition~\ref{prop:completion-main}). We characterize when a finite transcript permits a universal query-free continuation. The necessity direction requires only sublinear regret.

Let $\mathfrak M_{d,r}$ be the finite class of labeled loopless rank-$r$
matroids. For a finite structural transcript $H$, the sequence of queried sets and their oracle answers, define
\[
 \mathfrak V(H)=\{\mathcal M\in\mathfrak M_{d,r}:
          \mathcal M\text{ agrees with every answer in }H\},
\]
and, when this version space is nonempty,
\[
 \mathcal B_\cap(H)=\bigcap_{\mathcal M\in\mathfrak V(H)}\mathcal B(\mathcal M),
 \qquad
 \mathcal B_\cup(H)=\bigcup_{\mathcal M\in\mathfrak V(H)}\mathcal B(\mathcal M).
\]
A universal query-free continuation must be feasible and have sublinear regret
($R_\mu(T)=o(T)$) for every structure in $\mathfrak V(H)$ and every vector of independent
Bernoulli rewards with means in $(0,1)$. This is a zero-error requirement across instances. It is stronger than identification with a fixed confidence level.

Proposition~\ref{prop:completion} is the full form of Proposition~\ref{prop:completion-main}. It assumes only sublinear regret, which uniform efficiency implies.
\begin{proposition}[Completion requires identification]\label{prop:completion}
A universal query-free continuation exists after a finite transcript $H$
with nonempty version space if and only if $|\mathfrak V(H)|=1$.
Consequently, if a universally feasible policy with sublinear regret on every instance has a stopping time $\tau_{\rm comp}$ after which it makes no query, then on $\{\tau_{\rm comp}<\infty\}$ the transcript at $\tau_{\rm comp}$ has a singleton version space almost surely. On a hidden uniform matroid $U_{r,d}$ with $2\le r<d$, the policy then makes at least $\binom dr$ queries by $\tau_{\rm comp}$ on this event.
\end{proposition}
\begin{proof}
A learner may stop querying only once its answers identify the matroid. The proof has three parts: a fixed transcript, a random completion time, and the cost of identifying a uniform matroid.

A matroid is determined by its bases, so
\[
 |\mathfrak V(H)|=1
 \iff\mathcal B_\cap(H)=\mathcal B_\cup(H).
\]
If the version space is a singleton, enumerate its $m_{\B}=|\B|$ bases. In epoch $[2^k,2^{k+1})$, the policy explores each basis $k$ times, then exploits the basis with largest empirical reward over all its designated exploration plays so far. Fix $k_0$ with $m_{\B}k\le2^k$ for $k\ge k_0$, where epochs count reward rounds after the transcript. Earlier rounds use any known basis.

For $k\ge2k_0$, each basis has at least $k^2/4$ designated samples. Let $\widehat\mu_k(\cdot)$ be the empirical basis rewards at epoch $k$. If a suboptimal basis $A$ with gap $\delta_A=\mu^\star-\mu(A)>0$ beats an optimal basis $B^\star$, then
\[
 \bigl(\widehat\mu_k(A)-\mu(A)\bigr)+\bigl(\mu(B^\star)-\widehat\mu_k(B^\star)\bigr)
 \ge\mu(B^\star)-\mu(A)=\delta_A,
\]
so one of the two terms is at least $\delta_A/2$. Since basis rewards lie in $[0,r]$, Hoeffding's inequality, applied to each of these one-sided events, bounds this probability by $2e^{-k^2\delta_A^2/(8r^2)}$.

Exploration therefore costs $O(m_{\B}r\log^2T)$ in expected regret. The total expected exploitation loss is at most
\[
 \sum_{k\ge2k_0}\sum_{A:\,\delta_A>0}
 2r\,2^k e^{-k^2\delta_A^2/(8r^2)}<\infty.
\]
The finitely many earlier epochs contribute a constant. Thus the continuation is feasible, query-free, and has $R_\mu(T)=o(T)$. If every basis is optimal, its regret is zero.

Conversely, suppose the version space contains two different structures. Choose $S\in\mathcal B_\cup(H)\setminus\mathcal B_\cap(H)$ and compatible matroids $\mathcal M_+,\mathcal M_-$ in which $S$ is, respectively, a basis and not a basis. Give elements of $S$ mean $3/4$ and all other elements mean $1/4$. In $\mathcal M_+$, $S$ is uniquely optimal and every other basis loses at least $1/2$. Couple the two continuations using identical reward streams and randomness. Without further queries their actions agree, so feasibility gives
\[
 \PP_{\mathcal M_+,\lambda}(A_t=S)
 =\PP_{\mathcal M_-,\lambda}(A_t=S)=0\qquad(t\ge1),
\]
where $\lambda_i=3/4$ on $S$ and $1/4$ off $S$. Consequently $R_{\mathcal M_+,\lambda}(T)\ge T/2$, which rules out sublinear regret.

Let $\tau_{\rm comp}$ denote the interaction stopping time at which all future queries are disabled. Suppose some instance has
\[
 \PP(\tau_{\rm comp}<\infty,\ |\mathfrak V(H_{\tau_{\rm comp}})|>1)>0.
\]
Fix such an instance $(\mathcal M_0,\mu_0)$. There are countably many finite structural transcripts and integer horizons, so some transcript $h$ with $|\mathfrak V(h)|>1$ and some integer $n$ make
\[
 E=\{\tau_{\rm comp}\text{ occurs by reward round }n,\ H_{\tau_{\rm comp}}=h\}
\]
have positive probability.

Choose compatible $\mathcal M_+,\mathcal M_-$ and an $r$-set $S$ that is a basis only in the first. Put $\lambda_i=3/4$ on $S$ and $1/4$ elsewhere. On the fixed structure $\mathcal M_0$, the finite-horizon likelihood ratio has at most $rn$ positive reward factors. Lemma~\ref{lem:aux-change} therefore shows that $E$ also has positive probability at means $\lambda$.

Couple all three structures using the same $\lambda$-reward streams and policy seed. Along a path in $E$, their answers agree with $h$. Induction over queries and reward rounds gives identical actions, observations, and completion decisions up to $\tau_{\rm comp}$. Universal feasibility lets us discard the null set on which any of these three runs plays an infeasible action. It follows that $E$ has the same positive probability $\epsilon_0$ under $\mathcal M_+$ and $\mathcal M_-$.

After $\tau_{\rm comp}$, actions continue to agree because no queries remain. Feasibility under $\mathcal M_-$ forbids $S$ on $E$, whereas every other basis in $\mathcal M_+$ loses at least $1/2$. Hence
\[
 R_{\mathcal M_+,\lambda}(T)\ge\tfrac12(T-n)\epsilon_0,
 \qquad T>n,
\]
contradicting sublinear regret. Observable finite completion must therefore have a singleton version space almost surely.

For each $S\in\binom{[d]}r$, consider $\mathcal B_S=\binom{[d]}r\setminus\{S\}$. To verify the basis-exchange axiom, take $A,B\in\mathcal B_S$ and $x\in A\setminus B$. If $|B\setminus A|=1$, the exchange returns $B$. Otherwise at least two replacement elements are available and at most one produces the excluded set $S$.

Every $(r-1)$-set has at least two rank-$r$ extensions, so deleting $S$ leaves all smaller sets independent. For $r\ge2$ the resulting matroid is loopless. Its independence oracle differs from that of $U_{r,d}$ only on $S$ \citep{jensen1982,huang2022}. Until $S$ is queried, both structures remain compatible with the transcript. Identifying $U_{r,d}$ therefore requires all $\binom dr$ rank-$r$ queries. Conversely, those queries determine all bases and hence the entire matroid.
\end{proof}
\begin{remark}
The proof uses that completion is observable. The event $E$ above has positive probability because the learner announces $\tau_{\rm comp}$. A learner that stops querying without announcing it gives no such event, and ECR-KL is of this kind.
\end{remark}

\section{\texorpdfstring{Proofs for distinct means (Theorem~\ref{thm:batch})}{Proofs for distinct means}}\label{app:batch}
When all means are distinct, each ordering phase ranks all arms at once. A later trigger can start another phase, and the number of phases has a geometric tail bound. Table~\ref{tab:theory-scope} places its query bound next to those of ECR-KL and the lower bound. The proof then follows the same three steps as for Theorem~\ref{thm:split}.

\begin{table}[ht]
\centering
\normalsize
\caption{Expected total number of independence queries. Balanced rank means $r,d-r=\Theta(d)$. ECR-KL allows ties, Full-Order ECR-KL requires distinct means, and both use $O(d)$ words. The lower bound already holds on instances with distinct means.}
\label{tab:theory-scope}
\renewcommand{\arraystretch}{1.6}
\setlength{\tabcolsep}{5pt}
\begin{tabular}{@{}lcc@{}}
\toprule
Method / regime
& Expected total queries
& Balanced-rank scaling \\
\midrule
ECR-KL (ties allowed)
& $\displaystyle \le
   \frac{4dL}{d+L+1}\,c_{d,r}$
& $O(d^2\log d)$ \\[3pt]

Full-Order ECR-KL (distinct means)
& $\displaystyle \le
   \frac{113}{49}\,c_{d,r}$
& $O(d\log d)$ \\[3pt]

Lower bound (distinct-means family)
& $\displaystyle \ge
   (d-r)\log_2 r$
& $\Omega(d\log d)$ \\
\bottomrule
\end{tabular}
\end{table}

Full-Order ECR-KL retains the cover, alternating scheduler, global KL
indices, and local trigger, with $\alpha=\eta=1/8$. After a trigger, it
collects fresh cover cycles. Let $x_{i,n}$ be the mean of arm $i$'s
$n$ designated observations and set
\[
 \rho^{\rm ord}_n=\sqrt{\frac{\log(4dn^2/\eta)}{2n}},\qquad
 J_{i,n}=[x_{i,n}-\rho^{\rm ord}_n,x_{i,n}+\rho^{\rm ord}_n].
\]
The phase ends at
\[
 N=\inf\{n\ge1:J_{i,n}\cap J_{j,n}=\varnothing\text{ for every }i\ne j\}.
\]
Here $N$ counts cover cycles, so one ordering phase takes $vN$ reward rounds after the trigger. The intervals are then sorted from high to low and a new certificate is built.
All observations remain in the global statistics, while the next episode starts with zero local counts.

\subsection{\texorpdfstring{Proof of Theorem~\ref{thm:batch}}{Proof of the distinct-means theorem} (Full-Order ECR-KL)}\label{app:proof-batch}
\begin{restated}{Theorem~\ref{thm:batch}}{Full-Order ECR-KL under distinct means}
On every instance with pairwise distinct arm means, Full-Order ECR-KL is uniformly efficient, satisfies \eqref{eq:regret-bound}, uses $O(d)$ words of memory, has $\E\tau_{\rm last}<\infty$, and obeys
\[
 \E Q_\infty\le\frac{113}{49}c_{d,r}.
\]
Consequently, at balanced rank, the minimax value of $\E Q_\infty$ on the distinct-means submodel, over the policies of Theorem~\ref{thm:information}, is $\Theta(d\log d)$.
\end{restated}
\begin{proof}[Proof of Theorem~\ref{thm:batch}]
The proof follows that of Theorem~\ref{thm:split}. The difference is in the build count: each ordering phase is followed by another with probability at most $p_{\rm next}=15/64$, so the number of builds has a geometric tail.

Let $\Phi$ count reached ordering phases and let $K=1+\Phi$ count builds. By Lemma~\ref{lem:ordering-phase}, proved after this proof, every reached phase terminates almost surely. A countable union handles all phases. At a phase start $\mathcal H$, let $p_{\rm err}(\mathcal H)\le\eta$ be the probability of returning an incorrect order. A correct returned order gives a correct certificate at the next build. Conditional on that build history, freshness and \eqref{eq:localfailure} bound the probability of a later trigger by
\[
 \sum_{\epage\ge1}\frac{\alpha}{2\epage^5}=\frac{\alpha\,\zeta(5)}{2}<\alpha,
\]
now with $\alpha=1/8$.

Conditioning on whether the returned order is correct therefore gives
\[
 \PP(\text{another ordering}\mid\mathcal H)
 \le p_{\rm err}(\mathcal H)+(1-p_{\rm err}(\mathcal H))\alpha
 \le p_{\rm next}:=15/64.
\]
Conditioning successively at the reached phase starts gives
\[ \PP(\Phi\ge j)\le p_{\rm next}^{\,j-1},\qquad
 \E\Phi\le\frac{1}{1-p_{\rm next}}=\frac{64}{49},\qquad
 \E K\le1+\frac{64}{49}=\frac{113}{49}.
\]
Including the initial build, $\E Q_\infty\le(113/49)c_{d,r}$. The build count $K$ also has every finite moment.

Let $\mathcal O_j$ be the event that phase $j$ is reached, $\mathcal H^{\rm ord}_j$ its starting history, and $vN_j$ its duration. For total ordering time $V$, the uniform conditional duration bound gives
\[
 \E V=v\sum_j\E[\one_{\mathcal O_j}\E(N_j\mid\mathcal H^{\rm ord}_j)]
 \le vC_{\mu,1}\E\Phi<\infty.
\]

For a correct episode, the local confidence calculation gives $\E \Upsilon\le\alpha\E K$, now with $\alpha=1/8$. Lemma~\ref{lem:escape} uses $\alpha$ only through $\Lambda$, so its detection estimate holds with this choice as well. At the last incorrect round,
\[
 s_T\le W_T+\Upsilon+V+1.
\]
Also,
\[
 \E\!\left(KH+\sum_{k\le K}H_k+Z+K\right)
 \le(\E K^2\,\E H^2)^{1/2}+C_\mu\E K+\E Z<\infty.
\]
Thus \eqref{eq:variant-transient} gives $\E W_\infty<\infty$. Since
\[
 \tau_{\rm last}\le W_\infty+\Upsilon+V,
\]
its expectation is finite. The final certificate must be correct: otherwise it would produce infinitely many incorrect learning rounds.

Distinct means imply a unique optimal basis. Let $B$ be optimal and $A\ne B$, and match $A\setminus B$ to $B\setminus A$ by Lemma~\ref{lem:aux-exchange}. Optimality of $B$ makes every summand below nonpositive, and distinct means make it nonzero, so
\[
 \mu(A)-\mu(B)
 =\sum_{i\in A\setminus B}(\mu_i-\mu_{\phi(i)})<0.
\] With $A_0^{\rm ord}=r\E(W_\infty+V+vK+Z)<\infty$, the exceptional-round decomposition and Lemma~\ref{lem:retained-count} give
\[
 R_\mu(T)\le A_0^{\rm ord}+
 \sum_{i\notin B^\star}\Delta_i
 \left\{\frac{f(T)}{I_i}+C_{\mu_i,m_i}(\sqrt{f(T)}+1)\right\}.
\]

This proves uniform efficiency on the distinct-means submodel. The alternatives in Lemma~\ref{lem:benchmark-lower} can also be chosen with distinct means, so the matching lower bound proves \eqref{eq:regret-bound}. Stored arrays and ordering workspace use $O(d)$ words. At balanced rank, $c_{d,r}=\Theta(d\log d)$, matching the query lower bound in Theorem~\ref{thm:information}.
\end{proof}

\subsection{Analysis of one ordering phase}\label{app:ordering-phase}
It remains to analyze one ordering phase. The phase stops only when all intervals are pairwise disjoint, so it returns the true order whenever every interval contains its mean.
\begin{auxlemma}[One ordering phase]\label{lem:ordering-phase}
Assume pairwise distinct arm means. Let $\mathcal H$ be the history at the start of an ordering phase, $N$ the
number of cover cycles until it stops, and $\delta=\min_{i\ne j}|\mu_i-\mu_j|>0$.
The phase returns the true order with conditional probability at least
$1-\eta$. For $n_0$ such that $\rho^{\rm ord}_n\le\delta/8$ whenever $n\ge n_0$,
\begin{equation}\label{eq:ordering-tail}
 \PP(N>n\mid\mathcal H)\le2de^{-n\delta^2/32},\qquad n\ge n_0.
\end{equation}
Consequently, $\E[N^s\mid\mathcal H]\le C_{\mu,s}<\infty$ for every
$s>0$, uniformly over reached histories.
\end{auxlemma}
\begin{proof}
We show that the returned order is correct with conditional probability at least $1-\eta$, and that the phase length has an exponential tail that does not depend on $\mathcal H$.

Conditional on $\mathcal H$, the cover is fixed and its designated observations are fixed subsequences of fresh independent Bernoulli streams. Define $x_{i,n}$ for all $n$ by continuing the same cover after the stopping rule, without changing any observations made before stopping. Hoeffding and a union bound give
\[
 \PP(\exists i,n:|x_{i,n}-\mu_i|>\rho^{\rm ord}_n\mid\mathcal H)
 \le\sum_{i,n}2e^{-2n(\rho^{\rm ord}_n)^2}
 =\frac\eta2\sum_{n\ge1}n^{-2}<\eta.
\]
On the complementary event, all intervals contain their means at every $n$. If they are pairwise disjoint at return, their order must be the true mean order.

We bound the duration without conditioning on that confidence event. Take $n\ge n_0$. Suppose $|x_{i,n}-\mu_i|\le\delta/8$ for every $i$. For $i\ne j$,
\[
 |x_{i,n}-x_{j,n}|\ge|\mu_i-\mu_j|-\frac\delta4\ge\frac{3\delta}4>\frac\delta4\ge2\rho^{\rm ord}_n,
\]
so $J_{i,n}\cap J_{j,n}=\varnothing$. The phase has therefore stopped by $n$. Thus
\[
 \{N>n\}\subseteq\bigcup_i\{|x_{i,n}-\mu_i|>\delta/8\}.
\]
Hoeffding gives \eqref{eq:ordering-tail}. Its right-hand side tends to zero, proving almost-sure termination. For $s>0$, the tail-sum identity yields
\[
 \E[N^s\mid\mathcal H]
 =\sum_{n\ge0}((n+1)^s-n^s)\PP(N>n\mid\mathcal H)<\infty.
\]
The first $n_0$ terms sum to at most $n_0^s$. The exponential tail bounds the rest uniformly over $\mathcal H$.
\end{proof}

\subsection{A known number of mean levels}\label{app:known-L}
 If the learner knows the number $L$ of distinct mean levels, the query and regret upper bounds of Theorem~\ref{thm:batch} hold with ties.

If $L$ is supplied, stop the ordering phase when the interval-overlap graph has at least $L$ components, rather than requiring pairwise-disjoint intervals. On the simultaneous confidence event, all arms with the same mean belong to one component. There can therefore be at most $L$ components. Since the stopping rule requires at least $L$, there are exactly $L$ components at stopping. Since no level is split, the $L$ components correspond one-to-one to the $L$ levels, and their disjoint hulls determine the order.

For $L>1$, let $\delta$ be the minimum gap between distinct levels and take $n\ge n_0$ with $\rho^{\rm ord}_n\le\delta/8$. On $\max_i|x_{i,n}-\mu_i|\le\delta/8$, intervals from different levels are disjoint, so the graph has at least $L$ components, even if intervals within a level have split. Hence
\[
 \{N>n\}\subseteq\{\max_i|x_{i,n}-\mu_i|>\delta/8\},\qquad
 \PP(N>n\mid\mathcal H)\le2de^{-n\delta^2/32}.
\]
The simultaneous confidence event ensures the returned level order is correct, and any priority within a level is valid. Thus the next-phase probability is still at most $15/64$, and the preceding build-count and duration bounds apply.

For $L=1$, every certificate is correct and every basis has the same reward. Keep the initial certificate and ignore repair triggers: no ordering samples or later queries are needed, and regret is zero. Thus the regret upper bound and finite expected stabilization hold with known $L$. Supplying $L$ changes the information model, so we do not claim a matching regret lower bound for this stronger model.

\section{Variants of ECR-KL and their guarantees}\label{app:variants}
We designed the core policy for a clean analysis, which makes its repairs long. The variants below shorten repairs or save queries while keeping some or all of the guarantees of Theorem~\ref{thm:split}. Each result states which parts it preserves, and Table~\ref{tab:variant-summary} collects them. The experiments in Section~\ref{sec:experiments} use several of these variants.

\begin{table}[ht]
\centering\small
\caption{Variants of ECR-KL used in the experiments and the guarantees that each one keeps.}\label{tab:variant-summary}
\begin{tabular}{@{}>{\raggedright\arraybackslash}p{.2\linewidth}>{\raggedright\arraybackslash}p{.36\linewidth}>{\raggedright\arraybackslash}p{.38\linewidth}@{}}
\toprule
Variant & Change & Guarantee kept \\
\midrule
Serial actions, representative quotas & At most one exchange per round, or per-group quotas for the representatives & Theorem~\ref{thm:split} (Appendix~\ref{app:sampling}), and Theorem~\ref{thm:batch} with Full-Order repair \\[3pt]
Targeted and packed repair & Arm-specific sample counts, or simultaneous sampling across groups & Theorem~\ref{thm:split}, including its query bound (Appendix~\ref{app:sampling}) \\[3pt]
Finite prefix & $h_0$ reward rounds and at most $Q_0$ queries before learning & Query bound plus $Q_0$, and the regret bound with another constant (Proposition~\ref{prop:warm}) \\[3pt]
Direct rebuilds, refreshes & Credited builds after triggers, or rebuilds at fixed times & Query bound plus $m_{\rm cr}c_{d,r}$, and a prefix budget up to the last refresh (Proposition~\ref{prop:direct}) \\[3pt]
Structure recognition & Capacity-one test, or identification of components with at most $s$ elements & No further queries after success, and $O_s(d\log d)$ queries for fixed $s$ (Propositions~\ref{prop:recognize-partition}--\ref{prop:components}) \\
\bottomrule
\end{tabular}
\end{table}

\subsection{Sampling and action rules}\label{app:sampling}
The following changes to learning and repair preserve Theorem~\ref{thm:split}, including its query bound. Each repair schedule below can be paired with serial actions, whole-basis alternation, or the representative quotas below, with a possibly different finite regret remainder. Write $q=d-r$ and $v=q+1$.

\paragraph{Serial actions.}\label{app:serial}
On an optimistic round, let
\[
 i_t=\min\arg\max_{i\notin B}\{U_i(t)-U_{j_\sigma(i)}(t)\},\qquad
 A_t=\begin{cases}
 B-j_\sigma(i_t)+i_t,&U_{i_t}(t)>U_{j_\sigma(i_t)}(t),\\
 B,&\text{otherwise}.
 \end{cases}
\]
The serial rule makes at most one exchange and keeps $B$ when the largest index gain is zero or negative. The initial cover and forced-basis rounds are unchanged.

\emph{Detection.} In the ordered-chain case of Lemma~\ref{lem:escape}, the improving arm $a$ satisfies
\[
 U_{i_t}(t)-U_{j(i_t)}(t)
 \ge U_a(t)-U_{j(a)}(t)\ge15\gamma/16>\gamma/2
\]
on each late optimistic round outside $\mathcal U_t$. Hence $i_t\in A_t\setminus B$ satisfies \eqref{eq:detection-charge}. Each charge increases its count, and \eqref{eq:nonimproving-charge-budget} bounds the nonimproving charges. The basis quota \eqref{eq:basis-observation-quota} is unchanged, so both cases of the detection lemma hold.

\emph{Guarantees.} When the certificate is correct, a nontrivial exchange has loss $\Delta_{i_t}$ and, outside $\mathcal U_t$, satisfies $U_{i_t}(t)>U_{j(i_t)}(t)\ge m_{i_t}$. The loss identity \eqref{eq:correct-round-loss} holds for the selected action, and the selected suboptimal arm satisfies \eqref{eq:correct-round-index} outside the underestimation event. The local error and refinement bounds do not depend on the number of simultaneous exchanges. Lemmas~\ref{lem:build-count}, \ref{lem:finite-transient}, and \ref{lem:retained-count} therefore give the asserted guarantees. With Full-Order repair, the build and ordering-time bounds in Appendix~\ref{app:batch} instead give Theorem~\ref{thm:batch}. The experiments call these policies Serial ECR-KL and Serial Full-Order.

\paragraph{Representative quotas.}\label{app:representative-quota}
For parallel actions, whole-basis alternation can be replaced by a separate quota in each group. Let $N_k^{\rm rep}(u)$ count selections of $b_k$ in the first $u$ post-cover learning rounds, with $N_k^{\rm rep}(0)=0$, and put $q_{\rm rep}(u)=\lceil u/2\rceil$. On round $u+1$, select $b_k$ if $N_k^{\rm rep}(u)<q_{\rm rep}(u+1)$. Otherwise select a maximum-index member of $G_k$. Reset the counters at each build.

\emph{Counts.} Induction gives $N_k^{\rm rep}(u)\ge q_{\rm rep}(u)$. A forced selection therefore requires $q_{\rm rep}(u+1)>q_{\rm rep}(u)$ and can occur only on an odd post-cover round. If $M_k(u,w)$ is the number of maximization rounds for group $k$ in $(u,w]$, then
\begin{equation}\label{eq:quota-maximization}
 M_k(u,w)\ge (w-u)-[q_{\rm rep}(w)-q_{\rm rep}(u)]\ge\frac{w-u}{2}-1.
\end{equation}
For episode age $\epage\ge8(v+3)$, put $u_0=\lfloor\epage/2\rfloor-v$. Before its second half, every representative has at least $1+q_{\rm rep}(u_0)\ge\epage/8$ observations, and in that half each group has at least
\[
 M_k(u_0,\epage-v)\ge\frac{\lceil\epage/2\rceil}{2}-1\ge\epage/8
\]
maximization rounds.

\emph{Detection.} Under \eqref{eq:escape-basis-thresholds}, the basis-index bounds of Lemma~\ref{lem:escape} follow. In the group containing its improving arm $a$, each maximizer outside $\mathcal U_t$ has gain at least $15\gamma/16$ and is observed. Charging these selections gives \eqref{eq:detection-charge} and the budget $\beta_q$ in \eqref{eq:nonimproving-charge-budget}. If $\epage\ge16[Z_k(\epage)+\beta_q+1]$, then
\[
 \#\{\text{improving charges}\}\ge\epage/8-Z_k(\epage)-\beta_q\ge\epage/16.
\]
Some improving arm therefore has at least $\epage/(16q)$ local observations. Under the additional thresholds $\epage\ge32qH_k$ and $\epage\ge512q\Lambda(\epage)/\gamma^2$, \eqref{eq:escape-local-accuracy} forces a trigger. Inverted basis edges use only the representative counts. Thus both cases of Lemma~\ref{lem:escape} apply to the quota rule.

\emph{Regret.} Every action is a group transversal, so \eqref{eq:correct-round-loss} holds whenever the certificate is correct. On such post-cover rounds outside $\mathcal U_t$, each selected $i\in E_+$ is an unforced group maximizer and satisfies $U_i(t)\ge U_{j(i)}(t)\ge m_i$. Forced representatives have zero loss. The retained-count bound therefore applies, with the cover and underestimation rounds included in the finite-mean exceptional set. If the initial cover has length $h_\sigma\le v$, replace $v$ by $h_\sigma$ in $u_0$. Both observation and maximization lower bounds can only increase.

\paragraph{Targeted repair.}\label{app:targeted}
At a trigger $(a,b)$ with scale $g$, put $w=g/(4d)$ and
\[
 m_0=\left\lceil\frac{\log(4d/\eta)}{2w^2}\right\rceil.
\]
It equals the uniform batch size at error level $\eta/2$, which is larger than the core batch in \eqref{eq:batch}. All phase comparisons below use this same $m_0$. Let $\mathcal H$ be the candidate-start history and $\widetilde\mu_i$ any finite, $\mathcal H$-measurable estimates. For the closed interval $J$ between $\widetilde\mu_a$ and $\widetilde\mu_b$, define
\[
 w_i=\max\{w,\operatorname{dist}(\widetilde\mu_i,J)/4\},\qquad
 h_i=\left\lceil\frac{\log(4d/\eta)}{2w_i^2}\right\rceil\le m_0.
\]
The candidate plays $B-j(i)+i$ exactly $h_i$ times for each outside arm, in label order, followed by $m_B$ plays of $B$, where
\[
 c_j=\sum_{i\notin B}h_i\one\{j\ne j(i)\},\qquad
 m_B=\max_{j\in B}(h_j-c_j)_+\le m_0.
\]
The resulting fresh counts are exactly $h_i$ for $i\notin B$ and $c_j+m_B\ge h_j$ for $j\in B$. The first $h_i$ observations of each arm form $x_i$ and its interval $[x_i-w_i,x_i+w_i]$. All observations also enter the global statistics. The episode-local counts $n_i$ are not updated during repair.

\emph{Refinement rule.} The parent partition is the current partition when $a,b$ share a block, and $([d])$ otherwise. Within each parent, the candidate consists of the interval-overlap components. It is accepted exactly when it separates $a,b$. On rejection, a fresh uniform batch of $m_0$ cover cycles replaces the candidate, using radius $w$ and the same parents. This fallback is accepted regardless of separation. In either case the component hulls are ordered from high to low, the parent order is retained, and the old priority is preserved within each component. At most two finite batches are taken, including at a false trigger involving equal means.

\emph{Error probability.} Let $F$ be the fallback indicator and $\mathcal E_c,\mathcal E_f$ the respective confidence failures, with $\mathcal E_f=\varnothing$ when $F=0$. Lemma~\ref{lem:fresh-tail} and Hoeffding give
\[
 \PP(\mathcal E_c\mid\mathcal H)
 \le\sum_i2e^{-2h_iw_i^2}\le\eta/2,\qquad
 \PP(\mathcal E_f\mid\mathcal H)
 \le(\eta/2)\PP(F=1\mid\mathcal H).
\]
The second inequality conditions first on the reached fallback history. Hence $\PP(\mathcal E_c\cup\mathcal E_f\mid\mathcal H)\le\eta$, without an accuracy assumption on $\widetilde\mu$.

\emph{Progress.} On the confidence event, equal means within a parent lie in intersecting intervals, and disjoint component hulls order the means. A good trigger has $\mu_a-\mu_b>g$ by \eqref{eq:truegap}. An accepted candidate separates this pair by definition. If the fallback did not separate it, an overlap path would give
\[
 \mu_a-\mu_b\le |x_a-x_b|+2w\le2wd=g/2,
\]
a contradiction. Thus Lemma~\ref{lem:progress} applies, with conditional bad-refinement probability at most $\alpha+\eta$.

\emph{Cost of one phase.} For a phase starting from a fixed history, write $n_A^c$ for candidate play counts and $\Delta(A)=\mu^\star-\mu(A)\ge0$. Since $n_A^c\le m_0$ for every $A\in\mathcal C_\sigma$,
\[
 \Psi_c=\sum_A n_A^c\le vm_0=\Psi_u,\qquad
 \mathcal R_c=\sum_A n_A^c\Delta(A)
 \le m_0\sum_A\Delta(A)=\mathcal R_u.
\]
A fallback adds one uniform batch, so
\begin{equation}\label{eq:targeted-cost}
 \Psi_{\rm target}\le(1+F)\Psi_u\le2\Psi_u,\qquad
 \mathcal R_{\rm target}\le(1+F)\mathcal R_u\le2\mathcal R_u.
\end{equation}
These inequalities compare two refinement phases started from the same history, in which the stored basis need not be optimal. Subsequent histories can differ, so the comparison does not order the cumulative regret of the two policies.

\emph{Guarantees.} The trigger inequality $g^2>2\Lambda(D_k)/D_k$ also yields
\begin{equation}\label{eq:targeted-duration}
 D^{\rm rep,target}_k\le\kappa_d^{\rm target}D_k,\qquad
 \kappa_d^{\rm target}
 =2v\left(1+\frac{4d^2\log(4d/\eta)}{\log(4d/\alpha)}\right).
\end{equation}
The error and progress bounds above let us apply Lemma~\ref{lem:build-count}, so $\E K\le4dL/(d+L+1)$ and \eqref{eq:build-tail} still bounds the tail of $K$. The duration bound \eqref{eq:targeted-duration} then controls the total time spent in repair. The local test gives $\E \Upsilon\le\alpha\E K$. Also,
\[
 \Psi_T\le\kappa_d^{\rm target}(W_T+\Upsilon),\qquad
 s_T\le(1+\kappa_d^{\rm target})(W_T+\Upsilon)+1.
\]
By \eqref{eq:variant-transient}, $\E(W_\infty+\Psi_\infty)<\infty$, and $\tau_{\rm last}\le W_\infty+\Upsilon+\Psi_\infty$ has finite expectation. After also excluding initial covers and index-underestimation rounds, \eqref{eq:correct-round-loss}--\eqref{eq:correct-round-index} hold on every remaining round. The expected number of excluded rounds is at most $\E(W_\infty+\Psi_\infty+vK+Z)<\infty$, so Lemma~\ref{lem:retained-count} gives the regret bound with all repair observations retained.

\paragraph{Packed sampling.}\label{app:packing}
Fix the groups $G_1,\ldots,G_r$ and integer demands $h_i\ge1$ chosen at the sampling start. Set
\[
 H_\times=\max_{k\le r}\sum_{i\in G_k}h_i.
\]
Within each group, select the outside elements consecutively in label order, $h_i$ times each, and select the group's representative in all remaining slots. Combining the group schedules gives $H_\times$ simultaneous actions. Every outside element is observed exactly $h_i$ times, while $b_k$ is observed
$H_\times-\sum_{i\in G_k\setminus\{b_k\}}h_i\ge h_{b_k}$ times. Designate the first $h_i$ observations of each arm and retain all observations globally.

\begin{proposition}[Packed sampling]\label{prop:packing}
The packed schedule is feasible and uses the minimum number of rounds among group-transversal schedules that meet all lower bounds $h_i$. Let a serial schedule start from the same history, meet all prescribed counts, take exactly $h_i$ observations of each outside arm, and otherwise play the stored basis. If the serial duration is $H_{\rm ser}$, then
\[
 H_\times\le H_{\rm ser},\qquad
 R_{\rm ser}-R_\times
 =(H_{\rm ser}-H_\times)[\mu^\star-\mu(B)]\ge0.
\]
Here $R_{\rm ser},R_\times$ are the cumulative pseudo-regrets of these two phases, not expected regrets of complete policies.
\end{proposition}
\begin{proof}
A transversal observes one member of each group per round, so its duration is at least $\sum_{i\in G_k}h_i$ for every $k$. The construction attains their maximum and is feasible by Lemma~\ref{lem:regular}. For either schedule of length $H$, summing the replacement losses gives
\[
 R=H[\mu^\star-\mu(B)]+\sum_{i\notin B}h_i(\mu_{j(i)}-\mu_i).
\]
The second term cancels on subtraction. The sign follows from $H_{\rm ser}\ge H_\times$ and $\mu^\star\ge\mu(B)$, including when some exchanges have positive gain.
\end{proof}

\emph{Packed covers.} For a uniform cover, list each group with its representative first, align corresponding positions, and fill missing positions with the representative. This uses $h_\sigma=\max_k|G_k|\le v$ rounds. Designate the first-slot representative observations and each outside arm's unique observation. A uniform repair then takes $\nrep h_\sigma$ rather than $\nrep v$ rounds. For $d=32,r=16$ and groups of size two, this reduces the duration from $17\nrep$ to $2\nrep$ rounds. If $B$ is optimal, however, the phase regrets are equal by Proposition~\ref{prop:packing}.

\emph{Guarantees.} Packed targeted repair uses the demands and radii above and, on rejection, a fresh packed uniform fallback. Both schedules are fixed at their respective starts, so the two conditional error bounds still sum to at most $\eta$. The interval rule is unchanged. Proposition~\ref{prop:packing} bounds the duration of each reached batch. Thus
\[
 D^{\rm rep,packed}_k\le
 \begin{cases}
 v\nrep,&\text{uniform repair},\\
 2vm_0,&\text{targeted repair},
 \end{cases}
 \quad\le\kappa D_k,
 \qquad \kappa\in\{\kappa_d,\kappa_d^{\rm target}\}.
\]
After a packed cover, every arm has at least one local observation. Its length $h_\sigma\le v$ can only increase the post-cover opportunities available by a fixed episode age. The count bounds in Lemma~\ref{lem:escape} therefore hold for each of the learning rules above. Together with $\Psi_T\le\kappa(W_T+\Upsilon)$, they give \eqref{eq:variant-transient} and finite expected last-build time. On correct post-cover learning rounds outside $\mathcal U_t$, the loss and index inequalities give the same regret bound. The expected number of excluded rounds is again at most $\E(W_\infty+\Psi_\infty+vK+Z)$.

\subsection{Build reuse, warm starts, and direct rebuilds}\label{app:rebuilds}
Three variants change when and how the learner rebuilds: reusing a build, starting from a finite prefix, and rebuilding directly after a trigger.

\paragraph{Build reuse.}\label{app:build-reuse}
Let $a_k=\arg\min_{i\in G_k}\operatorname{pos}_\pi(i)$ be the first member of $G_k$ in a new priority $\pi$. If $\operatorname{pos}_\pi(a_1)<\cdots<\operatorname{pos}_\pi(a_r)$, the build returns
\begin{equation}\label{eq:reused-build}
 B'=(a_1,\ldots,a_r),\qquad
 j'(i)=a_k\quad(i\in G_k\setminus\{a_k\}).
\end{equation}
A sufficient condition for reuse is that the groups first appear in the order $G_1,\ldots,G_r$ under the new priority. Indeed, for $F_k=\cl(\{b_1,\ldots,b_k\})$, the transversal induction in Appendix~\ref{app:structure} gives
\[
 \cl(\{a_1,\ldots,a_k\})=F_k,\qquad
 a_k\in F_k\setminus F_{k-1}.
\]
Greedy therefore accepts $a_k$ at the first occurrence of $G_k$ and rejects subsequent members of represented groups. Every $i\in G_k\setminus\{a_k\}$ first enters a prefix closure at $F_k$, so its binary-search partner is $a_k$. Two scans recover \eqref{eq:reused-build} in $O(d)$ time and words, without queries.

This sufficient reuse test need not detect every query-free build. A successful reuse still resets local statistics and counts as a logical build. It also spends a direct-rebuild credit when applicable. Thus the logical-build bounds remain valid. Avoided requests can change later eviction-cache contents, so external-call savings are measured separately.

\paragraph{Greedy with a structural cache.}
The exact greedy baseline stores the partition reduction from its latest queried build. In a new decreasing-index order, it accepts a group's first occurrence. A subsequent member of $G_k$ is rejected without a query only when all groups $G_1,\ldots,G_k$ have appeared. The scan stops at $r$ acceptances, and a failed rejection test falls back to a full queried greedy build. Capacity-one recognition is attempted only once. If it succeeds, every repeated-group element can be rejected regardless of group order.

Every set of accepted first occurrences extends to a transversal in $\B_\sigma$ and is therefore independent. When a repeated element $i\in G_k$ passes the rejection test, the accepted set $A$ contains representatives $a_1,\ldots,a_k$, so
\[
 i\in G_k\subseteq F_k
 =\cl(\{a_1,\ldots,a_k\})\subseteq\cl(A).
\]
Thus $A+i$ is dependent. Both query-free decisions agree with greedy, and any failed verification falls back to the full build.

\paragraph{Warm starts.}\label{app:warm}
\begin{proposition}[Initialization with a finite prefix]\label{prop:warm}
Fix deterministic $h_0,Q_0\in\mathbb N$. Let a universally feasible
prefix policy take $h_0$ reward rounds and at most $Q_0$ independence queries,
and then start ECR-KL with a priority measurable with respect to the prefix history, one unresolved
block, and all prefix reward counts and sums retained. The resulting policy satisfies
\[
 \E Q_\infty\le Q_0+\frac{4dL}{d+L+1}c_{d,r}.
\]
It also has $\E\tau_{\rm last}<\infty$, is uniformly efficient, and
satisfies \eqref{eq:regret-bound} at every mean vector, with a possibly
different finite constant $A_\mu$.
\end{proposition}
\begin{proof}
We rerun the three parts of the proof of Theorem~\ref{thm:split} after the prefix.

The reward clock continues at $t=h_0+1$. Let $\mathcal H_0$ be the history after the first post-prefix build, and let $K$ count that build and its successors. Freshness and the one-block initialization give, by Lemma~\ref{lem:build-count},
\[
 \E[K\mid\mathcal H_0]\le\frac{4dL}{d+L+1},\qquad
 Q_\infty\le Q_0+c_{d,r}K,
\]
with a uniform conditional exponential tail for $K$.

For nonconstant means, define $H$ from the full reward streams, including the prefix. Its unconditional tail is \eqref{eq:burntail}, even though prefix estimates may be biased. Consequently,
\[
 \E(KH)\le(\E K^2\,\E H^2)^{1/2}<\infty,\qquad
 \E\sum_{k\le K}H_k\le C_\mu\E K<\infty.
\]

The global underestimation count satisfies $\E Z<\infty$, so the remainder in \eqref{eq:escape-sum} is integrable. Correct episodes still satisfy $\E \Upsilon\le\alpha\E K$, and
\[
 s_T\le h_0+(1+\kappa_d)(W_T+\Upsilon)+1.
\]
Equations~\eqref{eq:variant-clock}--\eqref{eq:variant-transient} and \eqref{eq:correct-time} give $\E(W_\infty+\Psi_\infty)<\infty$. For constant means, the same conclusion follows from $W_\infty=0$ and $\Psi_\infty\le\kappa_dY$. Thus
\[
 \E\tau_{\rm last}\le h_0+\E(W_\infty+\Upsilon+\Psi_\infty)<\infty.
\]

The prefix, incorrect episodes, repairs, covers, and index-underestimation rounds cost at most $r[h_0+\E(W_\infty+\Psi_\infty+vK+Z)]<\infty$ in expected regret. On all other rounds, \eqref{eq:correct-round-loss}--\eqref{eq:correct-round-index} hold, and the retained-count bound includes the prefix observations. This proves the regret bound and uniform efficiency. For targeted repair, $\kappa_d$ is replaced by $\kappa_d^{\rm target}$ in the same inequalities.
\end{proof}
The experimental prefixes and their charged query costs are specified in Appendix~\ref{app:exp-adaptive}.

\paragraph{Direct rebuilds.}\label{app:practical}
Fix a budget of $m_{\rm cr}\ge0$ credits. While a credit remains, a local trigger replaces the repair batch by an empirical-mean-order build: sort the global means, reset the partition to one block, and spend one credit. The build or its exact reuse test certifies feasibility, without an accuracy assumption on the ordering. After the credits are exhausted, the learner returns to ordinary refinement.

A global test can also spend a credit. With counts after round $t$, define
\[
 \mathcal L_i(u;t)=u^{S_i(t)}(1-u)^{N_i(t)-S_i(t)},\qquad
 \mathcal L_i^{\rm mix}(t)=
 \frac{\mathrm B(S_i(t)+1/2,N_i(t)-S_i(t)+1/2)}{\mathrm B(1/2,1/2)},
\]
where $\mathrm B$ is the beta function and $0^0=1$. An edge $(a,b)$ with positive counts rejects when
\begin{equation}\label{eq:global-warning}
 E_{ab}(t)=\frac{\mathcal L_a^{\rm mix}(t)\mathcal L_b^{\rm mix}(t)}
 {\sup_{0\le u\le v\le1}\mathcal L_a(u;t)\mathcal L_b(v;t)}
 >8d(d-1)(t+1)^3.
\end{equation}
For $\bar\mu_a\le\bar\mu_b$, the constrained maximum is the unconstrained one and $E_{ab}(t)\le1$. Otherwise, concavity places the maximum at
$u=v=(S_a(t)+S_b(t))/(N_a(t)+N_b(t))$.
After the cover and each learning round, global edges are scanned in certificate order before the local test. On the first rejection, the learner spends one credit and rebuilds before the next action. With no credit, the global test is disabled. This beta-mixture construction is standard in sequential inference \citep{howard2020,howard2021}.

\begin{proposition}[Direct rebuilds with global tests]\label{prop:direct}
Fix $m_{\rm cr}\in\mathbb N$. Run ECR-KL with $m_{\rm cr}$ direct-rebuild credits and the global test \eqref{eq:global-warning}, with the parallel or serial action rule and with uniform or targeted refinement. The resulting policy is uniformly efficient, satisfies \eqref{eq:regret-bound}, has $\E\tau_{\rm last}<\infty$, and obeys
\[
 \E Q_\infty\le\left(m_{\rm cr}+\frac{4dL}{d+L+1}\right)c_{d,r}.
\]
If it is started after a prefix as in Proposition~\ref{prop:warm}, the same conclusions hold with $Q_0$ added to the query bound and a possibly different constant $A_\mu$.
\end{proposition}
\begin{proof}
Each credit can add one build, and after the credits run out the argument of Lemma~\ref{lem:build-count} applies. False global rejections have summable probability, so they add only finite expected duration, and the stabilization and regret steps of Theorem~\ref{thm:split} carry over.

For $\mu_a\le\mu_b$, the true parameters are feasible in the denominator of \eqref{eq:global-warning}. Hence
\[
 E_{ab}(t)\le W_{ab}(t):=
 \frac{\mathcal L_a^{\rm mix}(t)\mathcal L_b^{\rm mix}(t)}
 {\mathcal L_a(\mu_a;t)\mathcal L_b(\mu_b;t)}.
\]
For fixed $u,v\in(0,1)$, define
\[
 L_t^{u,v}=\frac{\mathcal L_a(u;t)\mathcal L_b(v;t)}
 {\mathcal L_a(\mu_a;t)\mathcal L_b(\mu_b;t)}.
\]

Conditional on the action-selection history $\mathcal H_t$, each observed reward contributes a likelihood-ratio factor of expectation one. The two factors are independent when both arms are selected, so
$\E[L_t^{u,v}\mid\mathcal H_t]=L_{t-1}^{u,v}$ and $\E L_t^{u,v}=1$.
For the beta$(1/2,1/2)$ law $\pi$, Tonelli gives
\[
 W_{ab}(t)=\iint L_t^{u,v}\,\pi(du)\pi(dv),\qquad
 \E W_{ab}(t)=\iint1\,\pi(du)\pi(dv)=1.
\]

Let $F_t$ be the event of any false global rejection at $t$. Markov's inequality and a union bound over all true ordered-pair nulls give
\begin{equation}\label{eq:false-global}
 \PP(F_t)\le\frac1{8(t+1)^3},\qquad
 \E\sum_{t\ge1}t\one_{F_t}
 \le\frac18\sum_{t\ge1}\frac{t}{(t+1)^3}
 =\frac{\zeta(2)-\zeta(3)}8<\infty.
\end{equation}
This union includes the adaptively selected certificate edges.

Every trigger spends a credit before any ordinary refinement occurs. On the event $\mathcal C$ that all credits are used, let $K'$ count the final credited build and its successors, and let $\mathcal H_c$ be that build's history. Its partition is one block, so on $\mathcal C$,
\[
 \E[K'\mid\mathcal H_c]\le\frac{4dL}{d+L+1},
\]
and the conditional tail satisfies \eqref{eq:build-tail}.

If credits are never exhausted, set $K'=0$. Then $K\le m_{\rm cr}$. For $m_{\rm cr}=0$, set $K'=K$. In all cases,
\[
 K\le m_{\rm cr}+K',\qquad
 \E K\le m_{\rm cr}+\frac{4dL}{d+L+1},\qquad
 \E K^s<\infty\quad(s>0).
\]
This proves the query bound.

Let $\Upsilon_{\rm loc}$ and $\Upsilon_{\rm glob}$ sum the durations of correct episodes ending at local and global triggers. Ending locally at age $\epage$ requires the local confidence failure at that age. A correct episode ending globally at round $t$ has duration at most $t$ and implies $F_t$. Therefore
\[
 \E \Upsilon_{\rm loc}\le\alpha\E K,\qquad
 \Upsilon_{\rm glob}\le\sum_{t\ge1}t\one_{F_t},\qquad
 \E \Upsilon<\infty,\quad \Upsilon:=\Upsilon_{\rm loc}+\Upsilon_{\rm glob}.
\]

A global trigger only truncates the learning trajectory. Applying Lemma~\ref{lem:escape} before its terminal round and adding that round gives \eqref{eq:escape-sum}. Its remainder is integrable by the moments of $K$, \eqref{eq:burntail}, freshness, and $\E Z<\infty$. Direct builds take no reward rounds. Other repairs satisfy
\[
 \Psi_T\le\kappa(W_T+\Upsilon),\qquad
 s_T\le(1+\kappa)(W_T+\Upsilon)+1,
 \qquad \kappa\in\{\kappa_d,\kappa_d^{\rm target}\}.
\]

Equations~\eqref{eq:variant-clock}--\eqref{eq:variant-transient} imply $\E(W_\infty+\Psi_\infty)<\infty$ for nonconstant means. For constant means, $W_\infty=0$ and $\Psi_\infty\le\kappa \Upsilon$. In either case $\E\tau_{\rm last}\le\E(W_\infty+\Upsilon+\Psi_\infty)<\infty$.

A prefix adds $h_0$ to the elapsed-time bound, $Q_0$ to queries, and at most $rh_0$ to regret. Correct post-cover learning rounds outside $\mathcal U_t$ satisfy \eqref{eq:correct-round-loss}--\eqref{eq:correct-round-index}. The other rounds have finite expected count, bounded by $h_0+\E(W_\infty+\Psi_\infty+vK+Z)$, so Lemma~\ref{lem:retained-count} gives the regret bound. A finite credit count alone does not bound the last-build time, so we use the time-weighted estimate \eqref{eq:false-global} for it.
\end{proof}

\paragraph{Scheduled rebuilds.} A fixed finite list of deterministic refresh times is also allowed. Each refresh retains global observations, discards any unfinished refinement decision, resets to one block, and builds without spending an adaptive credit. Let $h_*$ be the final refresh time and $m_{\rm ref}$ the number of scheduled refreshes. Through $h_*$, ordinary builds are at most $h_*$, because each follows a new reward round. Scheduled and credited builds are at most $m_{\rm ref}+m_{\rm cr}$. Including one initial build gives the deterministic prefix budget
\[
 Q_{\rm prefix}\le(h_*+m_{\rm ref}+m_{\rm cr}+1)c_{d,r}.
\]
A separate initialization adds its own query budget. Proposition~\ref{prop:direct} then applies after $h_*$ with at most $m_{\rm cr}$ remaining credits. A branch that already knows the full structure may skip refreshes. Appendix~\ref{app:exp-refresh} specifies the experimental schedule.

\subsection{Structure recognition}\label{app:recognition}
The stored groups always certify a partition reduction. The following tests determine when additional queries identify the entire matroid.

\begin{proposition}[Capacity-one partitions]\label{prop:recognize-partition}
After an ordinary build, query $\{i,j_\sigma(i)\}$ for every $i\notin B$. All pairs are dependent if and only if the unknown matroid is the capacity-one partition matroid with groups $G_1,\ldots,G_r$. The test, including the build, uses at most $c_{d,r}+d-r$ queries and $O(d)$ words.
\end{proposition}
\begin{proof}
In a loopless matroid, a dependent pair consists of parallel elements. On success, every element of $G_k\setminus\{b_k\}$ is parallel to $b_k$, so an independent set takes at most one element per group. Conversely, every such set extends to a transversal, which is a basis by Lemma~\ref{lem:regular}. Thus
\[
 \mathcal I=\{A\subseteq E:|A\cap G_k|\le1\text{ for all }k\}.
\]

In a capacity-one partition matroid, the only feasible removal for an outside arm is its group's representative. All queried pairs are therefore dependent. The test uses $d-r$ calls after a build of cost at most $c_{d,r}$, and stores only the groups and a temporary pair.
\end{proof}
After success, a finite group cover followed by a maximum-KL-index choice in each group requires no further queries. On $\mathcal U_t^c$, each selected suboptimal $i$ satisfies $U_i(t)\ge\max_{j\in G(i)}\mu_j=m_i$, where $G(i)$ is the group of $i$, and the action loss is $\sum_{i\in A_t\cap E_+}\Delta_i$. Lemmas~\ref{lem:retained-count} and~\ref{lem:undercoverage} give \eqref{eq:regret-bound}, including at ties, with the fixed-structure lower bound of Lemma~\ref{lem:benchmark-lower}. This is the scalar KL-UCB argument in each group \citep{garivier2011}.

A matroid component is an equivalence class generated by elements on a common circuit. A coloop lies on no circuit, so it forms a singleton component. For a basis $B$, the graph joining each $i\notin B$ to every member of $\Gamma_B(i)$ has these components \citep[Lemma~8]{huang2023connectedness}. Identifying the restrictions also requires their bases.

\begin{proposition}[Bounded-size components]\label{prop:components}
Fix $2\le s\le d$. There is a deterministic oracle procedure that either returns the matroid as a direct sum of restrictions with at most $s$ elements each, or reports failure. It reports failure if and only if some component has more than $s$ elements. On every input, its number of queries satisfies
\begin{equation}\label{eq:component-cost}
 Q_{\rm id}(s)\le c_{d,r}+(d-r)(s-1)(1+\lceil\log_2r\rceil)+\frac{d2^s}{s}.
\end{equation}
For fixed $s$, its storage is $O_s(d)$ words and its query count is $O_s(d\log d)$. It uses neither rewards nor a supplied component partition.
\end{proposition}
\begin{proof}
The procedure completes each partner list to the whole fundamental circuit, using one query to test completeness and binary search to find each missing partner. The completed lists reveal the components, and the procedure then identifies each small component by querying all of its candidate bases.

The procedure starts with an ordinary build and the lists $\widehat\Gamma_i=\{j_\sigma(i)\}$ for $i\notin B$. For $\widehat\Gamma_i\subseteq \Gamma_B(i)$, uniqueness of the fundamental circuit gives
\[
 \widehat\Gamma_i+i\notin\mathcal I\quad\Longleftrightarrow\quad \widehat\Gamma_i=\Gamma_B(i).
\]
Thus one query tests whether the partner list is complete. If $\widehat\Gamma_i+i$ is independent and $|\widehat\Gamma_i|=s-1$, the full circuit has more than $s$ elements and the procedure returns failure.

Otherwise, if the last discovered partner is $b_h$, all undiscovered partners precede it. For $0\le k\le h-1$,
\[
 (\widehat\Gamma_i\cup B_{\le k})+i\notin\mathcal I
 \quad\Longleftrightarrow\quad \Gamma_B(i)\setminus \widehat\Gamma_i\subseteq B_{\le k}.
\]
The endpoint answers are known, so binary search finds the last undiscovered partner in at most $\lceil\log_2r\rceil$ calls. The procedure adds this partner to $\widehat\Gamma_i$ and repeats the completeness test. Each outside arm requires at most $s-1$ completeness tests and $s-2$ additional searches. A disjoint-set structure joins each discovered pair $(i,j)$. A joined set exceeding $s$ also certifies failure, since its elements lie in one true component.

If all lists are complete, let $C$ range over the resulting graph components and put $B_C=B\cap C$. Every outside $i\in C$ lies in $\cl(B_C)$, so
\[
 C\subseteq\cl(B_C),\qquad r(C)=|B_C|=:r_C,\qquad
 \sum_Cr_C=r.
\]

For restriction bases $A_C$, put $A=\bigcup_C A_C$. Since $C\subseteq\cl(A_C)\subseteq\cl(A)$ for every $C$, we have $r(A)=r(E)=r$ and $|A|=\sum_Cr_C=r$, so $A$ is a basis. Conversely, a basis meets each $C$ in at most $r_C$ elements, and equality holds because its total size is $r$. Therefore
\[
 \mathcal B(\mathcal M)
 =\left\{\bigcup_C A_C:A_C\in\mathcal B(\mathcal M|C)\right\}.
\]

Graph edges lie within true components, and the displayed direct-sum decomposition prevents a true component from crossing graph components. The partitions coincide.

The procedure returns failure if a recovered component exceeds $s$. Otherwise, it queries every $r_C$-subset of $C$ and stores the independent ones. These basis tables determine all restrictions. Since $2^n/n$ is nondecreasing for integer $n\ge1$,
\[
 \sum_C\binom{|C|}{r_C}\le\sum_C2^{|C|}
 \le\frac{2^s}{s}\sum_C|C|=\frac{d2^s}{s}.
\]

Adding the build and partner-search costs proves \eqref{eq:component-cost}. Early failure only reduces the cost. If every component has size at most $s$, neither failure condition occurs. A larger component is detected either during the searches or in the completed graph. For fixed $s$, the labels, partner lists, and local basis tables occupy $O_s(d)$ words. A temporary query uses $O(d)$ words.
\end{proof}

\begin{corollary}[Query complexity for bounded components]\label{cor:components}
Fix $s\ge2$, and consider loopless matroids whose components have at most $s$ elements. There is a universally feasible policy that makes $O_s(d\log d)$ queries, uses $O_s(d)$ words, and satisfies \eqref{eq:regret-bound} at every mean vector. For $d=2r$, the worst-case expected query complexity of universally feasible, uniformly efficient policies attaining $C^\star$ on this class is $\Theta(d\log d)$, even with arbitrary ties and without knowledge of $L$.
\end{corollary}
\begin{proof}
Proposition~\ref{prop:components} supplies local basis tables. They answer every subsequent ECR-KL request exactly, so Theorem~\ref{thm:split} applies with no further external queries. Without the size promise, failure can instead be followed by ordinary ECR-KL at the additional bounded recognition cost.

For the lower bound, restrict the family in Appendix~\ref{app:allocation-lb} to $d=2r$ and bijections from its $r$ outside elements to its $r$ anchors. There are $r!$ structures, each with components of size two. The sampling limits in Lemma~\ref{lem:allocation-exact} identify the bijection. With a uniform prior $\Pi$ on these permutations, the answer-code lemma and the decoding bound give
\[
 \frac1{r!}\sum_\pi\E_\pi Q_\infty
 \ge H(\Pi)=\log_2(r!)=\Theta(d\log d).
\]
All single-arm reward alternatives keep the same components. Distinct-mean instances are included in the arbitrary-ties model, so this is also a lower bound for that model.
\end{proof}
Here $s$ is fixed. Taking $s=d$ restores exponential enumeration and does not settle the arbitrary-ties query order for unrestricted matroids.

\section{Experimental details}\label{app:experiments}
Appendix~\ref{app:exp-protocol} gives the protocol shared by all studies, and the remaining subsections report the studies behind Section~\ref{sec:experiments}: parallel exploration and refreshes, initialization and repair, and Full-Order ECR-KL. Appendix~\ref{app:validation} collects the checks of the code.

\subsection{Protocol and instances}\label{app:exp-protocol}
Before each study, we fixed its instances or instance generator, seeds, horizon, policies, and analysis, and we did not drop, extend, or replace any run. Development runs are reported separately and excluded from the held-out results. All performance studies use independent Bernoulli rewards. A learner sees only $d$, $r$, the oracle answers, and the rewards of the arms it selects. We use the means and the full matroid only to evaluate the runs. Within each instance and seed, all policies read the same reward stream for each arm, indexed by observation count. So the $n$th observation of an arm is the same for every policy, even when the policies take it in different rounds. We keep every evaluation run, including runs that end with an unfinished repair.

Unless stated otherwise, intervals are unadjusted 95\% Student's $t$-intervals. For a statistic $z_{f,s}$ on $F$ fixed instances and $m$ seeds, suite summaries use
\[
 \bar z_s=\frac1F\sum_{f=1}^Fz_{f,s},\qquad
 \bar z=\frac1m\sum_{s=1}^m\bar z_s,\qquad
 \bar z\ \pm\ t_{.975,m-1}
 \sqrt{\frac{\sum_{s=1}^m(\bar z_s-\bar z)^2}{m(m-1)}}.
\]
Each interval uses the $m$ seed-level means and has $m-1$ degrees of freedom. For a paired contrast, $z_{f,s}$ is the difference between two policies on the same instance and seed. These intervals describe reward noise on fixed instances. We did not sample the matroids from a population, so the intervals say nothing about other instances. We check certificate correctness and query plateaus only at checkpoints. The theory allows later rebuilds, so a plateau describes the run only up to its checkpoint. The supplement contains the instance specifications and random seeds.

\paragraph{Small instances.}\label{app:exp-setup}
The serial-policy studies in Appendices~\ref{app:exp-initialization} and~\ref{app:exp-ordering} use the single-exchange rule of Appendix~\ref{app:serial}. Their four illustrative instances have $d=8$, $r=4$, unique optimal bases, and zero-based labels:

\begin{center}
\begin{tabular}{ll}
\toprule
Instance & Mean vector \\
\midrule
Uniform, distinct & $(.35,.85,.55,.75,.30,.65,.25,.45)$ \\
Partition, distinct & $(.30,.80,.35,.75,.25,.70,.45,.65)$ \\
Graphic, distinct & $(.35,.80,.75,.30,.70,.25,.65,.40)$ \\
Uniform, two levels & $(.52,.50,.50,.52,.50,.52,.52,.50)$ \\
\bottomrule
\end{tabular}
\end{center}
The uniform instances use $U_{4,8}$. Partition groups are $\{0,1\}$, $\{2,3\}$, $\{4,5\}$, $\{6,7\}$. Graphic edges, in arm order, are $(0,1)$, $(1,2)$, $(2,3)$, $(3,4)$, $(0,4)$, $(0,2)$, $(1,3)$, $(2,4)$. We built these instances to cover distinct tie and structural cases.

\subsection{Parallel exploration and refreshes}\label{app:exp-comparisons}
This subsection gives the instances, the policies, and the full tables behind the policy comparisons of Section~\ref{sec:experiments}.
\paragraph{Serial and parallel actions.}\label{app:exp-parallel}
ECR-KL can explore in two ways. A \emph{parallel} optimistic play takes the maximum-index arm in every group, as in \eqref{eq:optimistic-action}, so it may swap several outside arms into the basis at once. A \emph{serial} play swaps in at most one outside arm per round (Appendix~\ref{app:serial}). We compare the two on three suites. Suite A has eight partition and graphic instances, which are the larger instances of Appendix~\ref{app:exp-stress} with fresh reward seeds. Suite B has four instances per family: binary linear, direct sums of $U_{2,4}$, and direct sums of a rank-four sparse-paving matroid on eight elements. Each family uses $d\in\{16,32\}$, $r=d/2$, and nominal minimum exchange gaps $.02,.05$. Suite C has four exact-tie, nonunique-optimum instances: two uniform, one capacity-one partition, and one graphic.

A binary-linear instance consists of the $r$ standard basis vectors of $\mathbb F_2^r$ and $r$ vectors drawn independently and uniformly from the nonzero vectors (the drawn vectors may be linearly dependent). The sparse-paving matroid makes five four-element sets dependent, namely those with zero-based binary masks $15,51,195,60,204$. Any two of them share at most two elements. In Suite B, the label-order greedy basis receives means uniform in $[.57,.83]$. Each outside mean equals its minimum feasible-removal mean minus $\delta u_i$, with $u_i$ uniform in $[1,2]$ and the first multiplier fixed at one. Gap pairs share topology, basis means, multipliers, and label permutation.

Table~\ref{tab:parallel-full} compares six policies: practical ECR-KL with serial or parallel plays, the same two policies with the optional changes described below, and KL-greedy with and without the structural cache. We run them with the exploration function $f(t)$ in \eqref{eq:index}, eight seeds per instance, and $T=10^6$. Checkpoints are $2048$, $10^4$, $5\cdot10^4$, $10^5$, $2\cdot10^5$, $5\cdot10^5$, and $10^6$. Appendix~\ref{app:rebuilds} specifies the structural-cache greedy rule.

After the initial build, each of the four ECR-KL variants tests whether the matroid is a capacity-one partition matroid, at a cost of at most $d-r$ extra calls. If the test succeeds, the variant covers the groups once and then runs scalar KL-UCB inside each group. If it fails, the variant runs a prefix of $h_0=2048$ rounds with eight bootstrap builds, then uses up to $m_{\rm cr}=d$ direct rebuilds (credits) and the global test of Appendix~\ref{app:practical}, and switches to targeted repair (Appendix~\ref{app:targeted}) once the credits run out. The bootstrap builds happen at rounds $\lfloor kh_0/8\rfloor$, $k=0,\ldots,7$, and one more build happens at $h_0$. Each variant uses its own action and cover rules in the prefix (with no tests), so the variants can reach round $h_0$ in different states.

We selected the prefix in Appendix~\ref{app:exp-adaptive}. During development we ran variants for $30000$ rounds on one graphic instance of Suite A, and we leave those runs out here. Since development touched Suite A, we treat it as exploratory and use Suite B as the held-out test. We added the structural-cache baseline while the runs were in progress, before looking at any aggregate result.

All policies use the same 16-entry inference cache. The cache answers a request when it stores an independent superset (then the set is independent) or a dependent subset (then the set is dependent). It also uses looplessness and the rank $r$. On a hit, the entry moves to the front. On a miss, we store the oracle answer, drop stored entries with the same answer that the new one makes redundant, and evict the least recently used entry when the cache is full. The cache takes $O(d)$ words. We count requests and external queries from every source, including the prefix, failed recognition, and rebuilds. No policy uses its own query count to choose actions.

For the post-hoc comparison, every policy first runs the same component recognition with size limit eight. On instance $f$ this costs $q_f=Q_{\rm id}(8)$ queries, the cost in \eqref{eq:component-cost}, and the total count becomes
\[ Q^{\rm rec}(f)=q_f+\one\{\text{recognition fails on }f\}\,Q_{16}(f).
\]
Recognition calls bypass the cache. If recognition succeeds, the recognized structure answers all later requests. If it fails, we discard its state and the policy starts with an empty cache. We chose the size limit after the main results. This accounting only adds a cost to each run, so the reward trajectories stay the same and no new runs are needed. The study has 1152 trajectories, including 192 structural-cache greedy runs. Suite intervals use the eight seed-level means of Appendix~\ref{app:exp-protocol}.

\begin{figure}[!htbp]
\centering
\includegraphics[width=\linewidth]{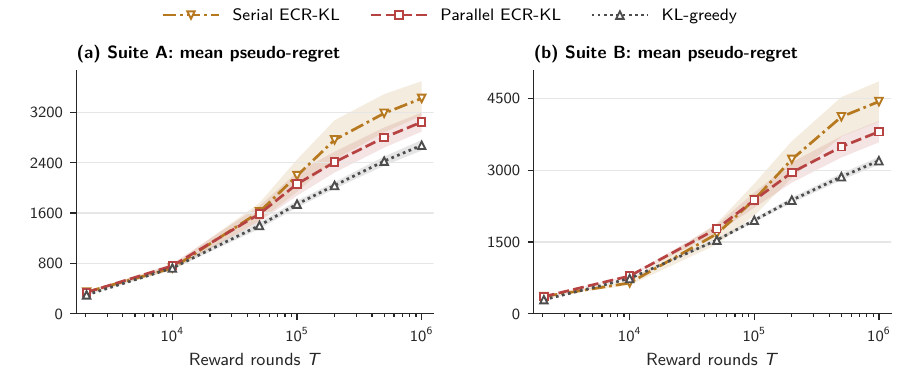}
\caption{Mean pseudo-regret of serial and parallel exploration against KL-greedy. (a)~Suite A, with eight partition and graphic instances. (b)~Suite B, with twelve binary-linear, capacity-two, and sparse-paving instances. Shaded bands are $95\%$ $t$-intervals over eight seed-level averages. Regret counts every round, repairs included.}\label{fig:parallel-ablation}
\end{figure}

On Suites A and B, parallel exploration has $11.0\%$ and $14.2\%$ less regret than serial exploration, but it stays $13.8\%$ and $19.0\%$ above KL-greedy with the same exploration function (Table~\ref{tab:parallel-full}, Figure~\ref{fig:parallel-ablation}). The paired parallel-minus-serial differences are $-376.2\pm348.4$ and $-629.8\pm259.4$. We also tried three optional changes from Appendix~\ref{app:variants}: packed sampling (Appendix~\ref{app:packing}), build reuse (Appendix~\ref{app:build-reuse}), and representative quotas (Appendix~\ref{app:representative-quota}). Added to the parallel variant they change regret by $-29.1\pm107.0$ and $0.5\pm151.4$, and added to the serial variant by $-277.5\pm246.4$ and $150.2\pm273.0$. So these changes do not reduce regret consistently.

\begin{table}[!htbp]
\centering\normalsize
\caption{Serial and parallel ECR-KL against KL-greedy at $T=10^6$, all with the exploration function $f$ of \eqref{eq:index}. Suites A, B, and C have eight, twelve, and four instances, and intervals use eight seed-level means. $Q_{\rm raw}$ counts all oracle requests, and $Q_{16}$ counts the external queries that pass the 16-entry cache. No ECR-KL run is in repair at the horizon.}\label{tab:parallel-full}
\begin{tabular}{@{}lrrr@{}}
\toprule
Policy & Regret & $Q_{\rm raw}$ & $Q_{16}$\\
\midrule
\multicolumn{4}{@{}l}{\textit{Suite A: partition and graphic}} \\
Serial ECR-KL & $3\,423\pm273$ & $338$ & $254\pm6$ \\
Parallel ECR-KL & $3\,046\pm150$ & $339$ & $248\pm4$ \\
Serial + packing/reuse & $3\,145\pm289$ & $322$ & $249\pm7$ \\
Parallel + packing/reuse/quota & $3\,017\pm84$ & $320$ & $245\pm7$ \\
KL-greedy & $2\,677\pm83$ & $21\,257\,942$ & $118\,221\pm6\,503$ \\
KL-greedy + structural cache & $2\,677\pm83$ & $5\,547$ & $4\,243\pm207$ \\
\addlinespace[3pt]
\multicolumn{4}{@{}l}{\textit{Suite B: binary linear, capacity two, and sparse paving}} \\
Serial ECR-KL & $4\,434\pm421$ & $606$ & $427\pm5$ \\
Parallel ECR-KL & $3\,804\pm223$ & $608$ & $420\pm4$ \\
Serial + packing/reuse & $4\,584\pm456$ & $560$ & $418\pm8$ \\
Parallel + packing/reuse/quota & $3\,804\pm246$ & $561$ & $406\pm5$ \\
KL-greedy & $3\,197\pm79$ & $19\,493\,205$ & $46\,677\pm1\,102$ \\
KL-greedy + structural cache & $3\,197\pm79$ & $19\,717$ & $14\,705\pm343$ \\
\addlinespace[3pt]
\multicolumn{4}{@{}l}{\textit{Suite C: exact ties}} \\
Serial ECR-KL & $220\pm13$ & $112$ & $31\pm2$ \\
Parallel ECR-KL & $220\pm13$ & $111$ & $31\pm2$ \\
Serial + packing/reuse & $220\pm13$ & $81$ & $31\pm2$ \\
Parallel + packing/reuse/quota & $220\pm13$ & $81$ & $31\pm2$ \\
KL-greedy & $221\pm14$ & $7\,249\,896$ & $2\,766\pm204$ \\
KL-greedy + structural cache & $221\pm14$ & $2\,545$ & $373\pm19$ \\
\addlinespace[3pt]
\bottomrule
\end{tabular}

\end{table}

At the horizon, every ECR-KL variant in Suite A recognizes a capacity-one partition matroid in $32$ of $64$ runs. In the other $32$ runs, the parallel variant ends with a correct certificate $25$ times, and the parallel variant with all three changes $26$ times. In Suite B, the capacity-one test always fails. There the two counts are $57/96$ and $61/96$, even though every stored basis is optimal. Suite C has eight recognized runs, and the remaining $24$ runs all end with correct certificates. (A recognized run keeps no mean certificate.) No run enters ordinary repair or uses more than one direct rebuild. A correct certificate is a sufficient condition, so these counts do not test the asymptotic sampling rates directly.

On capacity-two and sparse-paving instances, the shared recognition step removes all later calls (Table~\ref{tab:recognition-baseline}). It costs $89$ and $217$ calls on capacity-two instances at $d=16$ and $32$, and $247$ and $553$ calls on sparse-paving instances. Recognition fails on every binary-linear and larger graphic instance we tested. Without the recognition step, KL-greedy on binary-linear instances makes $18661$ external queries with the structural cache and $10878$ without it. So the structural cache raises the count by about $72\%$ there. It costs only $O(d)$ extra words, but it need not save queries.\begin{table}[!htbp]
\centering\normalsize
\caption{Results with the shared recognition step (component size limit eight) at $T=10^6$, over eight seed-level means of four instances per family. Entries are mean pseudo-regret and mean external queries of practical parallel ECR-KL (par), KL-greedy (gr), and KL-greedy with a structural cache (gr+str). The two greedy policies take the same actions, so they have the same regret. Recognition succeeds on every capacity-one, capacity-two, and sparse-paving instance and fails on every graphic and binary-linear instance.}\label{tab:recognition-baseline}
\setlength{\tabcolsep}{3pt}
\begin{tabular}{@{}lrrrrr@{}}
\toprule
Family & $R_{\rm par}$ & $R_{\rm gr}$ & $Q_{\rm par}$ & $Q_{\rm gr}$ & $Q_{\rm gr+str}$ \\
\midrule
Capacity one & $2\,460\pm91$ & $2\,460\pm91$ & $100$ & $100$ & $100$ \\
Graphic & $3\,633\pm294$ & $2\,895\pm110$ & $514\pm7$ & $114\,101\pm3\,560$ & $8\,504\pm415$ \\
Binary linear & $4\,029\pm373$ & $3\,314\pm155$ & $465\pm7$ & $10\,957\pm472$ & $18\,740\pm776$ \\
Capacity two & $3\,310\pm372$ & $2\,907\pm79$ & $153$ & $153$ & $153$ \\
Sparse paving & $4\,073\pm399$ & $3\,371\pm156$ & $400$ & $400$ & $400$ \\
\bottomrule
\end{tabular}
\end{table}

\paragraph{Scheduled rebuilds (refreshes).}\label{app:exp-refresh}
A refresh rebuilds the certificate at a few fixed rounds. We ask whether such rebuilds recover the regret that parallel ECR-KL loses to KL-greedy. The study uses 16 new connected graphic and binary-linear instances with $d\in\{16,32\}$, $r=d/2$, two topologies per family and dimension, and exchange gaps $.01$ and $.05$. Graphic instances are cycles on $r+1$ vertices plus $r-1$ distinct random chords. Binary-linear instances contain the standard basis, the all-ones column, and $r-1$ independent uniform nonzero columns. Both constructions give a connected matroid. We set the means and pair the gaps as in Suite B (Appendix~\ref{app:exp-parallel}).

We compare practical parallel ECR-KL, the same policy with three refreshes, and KL-greedy with and without the structural cache. After rounds $8192$, $32768$, and $131072$, a refresh sorts the arms by global empirical mean, merges all blocks into one, and rebuilds before the next action. It keeps the global counts and sums and resets the local statistics. A refresh uses no direct-rebuild credit, is skipped once the capacity-one test has succeeded, and discards any repair batch it interrupts. Appendix~\ref{app:practical} covers this finite schedule.

Up to the last refresh at $h_*=131072$, a run whose capacity-one test fails makes at most nine bootstrap builds (counting the build at $h_0$), three refreshes, $d$ direct rebuilds, and $h_*$ ordinary builds. With the capacity-one test, this gives the deterministic bound
\[
 Q_{\rm prefix}\le(h_*+d+12)c_{d,r}+d-r.
\]
After the last refresh, Proposition~\ref{prop:direct} applies with at most $d$ remaining credits. Runs with and without refreshes can trigger at different later times, so their query counts need not differ by exactly three builds.

All other settings are those of Appendix~\ref{app:exp-parallel}: $h_0=2048$, eight bootstrap builds, $m_{\rm cr}=d$, the global test, and $f(t)$ from \eqref{eq:index}, without packing, reuse, or quotas. With eight shared-stream seeds, four policies, and $T=10^6$, the study has 512 runs. The checkpoints are $2048$, $8192$, $32768$, $131072$, $200000$, $500000$, and $10^6$.

We chose the refresh schedule after looking at the earlier studies, and we did not search over schedules using the outcomes of this study.

Every policy uses the 16-entry cache and is charged for the shared recognition step with size limit eight, which fails on all 16 instances. We add its cost without carrying any state forward, so the reward trajectories do not change. Our main contrast is the regret of the refreshed policy minus that of the original at $T=10^6$, with paired intervals over eight seed-level means across the 16 instances. Percentages are ratios of pooled means. We treat the per-family and per-instance results as secondary.

Table~\ref{tab:refresh-summary} reports the values at the horizon, and Figure~\ref{fig:parallel-results} shows regret and queries at all seven checkpoints. Refreshes reduce mean regret from $6509$ to $4973$ ($23.6\%$), a paired difference of $-1536\pm276$, for $65\pm3$ extra external queries. The refreshed policy is then $149\pm85$ ($3.1\%$) above KL-greedy in regret. Without the recognition charge, the original and refreshed policies make $410\pm3$ and $475\pm4$ external queries on average, and with it they make $494\pm3$ and $558\pm4$. Refreshes add $120\pm4$ raw requests on average.

By family, refreshes reduce regret by $1560\pm509$ on graphic and $1512\pm597$ on binary-linear instances, which leaves the refreshed policy $2.2\%$ and $4.0\%$ above KL-greedy. The point estimate favors refreshes on all 16 instances, while 7 of the 16 unadjusted paired intervals contain zero (Table~\ref{tab:refresh-instances}).

\begin{table}[!htb]
\centering\normalsize
\caption{Refresh study at $T=10^6$, 128 runs per policy, with intervals over eight seed-level means. Query counts $Q$ include the shared recognition step and the cache. \emph{Cert.} counts runs whose active certificate is correct, and \emph{Partners} counts runs whose basis is optimal and whose partners all have minimum mean. The paired differences in the text use unrounded seed-level estimates.}\label{tab:refresh-summary}
\begin{tabular}{@{}lrrrr@{}}
\toprule
Policy & Regret & $Q$ & Cert. & Partners \\
\midrule
Practical ECR-KL & $6\,509\pm213$ & $494\pm3$ & 93/128 & 107/128 \\
Practical ECR-KL + refreshes & $4\,973\pm145$ & $558\pm4$ & 95/128 & 111/128 \\
KL-greedy & $4\,824\pm88$ & $39\,224\pm1\,680$ & --- & --- \\
KL-greedy + structural cache & $4\,824\pm88$ & $19\,725\pm963$ & --- & --- \\
\bottomrule
\end{tabular}
\par\medskip
\centering\normalsize
\caption{All 16 refresh-study instances, with eight paired seeds per row. $\Delta R$ is the regret with refreshes minus the regret without them, with intervals from paired differences. Topology indices are numbered within each family and dimension.}\label{tab:refresh-instances}
\setlength{\tabcolsep}{4pt}
\begin{tabular}{@{}lrrllll@{}}
\toprule
Family & $d$ & Top. & Gap & Parallel & Refresh & $\Delta R$ \\
\midrule
Binary & 16 & 0 & $0.01$ & $7\,414\pm1\,714$ & $5\,362\pm1\,213$ & $-2\,052\pm1\,852$ \\
Binary & 16 & 0 & $0.05$ & $2\,014\pm417$ & $1\,699\pm195$ & $-315\pm358$ \\
Binary & 16 & 1 & $0.01$ & $6\,442\pm1\,234$ & $4\,727\pm285$ & $-1\,715\pm1\,378$ \\
Binary & 16 & 1 & $0.05$ & $1\,778\pm353$ & $1\,576\pm57$ & $-202\pm372$ \\
Binary & 32 & 0 & $0.01$ & $12\,913\pm2\,730$ & $9\,561\pm500$ & $-3\,352\pm2\,515$ \\
Binary & 32 & 0 & $0.05$ & $3\,512\pm445$ & $3\,237\pm106$ & $-275\pm404$ \\
Binary & 32 & 1 & $0.01$ & $14\,683\pm1\,833$ & $10\,502\pm963$ & $-4\,181\pm2\,098$ \\
Binary & 32 & 1 & $0.05$ & $3\,156\pm137$ & $3\,153\pm137$ & $-3\pm32$ \\
Graphic & 16 & 0 & $0.01$ & $8\,449\pm1\,886$ & $4\,964\pm622$ & $-3\,485\pm2\,045$ \\
Graphic & 16 & 0 & $0.05$ & $1\,739\pm322$ & $1\,609\pm132$ & $-130\pm275$ \\
Graphic & 16 & 1 & $0.01$ & $8\,231\pm2\,420$ & $5\,145\pm410$ & $-3\,086\pm2\,275$ \\
Graphic & 16 & 1 & $0.05$ & $1\,712\pm353$ & $1\,593\pm190$ & $-119\pm282$ \\
Graphic & 32 & 0 & $0.01$ & $12\,829\pm2\,067$ & $9\,905\pm377$ & $-2\,925\pm2\,024$ \\
Graphic & 32 & 0 & $0.05$ & $3\,152\pm184$ & $3\,138\pm192$ & $-15\pm18$ \\
Graphic & 32 & 1 & $0.01$ & $12\,617\pm2\,015$ & $10\,232\pm1\,489$ & $-2\,385\pm1\,886$ \\
Graphic & 32 & 1 & $0.05$ & $3\,509\pm390$ & $3\,171\pm176$ & $-338\pm334$ \\
\bottomrule
\end{tabular}
\end{table}

\Needspace{6\baselineskip}
All 128 refreshed runs perform the three refreshes. Neither parallel policy enters repair, so no repair batch is cancelled. With refreshes, the number of runs with an optimal basis rises from $123/128$ to $125/128$, with a correct certificate from $93/128$ to $95/128$, and with correct insertion partners from $107/128$ to $111/128$. At $d=32$, however, correct certificates fall from $37/64$ to $34/64$. So refreshes lower regret, but they do not always help the learner recover the certificate.

We also compare how often each policy samples the suboptimal arms. For each suboptimal arm we compute the ratio $N_i(T)I_i/\log T$ and average it over arms within each instance and then over instances within each seed. It is $1.928\pm.061$ for the original policy, $1.602\pm.049$ for the refreshed policy, and $1.584\pm.034$ for KL-greedy. The same ratio over the second half of the run, $(N_i(T)-N_i(T/2))I_i/\log2$, is $4.644\pm.750$, $4.214\pm.406$, and $4.025\pm.312$. So refreshes bring the sampling of ECR-KL close to that of KL-greedy. These finite-horizon ratios do not show the asymptotic allocation, since a limit after normalization by $\log T$ says nothing about the increments over $(T/2,T]$. We have not tested the schedule on exact ties or larger dimensions.

\subsection{Initialization and repair}\label{app:exp-initialization}
This subsection studies how to start the learner and how to repair a wrong certificate. It includes the planted-error study of Section~\ref{sec:experiments}.
\paragraph{Prefix selection.}\label{app:exp-adaptive}
We choose the prefix on development instances and evaluate it on held-out instances. Both sets use the three structures of Appendix~\ref{app:exp-setup}, each with one wide and one narrow mean vector. We build each vector from eight evenly spaced values in $[.15,.85]$ or $[.30,.70]$, add small independent perturbations, and permute the labels. The six held-out vectors have distinct entries and distinct basis values (Table~\ref{tab:adaptive-means}).

\begin{table}[!htbp]
\centering
\caption{Held-out mean vectors, rounded to four decimals.}\label{tab:adaptive-means}
\normalsize
\setlength{\tabcolsep}{4pt}
\begin{tabular}{ll}
\toprule
Instance & Means in element order\\
\midrule
Uniform, wide & $(0.3632,0.4643,0.7370,0.8444,0.5584,0.6631,0.2555,0.1577)$ \\
Uniform, narrow & $(0.4803,0.6534,0.3476,0.6873,0.4233,0.2962,0.5886,0.5305)$ \\
Partition, wide & $(0.7363,0.6645,0.1574,0.2375,0.3362,0.4359,0.5442,0.8504)$ \\
Partition, narrow & $(0.5417,0.4618,0.2951,0.4182,0.6426,0.7063,0.3493,0.6005)$ \\
Graphic, wide & $(0.8593,0.7382,0.2522,0.4377,0.6462,0.3643,0.5469,0.1517)$ \\
Graphic, narrow & $(0.4608,0.6980,0.5234,0.6360,0.5746,0.2861,0.4120,0.3477)$ \\
\bottomrule
\end{tabular}
\end{table}

For development, we use six instances, eight seeds, and $T=2\times10^5$. The grid contains KL-greedy prefixes of length $h_0\in\{128,512,2048\}$ and bootstrap prefixes of the same lengths with $K_{\mathrm{boot}}\in\{2,4,8\}$ builds. We pick the setting with the smallest mean normalized regret, breaking ties first by fewer queries and then by a shorter prefix. This gives $h_0=2048$ and $K_{\mathrm{boot}}=8$.

The bootstrap prefix builds a certificate at rounds $t_k=\lfloor kh_0/K_{\mathrm{boot}}\rfloor$, $k=0,\ldots,K_{\mathrm{boot}}-1$. After each build, it covers the arms and then alternates between the stored basis and optimistic exchanges, without running tests. At round $h_0$, it builds once more in empirical-mean order, keeps the global statistics $(N,S)$, and resets the local ones. The prefix costs at most $K_{\mathrm{boot}}c_{d,r}$ queries for the bootstrap and at most $dh_0$ for KL-greedy, and we charge this cost to every run. For the bootstrap continuation, Proposition~\ref{prop:warm} gives
\[
 \E Q_\infty\le K_{\mathrm{boot}}c_{d,r}
       +\frac{4dL}{d+L+1}c_{d,r}
\]
Both $h_0$ and $K_{\mathrm{boot}}$ are fixed and do not depend on the evaluation horizon.

We run Serial ECR-KL with $\alpha=\eta=1/(8d)$ and try every combination of a cold, warm (KL-greedy prefix), or bootstrap start with uniform refinement (Algorithm~\ref{alg:split}) or targeted refinement (Appendix~\ref{app:targeted}). The baselines are KL-greedy with \eqref{eq:index}, KL-OSM \citep[Algorithm~2]{talebi2016}, and MAUB \citep[Algorithms~2--3]{delage2025}. For KL-OSM we use the threshold $\log t+3\log\log t$ for $t\ge3$, a zero threshold in the first two rounds, and index one for unobserved arms. For MAUB we use the index $\bar\mu_i+\sqrt{2\log\ell_B/N_i}$. All ties are broken by arm label.

\begin{figure}[!htbp]
\centering
\includegraphics[width=\linewidth]{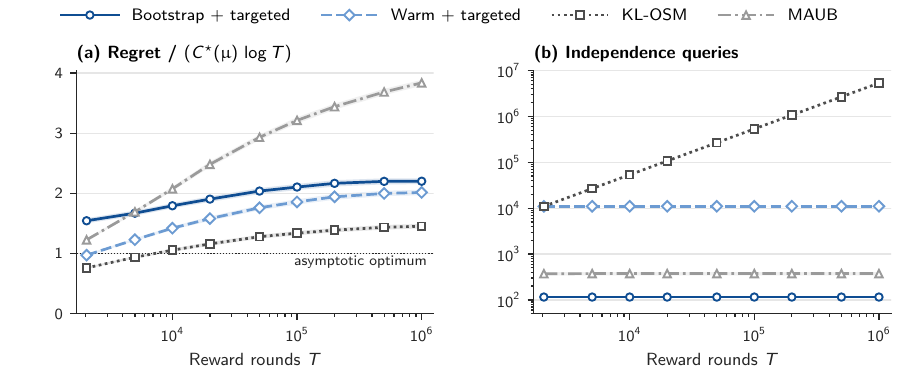}
\caption{Finite-prefix policies on six held-out instances with uncached oracle requests. (a)~Pseudo-regret divided by $C^\star(\mu)\log T$. The dotted line at $1$ is the asymptotic optimum, which finite horizons need not reach. (b)~Independence queries on a log scale. Every point includes the prefix cost. For each of 32 seeds we first average over the six instances, and shaded bands are $95\%$ $t$-intervals over these seed-level averages.}\label{fig:adaptive-main}
\end{figure}

The evaluation uses the six held-out instances, 32 shared-stream seeds, and $T=10^6$. Here we use no cache, so every request counts as a query, including those of the prefix and repeated requests. We count all regret and keep runs with unfinished repairs. Intervals use the 32 seed-level suite averages.From a cold start, most of the regret comes from repairs (Tables~\ref{tab:adaptive-ablation}--\ref{tab:adaptive-quantiles}). With a warm or bootstrap start, no held-out run triggers a repair, so uniform and targeted refinement give the same runs. KL-greedy with the same exploration function as ECR-KL has normalized regret $2.02$, against $1.45$ for KL-OSM. So a policy that queries the matroid in every round shows much of the gap between the bootstrap start and KL-OSM. The rest of the gap also reflects how each policy chooses actions and queries the matroid. Figure~\ref{fig:adaptive-main} shows the trajectories.

\begin{table}[!htbp]
\centering
\caption{Initialization and refinement ablation for Serial ECR-KL on the held-out set. Every prefix cost is charged, and runs that are still repairing at the horizon are kept.}\label{tab:adaptive-ablation}
\normalsize
\setlength{\tabcolsep}{4pt}
\begin{tabular}{lrrr}
\toprule
Policy & Mean $R/(C^\star\log T)$ & Mean $Q_T$ & Active repair\\
\midrule
Cold ECR-KL & $2\,194.9\pm 18.5$ & $23.4$ & 39/192 \\
Cold + targeted & $918.5\pm 20.5$ & $25.7$ & 32/192 \\
Warm + uniform & $2.02\pm 0.05$ & $10\,982$ & 0/192 \\
Warm + targeted & $2.02\pm 0.05$ & $10\,982$ & 0/192 \\
Bootstrap + uniform & $2.20\pm 0.05$ & $115.4$ & 0/192 \\
Bootstrap + targeted & $2.20\pm 0.05$ & $115.4$ & 0/192 \\
KL-OSM & $1.45\pm 0.04$ & $5.33\!\times\!10^6$ & -- \\
MAUB & $3.84\pm 0.05$ & $374.8$ & -- \\
KL-greedy & $2.02\pm 0.05$ & $5.33\!\times\!10^6$ & -- \\
\bottomrule
\end{tabular}
\end{table}

\begin{table}[!htbp]
\centering
\caption{Paired differences at $T=10^6$ over 32 seed-level averages of six instances, with intervals from the paired differences. Negative values favor the first policy.}\label{tab:adaptive-paired}
\normalsize
\setlength{\tabcolsep}{4pt}
\begin{tabular}{lrr}
\toprule
Contrast & $\Delta[R/(C^\star\log T)]$ & $\Delta Q_T$\\
\midrule
Cold + targeted $-$ Cold ECR-KL & $-1\,276.4\pm 21.8$ & $2.29\pm 0.30$ \\
Warm + targeted $-$ Warm + uniform & $0.00\pm 0.00$ & $0.00\pm 0.00$ \\
Bootstrap + targeted $-$ Bootstrap + uniform & $0.00\pm 0.00$ & $0.00\pm 0.00$ \\
Bootstrap + targeted $-$ KL-OSM & $0.75\pm 0.02$ & $-5.33\!\times\!10^6\pm 27.4$ \\
Bootstrap + targeted $-$ MAUB & $-1.63\pm 0.04$ & $-259.4\pm 29.9$ \\
Bootstrap + targeted $-$ KL-greedy & $0.19\pm 0.02$ & $-5.33\!\times\!10^6\pm 27.5$ \\
Warm + targeted $-$ KL-OSM & $0.56\pm 0.02$ & $-5.32\!\times\!10^6\pm 8.96$ \\
Warm + targeted $-$ MAUB & $-1.82\pm 0.04$ & $10\,607\pm 33.5$ \\
\bottomrule
\end{tabular}
\end{table}

Table~\ref{tab:adaptive-legacy} reports the three original instances of Appendix~\ref{app:exp-setup} separately, with their original 32 streams. They are not part of the held-out averages. Some of their suboptimal bases have equal values, so MAUB's query guarantee (which assumes distinct basis values) does not apply. On the partition instance, the bootstrap start has normalized regret $4.94$ against $4.05$ for MAUB. On the graphic instance, each initialized policy has one unfinished repair among 32 runs at $T=10^6$. So the lack of repairs after the prefix on the held-out set does not carry over to every instance.

\begin{table}[!htbp]
\centering\normalsize
\caption{Serial ECR-KL on the held-out instances at $T=10^6$, over 32 seeds. Bootstrap and warm starts use targeted refinement. Both have correct certificates ($32/32$ per instance) and no active repair ($0/32$). The two panels report normalized regret and uncached queries.}\label{tab:adaptive-fixtures}
\setlength{\tabcolsep}{4pt}
\begin{tabular}{@{}lrrrr@{}}
\toprule
Instance & Bootstrap & Warm & KL-OSM & MAUB \\
\midrule
\multicolumn{5}{@{}l}{\textit{Normalized regret $R/(C^\star\log T)$}} \\
Uniform, wide & $2.39\pm 0.08$ & $2.11\pm 0.08$ & $1.51\pm 0.08$ & $3.87\pm 0.13$ \\
Uniform, narrow & $2.08\pm 0.10$ & $2.00\pm 0.10$ & $1.43\pm 0.09$ & $3.55\pm 0.12$ \\
Partition, wide & $2.22\pm 0.13$ & $2.04\pm 0.13$ & $1.45\pm 0.12$ & $4.45\pm 0.13$ \\
Partition, narrow & $2.04\pm 0.12$ & $2.03\pm 0.12$ & $1.52\pm 0.12$ & $3.78\pm 0.14$ \\
Graphic, wide & $2.46\pm 0.15$ & $1.96\pm 0.11$ & $1.40\pm 0.10$ & $3.71\pm 0.17$ \\
Graphic, narrow & $2.01\pm 0.10$ & $1.96\pm 0.10$ & $1.41\pm 0.08$ & $3.65\pm 0.12$ \\
\addlinespace[3pt]
\multicolumn{5}{@{}l}{\textit{Uncached queries $Q_T$}} \\
Uniform, wide & $108.0$ & $8\,204.0$ & $4.00\!\times\!10^6$ & $185.2$ \\
Uniform, narrow & $108.0$ & $8\,204.0$ & $4.00\!\times\!10^6$ & $379.5$ \\
Partition, wide & $134.3$ & $14\,339$ & $7.00\!\times\!10^6$ & $427.6$ \\
Partition, narrow & $125.7$ & $14\,318$ & $7.00\!\times\!10^6$ & $694.9$ \\
Graphic, wide & $108.4$ & $12\,199$ & $6.00\!\times\!10^6$ & $216.6$ \\
Graphic, narrow & $108.1$ & $8\,629.7$ & $4.00\!\times\!10^6$ & $344.8$ \\
\bottomrule
\end{tabular}
\par\medskip
\centering
\caption{Empirical quantiles over 192 runs per policy, pooled across six fixed instances. $Q_p$ and $\bar R_p$ are the $p$-quantiles of the query count and of the normalized pathwise pseudo-regret $R_{\rm path}(T)/(C^\star\log T)$.}\label{tab:adaptive-quantiles}
\normalsize
\setlength{\tabcolsep}{4pt}
\begin{tabular}{lrrrrrr}
\toprule
Policy & $Q_{.10}$ & $Q_{.50}$ & $Q_{.90}$ & $\bar R_{.50}$ & $\bar R_{.90}$ & $\bar R_{.99}$\\
\midrule
Cold ECR-KL & $12.0$ & $24.0$ & $30.0$ & $1\,204.4$ & $4\,772.7$ & $5\,058.5$ \\
Cold + targeted & $24.0$ & $24.0$ & $29.0$ & $821.7$ & $1\,795.1$ & $2\,052.2$ \\
Warm + targeted & $8\,204.0$ & $11\,129$ & $14\,343$ & $1.99$ & $2.42$ & $2.75$ \\
Bootstrap + targeted & $108.0$ & $108.0$ & $134.0$ & $2.16$ & $2.67$ & $3.14$ \\
KL-OSM & $4.00\!\times\!10^6$ & $5.00\!\times\!10^6$ & $7.00\!\times\!10^6$ & $1.45$ & $1.79$ & $2.12$ \\
MAUB & $140.0$ & $295.0$ & $705.6$ & $3.80$ & $4.49$ & $4.95$ \\
\bottomrule
\end{tabular}
\par\medskip
\centering\normalsize
\caption{Exploratory results on the original instances and reward streams, which we exclude from the held-out averages. Both initialized policies use targeted refinement. Each has one graphic run still repairing at the horizon ($1/32$), which explains the wide intervals in the graphic row, and none on the uniform or partition instances ($0/32$). MAUB's query guarantee, which assumes distinct basis values, is not used here.}\label{tab:adaptive-legacy}
\setlength{\tabcolsep}{4pt}
\begin{tabular}{@{}lrrrr@{}}
\toprule
Instance & Bootstrap & Warm & KL-OSM & MAUB \\
\midrule
\multicolumn{5}{@{}l}{\textit{Normalized regret $R/(C^\star\log T)$}} \\
Uniform & $2.37\pm 0.09$ & $2.12\pm 0.09$ & $1.53\pm 0.09$ & $3.77\pm 0.11$ \\
Partition & $4.94\pm 0.09$ & $2.09\pm 0.10$ & $1.50\pm 0.10$ & $4.05\pm 0.15$ \\
Graphic & $3.77\pm 3.38$ & $3.61\pm 3.38$ & $1.44\pm 0.08$ & $3.81\pm 0.11$ \\
\addlinespace[3pt]
\multicolumn{5}{@{}l}{\textit{Uncached queries $Q_T$}} \\
Uniform & $108.0$ & $8\,204.0$ & $4.00\!\times\!10^6$ & $157.6$ \\
Partition & $111.0$ & $14\,113$ & $7.00\!\times\!10^6$ & $417.6$ \\
Graphic & $115.5$ & $10\,249$ & $5.00\!\times\!10^6$ & $388.8$ \\
\bottomrule
\end{tabular}
\end{table}

\paragraph{Comparison with KL-OSM and MAUB on larger instances.}\label{app:exp-stress}
We next compare the serial policies on larger instances. The eight partition and graphic instances (also Suite A) use $d\in\{16,32\}$, $r=d/2$, and nominal minimum exchange gaps $.02$ and $.05$. Partition block sizes are $(1,3,2,2)$ repeated $r/4$ times. Graphic instances start from a random tree on $r+1$ vertices and add $r$ non-tree edges. The means of a designated basis are uniform in $[.55,.85]$. Each outside arm gets the smallest mean among the basis arms it can replace, minus $\delta u_i$, where $u_i$ is uniform in $[1,3]$ and the first multiplier is one. The two instances of a gap pair share the topology, basis means, multipliers, and label permutation. The encoding
\[
 \mu_i=2^{-52}\bigl(2^{34}q_i+2^i\bigr),
 \qquad q_i=\lfloor 2^{18}\widetilde\mu_i\rfloor,
 \qquad i=0,\ldots,d-1
\]
makes all basis values distinct, since distinct subsets have distinct residues modulo $2^{34}$. It moves each mean by less than $4\cdot10^{-6}$ and each exchange gap by less than $5\cdot10^{-6}$ from its nominal value.

We keep the selected bootstrap start ($h_0=2048$, $K_{\mathrm{boot}}=8$) with targeted repair and the same horizon. This policy, KL-OSM, and MAUB each run with 16 shared-stream seeds and $T=10^6$ (384 runs), without a cache. Intervals use 16 seed-level suite averages and keep runs with unfinished repairs. We checked the optimal bases and $C^\star$ independently with group maxima or maximum-weight spanning trees, and exhaustively for the partition and $d=16$ graphic instances.

On these instances, serial ECR-KL pays a large regret price for its query savings. Its mean regret is $8.02$ times that of KL-OSM and $3.09$ times that of MAUB, while it makes about $557.8$ queries against $21.257$ million for KL-OSM and $84\,694$ for MAUB (Table~\ref{tab:stress-aggregate}). All 25 repairs that start are still running at $T$. Of the 128 bootstrap runs, 86 store an optimal basis, but only seven have a correct active certificate (Tables~\ref{tab:stress-fixtures} and~\ref{tab:stress-diagnostics}). Dimension, topology, and gap all vary in this study, so it does not isolate the effect of dimension.

\begin{table}[!htbp]
\centering\normalsize
\caption{Fixed-prefix results at $T=10^6$ over eight instances and 16 seed-level means, including runs that are still repairing.}\label{tab:stress-aggregate}
\begin{tabular}{@{}lrrc@{}}
\toprule
Policy & Unnormalized regret & Mean uncached queries & Active repair \\
\midrule
Bootstrap + targeted & $15\,816\,\pm\,4\,658$ & $558\,\pm\,2$ & 25/128 \\
KL-OSM & $1\,973\,\pm\,44$ & $(21.257\pm0.002)\times10^6$ & -- \\
MAUB & $5\,119\,\pm\,63$ & $84\,694\,\pm\,5\,037$ & -- \\
\bottomrule
\end{tabular}
\end{table}

\begin{table}[!htbp]
\centering\normalsize
\setlength{\tabcolsep}{4pt}
\caption{Unnormalized regret over 16 seeds per stress instance, including all runs. \emph{Repair} counts bootstrap runs that are still repairing at $T=10^6$.}\label{tab:stress-fixtures}
\begin{tabular}{@{}lrrrr@{}}
\toprule
Family / $d$ / gap & Bootstrap & KL-OSM & MAUB & Repair \\
\midrule
Partition / 16 / 0.02 & $15\,072\,\pm\,9\,500$ & $1\,765\,\pm\,102$ & $4\,602\,\pm\,129$ & 2/16 \\
Partition / 16 / 0.05 & $21\,274\,\pm\,26\,381$ & $844\,\pm\,59$ & $2\,234\,\pm\,74$ & 4/16 \\
Partition / 32 / 0.02 & $18\,864\,\pm\,8\,678$ & $3\,185\,\pm\,106$ & $8\,948\,\pm\,190$ & 3/16 \\
Partition / 32 / 0.05 & $19\,068\,\pm\,19\,297$ & $1\,416\,\pm\,55$ & $4\,131\,\pm\,109$ & 4/16 \\
Graphic / 16 / 0.02 & $10\,041\,\pm\,5\,995$ & $2\,002\,\pm\,119$ & $4\,895\,\pm\,240$ & 3/16 \\
Graphic / 16 / 0.05 & $4\,436\,\pm\,6\,546$ & $975\,\pm\,60$ & $2\,460\,\pm\,78$ & 1/16 \\
Graphic / 32 / 0.02 & $22\,686\,\pm\,12\,235$ & $3\,825\,\pm\,176$ & $9\,199\,\pm\,264$ & 6/16 \\
Graphic / 32 / 0.05 & $15\,090\,\pm\,18\,300$ & $1\,773\,\pm\,51$ & $4\,484\,\pm\,84$ & 2/16 \\
\bottomrule
\end{tabular}
\end{table}

\begin{table}[!htbp]
\centering\normalsize
\caption{Bootstrap diagnostics over 16 runs per instance, with empirical quantiles. \emph{Optimal} counts runs with an optimal basis, and \emph{Correct} counts runs whose certificate is correct for the true means during learning or the initial cover.}\label{tab:stress-diagnostics}
\begin{tabular}{@{}lrrrcc@{}}
\toprule
Family / $d$ / gap & $R_{.1}$ & $R_{.5}$ & $R_{.9}$ & Optimal & Correct \\
\midrule
Partition / 16 / 0.02 & $2\,201$ & $6\,930$ & $37\,938$ & 8/16 & 0/16 \\
Partition / 16 / 0.05 & $962$ & $1\,186$ & $63\,482$ & 13/16 & 1/16 \\
Partition / 32 / 0.02 & $4\,394$ & $15\,026$ & $40\,038$ & 6/16 & 0/16 \\
Partition / 32 / 0.05 & $1\,809$ & $1\,994$ & $87\,552$ & 14/16 & 0/16 \\
Graphic / 16 / 0.02 & $2\,180$ & $2\,665$ & $29\,693$ & 10/16 & 2/16 \\
Graphic / 16 / 0.05 & $1\,219$ & $1\,381$ & $1\,520$ & 15/16 & 4/16 \\
Graphic / 32 / 0.02 & $4\,850$ & $13\,766$ & $53\,316$ & 6/16 & 0/16 \\
Graphic / 32 / 0.05 & $2\,432$ & $2\,573$ & $49\,719$ & 14/16 & 0/16 \\
\bottomrule
\end{tabular}
\end{table}

\paragraph{Core ECR-KL on small instances.}\label{app:exp-core}
Here we run the core algorithm itself, to check that its routines work as stated. The six small instances cover both failure types, ties, and nonunique optima with zero or positive $C^\star$ (Table~\ref{tab:core-diagnostics}). The partition groups are $\{1,3\}$ and $\{2,4\}$. Algorithm~\ref{alg:split} starts from zero observations in label order, with no prefix, recognition, direct rebuilds, global test, packing, or reuse. We use seeds $701$--$704$, $T=200000$, and checkpoints $1000$, $10000$, $50000$, $100000$, and $200000$, for 24 runs in total.

In 16 runs the trigger fires and one repair completes. The other eight runs start with a correct certificate and never trigger. All 24 runs end with a correct certificate and no active repair. The first instance has $C^\star=0$, yet it pays substantial regret to correct its initial basis. Across all runs, 2723 learning actions include at least two outside arms. We use these runs only to check the core routines, not to compare performance.

\begin{table}[!htbp]
\centering\normalsize
\caption{Core ECR-KL at $T=200000$, four seeds per instance. The query count is the same for every seed of a row, and \emph{Repaired} counts completed repairs. All 24 runs end with a correct certificate and no active repair, as the analysis predicts.}\label{tab:core-diagnostics}
\begin{tabular}{@{}llrrr@{}}
\toprule
Matroid & Means in arm order & Mean regret & Queries & Repaired \\
\midrule
$U_{2,3}$ & $(.2,.2,.8)$ & $3\,040.6$ & 6 & 4/4 \\
$U_{2,4}$ & $(.8,.5,.5,.1)$ & $27.5$ & 4 & 0/4 \\
$U_{2,4}$ & $(.5,.5,.5,.5)$ & $0.0$ & 4 & 0/4 \\
$U_{2,3}$ & $(.1,.8,.8)$ & $5\,126.1$ & 6 & 4/4 \\
Partition & $(.1,.2,.9,.8)$ & $13\,586.5$ & 8 & 4/4 \\
Partition & $(.2,.8,.1,.7)$ & $1\,640.3$ & 9 & 4/4 \\
\bottomrule
\end{tabular}

\end{table}

\paragraph{Planted-error repair study.}\label{app:exp-repair}
To measure how long a core repair takes, we plant exactly one wrong comparison. We use capacity-one partition matroids with $d\in\{4,8,16\}$, $r=d/2$, and zero-based groups $\{k,k+r\}$. The label-order build stores $B=\{0,\ldots,r-1\}$. Basis means decrease linearly from $.70$ to $.50$. We set $\mu_r=\mu_0+\Delta$ with $\Delta\in\{.2,.1,.05\}$ and $\mu_i=\mu_{j(i)}-.15$ for every other outside arm $i$, where $j(i)$ is its stored partner.

We run the core algorithm from a cold start in two versions, with its uniform repair (Algorithm~\ref{alg:split}) and with the packed repair of Appendix~\ref{app:packing}. Nothing else changes. Each of the 18 settings uses eight seeds. A run stops at the first round at which a repair has completed and no build has happened in the previous $10^6$ rounds. This rule looks only at the past.

In all 144 runs, the trigger fires once on the planted edge and the repair completes. Every run ends with a correct certificate after two builds. The query count does not depend on $\Delta$. It is 9, 25, and 66 calls at $d=4$, $8$, and $16$. At the trigger, the empirical half-gap $g$ is close to $\Delta/2$. Halving $\Delta$ multiplies the median trigger time by about four to five, almost independently of $d$ (Table~\ref{tab:repair-duration}).

Each repair lasts $\nrep$ cycles from \eqref{eq:batch}, times the number of actions per cycle. With $g\approx\Delta/2$, its length therefore grows like $d^3\Delta^{-2}\log d$ at balanced rank. Detection is fast compared with the repair. At $d=16$ and $\Delta=.05$, the uniform repair takes $2.46\times10^8$ rounds, about 430 times the trigger time. Packed repair needs two actions per cycle instead of $d/2+1$, and at $d=16$ it shortens the transient by a factor of about $4.5$. Since the repair length follows from \eqref{eq:batch} once $g$ is known, the study mainly checks two things. The trigger behaves as the analysis assumes, and the repair ends with a correct certificate.

\begin{table}[H]
\centering\normalsize
\caption{Planted-error repair study, eight seeds per row and policy. Entries are medians over seeds. Trigger times are in rounds and the other durations in millions of rounds. The planted gap is $\Delta$, and $g$ is the empirical half-gap at the trigger. ``Trigger'' and $g/\Delta$ use the uniform runs (the packed medians differ by less than $0.03\%$). ``Last rebuild'' is the last rebuild observed before the run stops. ``Correct'' counts uniform and packed runs with a correct certificate at the end of the observation window.}\label{tab:repair-duration}
\setlength{\tabcolsep}{4pt}
\begin{tabular}{@{}rrrrrrrrr@{}}
\toprule
& & & & \multicolumn{2}{c}{Repair ($10^6$ rounds)} & \multicolumn{2}{c}{Last rebuild ($10^6$)} & \\
\cmidrule(lr){5-6}\cmidrule(lr){7-8}
$d$ & $\Delta$ & Trigger (rounds) & $g/\Delta$ & Uniform & Packed & Uniform & Packed & Correct \\
\midrule
4 & 0.20 & 26\,988 & 0.50 & 0.21 & 0.14 & 0.24 & 0.17 & 16/16 \\
4 & 0.10 & 125\,856 & 0.49 & 0.87 & 0.58 & 1.00 & 0.71 & 16/16 \\
4 & 0.05 & 552\,794 & 0.50 & 3.44 & 2.29 & 3.99 & 2.85 & 16/16 \\
8 & 0.20 & 27\,722 & 0.50 & 1.78 & 0.71 & 1.81 & 0.74 & 16/16 \\
8 & 0.10 & 128\,622 & 0.49 & 7.29 & 2.92 & 7.42 & 3.05 & 16/16 \\
8 & 0.05 & 565\,376 & 0.50 & 28.80 & 11.52 & 29.36 & 12.09 & 16/16 \\
16 & 0.20 & 27\,965 & 0.50 & 15.21 & 3.38 & 15.24 & 3.41 & 16/16 \\
16 & 0.10 & 131\,986 & 0.49 & 63.42 & 14.09 & 63.56 & 14.23 & 16/16 \\
16 & 0.05 & 567\,081 & 0.50 & 245.58 & 54.57 & 246.15 & 55.14 & 16/16 \\
\bottomrule
\end{tabular}
\end{table}

\paragraph{Planted errors at $d=32$ and on non-partition matroids.}\label{app:exp-repair-large}
We repeat the planted-error study at $d=32$, $r=16$ on three families: capacity-one partition matroids with groups of two, graphic matroids (a random spanning tree on 17 vertices plus 16 distinct chords), and binary linear matroids (the 16 standard basis vectors plus 16 random nonzero vectors in $\mathbb F_2^{16}$). In each instance the label-order build stores $B=\{0,\ldots,15\}$, basis means decrease from $.80$ to $.50$, and every outside arm sits $.15$ below its stored partner, except one planted arm that sits $\Delta\in\{.2,.1\}$ above it.

We use the same policies and stopping rule as above. Our compute budget was one core, so each setting uses four seeds. The generator seed depends on the setting, so the random graphic and binary linear instances differ between the two gaps. This study therefore tests the repair on more structures, and the clean dependence on the gap comes from the study at $d\le16$.

In all 48 runs, the trigger fires once on the planted edge, one repair completes, and the run ends with a correct certificate after two builds. Each run makes between 160 and 168 calls. As at $d\le16$, the half-gap at the trigger is close to $\Delta/2$. The uniform repair takes about the same time in every family, since its length depends only on $g$ and $d$. Packed repair helps most when groups are small: its cycle has 2 actions for partition, 4 for graphic, and 10 or 11 for binary linear instances, against 17 for uniform repair (Table~\ref{tab:repair-large}).

\begin{table}[H]
\centering\normalsize
\caption{Planted-error repair study at $d=32$, four seeds per row and policy. Entries are medians over seeds. Trigger times are in rounds and the other durations in millions of rounds. ``Trigger'' and $g/\Delta$ use the uniform runs. ``Last rebuild'' is the last rebuild observed before the run stops. ``Correct'' counts uniform and packed runs with a correct certificate at the end of the observation window.}\label{tab:repair-large}
\setlength{\tabcolsep}{3pt}
\begin{tabular}{@{}lrrrrrrrr@{}}
\toprule
& & & & \multicolumn{2}{c}{Repair ($10^6$ rounds)} & \multicolumn{2}{c}{Last rebuild ($10^6$)} & \\
\cmidrule(lr){5-6}\cmidrule(lr){7-8}
Family & $\Delta$ & Trigger (rounds) & $g/\Delta$ & Uniform & Packed & Uniform & Packed & Correct \\
\midrule
Partition & 0.2 & 28\,108 & 0.51 & 132.2 & 15.5 & 132.2 & 15.6 & 8/8 \\
Partition & 0.1 & 126\,694 & 0.51 & 529.1 & 62.2 & 529.2 & 62.4 & 8/8 \\
Graphic & 0.2 & 29\,749 & 0.49 & 138.9 & 32.6 & 138.9 & 32.7 & 8/8 \\
Graphic & 0.1 & 127\,102 & 0.51 & 529.6 & 124.6 & 529.7 & 124.7 & 8/8 \\
Binary linear & 0.2 & 29\,984 & 0.50 & 137.0 & 88.6 & 137.0 & 88.6 & 8/8 \\
Binary linear & 0.1 & 132\,230 & 0.50 & 544.3 & 320.3 & 544.4 & 320.4 & 8/8 \\
\bottomrule
\end{tabular}
\end{table}

\subsection{Full-Order ECR-KL}\label{app:exp-ordering}
We run Full-Order ECR-KL on instances with distinct means to see how long one ordering phase takes in practice.
\paragraph{Ordering gaps.}\label{app:exp-ordering-gap}
We use $U_{4,8}$ with means
\[
 \{.90,.80,.70,.60,.45,.30+\delta/2,.30-\delta/2,.15\},
 \qquad \delta\in\{.08,.04,.02,.01\}.
\]
As $\delta$ shrinks, only two suboptimal means move, so the optimal basis and the minimum exchange gap $0.15$ stay fixed. We run Full-Order from a cold start, and ECR-KL with targeted refinement from the selected warm and bootstrap starts, with 16 paired seeds per gap and $T=10^6$. We censor the time to finish the first ordering at $T$. We do not extend runs and do not report averages over finished runs only.

The median time for Full-Order to finish its first ordering rises from $34744$ rounds at $\delta=.08$ to $669654$ at $\delta=.02$, and no run finishes at $\delta=.01$ (Table~\ref{tab:adaptive-gap}). So a full ordering can take more than $10^6$ rounds even when the gap that decides the optimal basis stays fixed. These results do not give a uniform finite-time bound for either prefix policy.

\begin{table}[!htbp]
\centering
\caption{First completion of Full-Order with decision gap $0.15$, the minimum positive insertion loss. Runs that do not finish are right-censored at $10^6$, so we report no means conditional on completion.}\label{tab:adaptive-gap}
\normalsize
\setlength{\tabcolsep}{4pt}
\begin{tabular}{rrrr}
\toprule
Ordering gap $\delta$ & Completed & Median completion & Active at $10^6$\\
\midrule
$0.08$ & 16/16 & $34\,744$ & 0/16 \\
$0.04$ & 16/16 & $151\,751$ & 0/16 \\
$0.02$ & 16/16 & $669\,654$ & 0/16 \\
$0.01$ & 0/16 & $>1.00\!\times\!10^6$ & 16/16 \\
\bottomrule
\end{tabular}
\end{table}

\paragraph{Full-Order from a cold start.}\label{app:exp-full-order}
We run Full-Order on the first three instances of Appendix~\ref{app:exp-setup}, which have distinct means. It starts from zero observations, priority order $(0,\ldots,7)$, and $\alpha=\eta=1/8$, and uses the serial action rule and the ordering procedure of Appendix~\ref{app:batch}. Observations made while ordering stay in the global counts.

Full-Order and KL-greedy share seeds 0--31. We leave out the eight seeds of a pilot run. This study uses no cache. The checkpoints are $2\times10^4$, $5\times10^4$, $10^5$, $2\times10^5$, $5\times10^5$, and $10^6$. A planned extension to $2\times10^6$ was not needed by any run. Runs that were interrupted resumed on the same streams. Regret contrasts are paired, and completion proportions use Wilson intervals (Table~\ref{tab:full-order-diagnostics}).

All 96 runs finish one ordering and make two builds, and their regret is much higher than that of KL-greedy (Tables~\ref{tab:main-results}--\ref{tab:full-order-diagnostics}). From the checkpoint at $2\times10^5$ on, neither the regret nor the outside-arm counts change. The normalized regret still decreases, because we divide a fixed transient cost by a growing $\log T$. So this decrease is not evidence about the asymptotic allocation.

\begin{table}[!htbp]
\centering\normalsize
\caption{End-to-end results at $T=10^6$ with 32 shared-stream seeds. Completion means that the ordering phase has finished and the current certificate is correct. The query count is the same for every seed of an instance.}\label{tab:main-results}
\setlength{\tabcolsep}{4pt}
\begin{tabular}{@{}lcrrr@{}}
\toprule
& \multicolumn{3}{c}{Full-Order ECR-KL} & KL-greedy \\
\cmidrule(lr){2-4}
Instance & Completed & $Q_T$ & $R/(C^\star\log T)$ & $R/(C^\star\log T)$ \\
\midrule
Uniform & 32/32 & 24 & $447.7\pm26.6$ & $2.12\pm0.09$ \\
Partition & 32/32 & 27 & $2\,163.0\pm81.7$ & $2.09\pm0.10$ \\
Graphic & 32/32 & 25 & $210.4\pm6.6$ & $1.94\pm0.07$ \\
\bottomrule
\end{tabular}
\end{table}

\begin{table}[!htbp]
\centering\normalsize
\caption{Completion, last observed rebuild, and paired difference in unnormalized pseudo-regret (Full-Order minus KL-greedy). A run that has completed by the horizon could still rebuild later. Completion intervals are Wilson $95\%$ intervals.}\label{tab:full-order-diagnostics}
\begin{tabular}{@{}lrrr@{}}
\toprule
Instance & Completed & Last observed rebuild & Paired difference \\
& (Wilson 95\%) & (median round) & in pseudo-regret \\
\midrule
Uniform & 32/32 (89.3--100\%) & $118198$ & $67\,908\pm4\,045$ \\
Partition & 32/32 (89.3--100\%) & $131112$ & $162\,416\pm6\,142$ \\
Graphic & 32/32 (89.3--100\%) & $129774$ & $60\,848\pm1\,930$ \\
\bottomrule
\end{tabular}
\end{table}

\Needspace{22\baselineskip}
\paragraph{Query counts at balanced rank.}\label{app:exp-scaling}
Finally, we count Full-Order queries as $d$ grows. We use capacity-one partition matroids with $d\in\{8,16,24,32\}$ and $r=d/2$. Each group has one anchor with mean $\nu_j=.55+.025j$ and one outside element with mean $p_j=.45-.025j$, $j=0,\ldots,r-1$. The anchors have labels $0,\ldots,r-1$ and the outside elements $r,\ldots,2r-1$, and a fixed permutation pairs each anchor with one outside element. All means lie in $(0,1)$, and any two differ by at least $.025$.

Serial Full-Order starts in label order with $\alpha=\eta=1/8$, and each dimension uses 16 seeds and a planned extension rule. At $2\times10^6$ rounds, if fewer than 90\% of the runs at a dimension have finished ordering with a correct certificate, every run at that dimension continues on the same streams to $5\times10^6$.

All runs at $d=8$ finish by $2\times10^6$, while every run with $d\ge16$ is still ordering then. After the extension, all 64 runs have correct certificates and two observed builds (Table~\ref{tab:query-scaling}). The ratio $Q_T/(d\log_2d)$ stays nearly constant because every run on this family makes exactly two builds. It is not a test of the worst-case lower bound, which Theorem~\ref{thm:information} proves.

\begin{table}[!htbp]
\centering\normalsize
\caption{Full-Order query counts at balanced rank, 16 runs per dimension. Following the prespecified extension rule, runs with $d\ge16$ continue to $5\times10^6$ rounds. The final query count is the same for every run of a dimension.}\label{tab:query-scaling}
\setlength{\tabcolsep}{4pt}
\begin{tabular}{@{}rrrrrrr@{}}
\toprule
& & \multicolumn{2}{c}{Completed} & & & \\
\cmidrule(lr){3-4}
$d$ & Final $T$ & At $2\!\times\!10^6$ & Final & $Q_T$ & $Q_T/c_{d,r}$ & $Q_T/(d\log_2 d)$ \\
\midrule
8 & $2\!\times\!10^6$ & 16/16 & 16/16 & 24 & 1.500 & 1.000 \\
16 & $5\!\times\!10^6$ & 0/16 & 16/16 & 64 & 1.600 & 1.000 \\
24 & $5\!\times\!10^6$ & 0/16 & 16/16 & 112 & 1.556 & 1.018 \\
32 & $5\!\times\!10^6$ & 0/16 & 16/16 & 160 & 1.667 & 1.000 \\
\bottomrule
\end{tabular}
\end{table}

\subsection{Implementation checks}\label{app:validation}
We collect here the checks of the code itself, which support the numbers above but are not part of any study. Before the studies, we checked the implementation in two ways, with runs that are not part of the performance samples.

First, we compared the code with direct implementations of the definitions on all 216 labeled loopless matroids with $2\le d\le5$ and $1\le r<d$ ($1$, $5$, $26$, and $184$ for $d=2,3,4,5$), including mean orders with ties and nonunique optima. The comparison covers insertion thresholds, exchange charging, group transversals, additive losses, build reuse, greedy verification, and component recognition. Every one of the $295\,244$ insertion identities, $585\,932$ charging inequalities, $11\,085\,882$ additive-loss identities, and $90\,254$ component-recognition cases holds. Two independent oracle implementations also agree on all $453\,216$ subset queries.

Second, we ran the routines on the experimental families. All $10\,000$ fixed demand schedules meet their counts. With deterministic rewards, 500 targeted candidates and 500 false-tie fallbacks all complete their repairs. We supply the trigger in these cases, so they do not estimate how often a false trigger occurs. Our KL index also matches a reference computed by 60 bisection steps.

Every performance record satisfies $\sum_iN_i(T)=rT$ and $0\le S_i(T)\le N_i(T)$, and its pathwise pseudo-regret, computed from the chosen actions and the true means, equals
\[
 R_{\rm path}(T)=T\mu^\star-\sum_iN_i(T)\mu_i.
\]
We break ties by label, and the learner code receives no information from the evaluator. Replays of 66 trajectories ($5\,520\,000$ rounds) reproduce the counts, the sums, and the hashes of actions and rewards. All 192 structural-cache greedy runs take the same actions as ordinary greedy. Replaying all 1152 trajectories of the cache study reproduces every saved output, with regret discrepancy below $5\cdot10^{-9}$. These replays check the code only, and the convergence claims rest on the proofs. Our implementation handles $d\le32$, a limit of the code and not of the theory.

In the refresh study (Appendix~\ref{app:exp-refresh}), all 3584 checkpoints pass the feasibility and count checks, and the largest regret-identity discrepancy is $4.13\cdot10^{-9}$. The 128 pairs of greedy runs with and without the structural cache take the same actions throughout. Each original and refreshed pair agrees up to round $8192$, where the first refresh occurs. We also checked the oracle and the KL solver independently, in runs separate from the 512 performance trajectories.